%% file: main.tex
\documentclass[10pt,twocolumn,letterpaper]{article}

\usepackage{gestaltheart}

\input{tex/defs}

\input{tex/math_commands}

\definecolor{linkblue}{rgb}{0.21,0.49,0.74}
\usepackage[pagebackref,breaklinks,colorlinks,allcolors=linkblue]{hyperref}
\usepackage{titletoc}

\title{GestaltHeart: Mending a Broken Heart from Fragments That Never Align}
\author{
Junjie Cheng\textsuperscript{1,2,3}\thanks{These authors contributed equally and share first authorship. Each may list their own name first on their CV and in other academic materials. Work done during internships at ELLIS Institute Finland and Aalto University.}\quad
Linyang Tian\textsuperscript{1,2}\footnotemark[1]\quad
Naicheng Jiang\textsuperscript{4,5}\footnotemark[1]\quad
Guangyuan Li\textsuperscript{1,2}\quad
Lam Ngo\textsuperscript{1,2}\\
Yihong Chen\textsuperscript{6}\quad
Mi Chen\textsuperscript{7}\quad
Weidong Guo\textsuperscript{8}\quad
Jiazhen Pan\textsuperscript{9,10}\quad
Zongwei Zhou\textsuperscript{11}\\
Wenjia Bai\textsuperscript{12}\quad
Daniel Rueckert\textsuperscript{9}\quad
Pascal Fua\textsuperscript{6}\quad
Jiancheng Yang\textsuperscript{1,2}\thanks{\raggedright Corresponding author: \href{mailto:jiancheng.yang@aalto.fi}{jiancheng.yang@aalto.fi}.}\\[4pt]
{\small
\textsuperscript{1}ELLIS Institute Finland\quad
\textsuperscript{2}Aalto University\quad
\textsuperscript{3}Satakunta University of Applied Sciences}\\
{\small
\textsuperscript{4}KTH Royal Institute of Technology\quad
\textsuperscript{5}Shanghai Jiao Tong University\quad
\textsuperscript{6}EPFL}\\
{\small
\textsuperscript{7}HerzZentrum Hirslanden Z\"urich\quad
\textsuperscript{8}Fudan University\quad
\textsuperscript{9}Technical University of Munich}\\
{\small
\textsuperscript{10}Stanford University\quad
\textsuperscript{11}Johns Hopkins University\quad
\textsuperscript{12}Imperial College London}
}

\newcommand{\arxivteaserwidth}{0.82\linewidth}

\makeatletter
\patchcmd{\@maketitle}{\vspace*{24pt}}{\vspace*{16pt}}{}{}
\patchcmd{\@maketitle}{\vspace*{12pt}}{\vspace*{8pt}}{}{}
\makeatother
\begin{document}
\maketitle
\begingroup
\setlength{\parskip}{0pt}
\patchcmd{\abstract}{\vspace*{12pt}}{\vspace*{6pt}}{}{}
\renewcommand{\endabstract}{\par}
\input{tex/abstract}

\endgroup
\input{fig/fig1_teaser}

\input{tex/intro}

\input{tex/related}

\input{tex/method}
\input{tex/experiments}
\input{tex/analysis}

\input{tex/conclusion}
\input{tex/acknowledgments}
\input{tex/llm_usage}
{
    \small
    \bibliography{hintbib/string,hintbib/reference}
}
\setcounter{section}{0}\setcounter{figure}{0}\setcounter{table}{0}\setcounter{equation}{0}\setcounter{algorithm}{0}
\def\theHsection{S\arabic{section}}\def\theHfigure{S\arabic{figure}}\def\theHtable{S\arabic{table}}\def\theHequation{S\arabic{equation}}\def\theHalgorithm{S\arabic{algorithm}}
\input{tex/suppl}
\end{document}

%% file: tex/defs.tex
\usepackage{microtype}

\usepackage{multirow}
\usepackage{array}
\usepackage{algorithm}
\usepackage{algpseudocode}

\newcommand{\parag}[1]{\paragraph{#1}}

\newcommand{\pmsd}[1]{{\scriptsize$\pm$#1}}

\newcommand{\ours}{GestaltHeart\xspace}
\newcommand{\IC}{ImageCAS\xspace}
\newcommand{\WHS}{WHS3D\xspace}
\newcommand{\TS}{TotalSeg\xspace}
\newcommand{\HD}{HD50\xspace}

\newcommand{\mClassMean}{Class mean\xspace}
\newcommand{\mEM}{PPCA-EM\xspace}
\newcommand{\mRegress}{{GH (regression)}\xspace}
\newcommand{\mRegressSingle}{{GH (regression, single-target)}\xspace}

\newcommand{\mBackground}{{GH (missing as background)}\xspace}
\newcommand{\mFull}{{GH (all labels)}\xspace}

\newcommand{\mSingle}{{GH (single-target)}\xspace}
\newcommand{\mJointOnly}{{GH (joint-only)}\xspace}
\newcommand{\mCSDI}{CSDI masking\xspace}

\newcommand{\mGeom}{Geometric\xspace}
\newcommand{\mTransplant}{NN transplant\xspace}

\newcommand{\mStageOne}{{GH (Stage 1 only)}\xspace}

\newcommand{\mVHS}{{VecHeart, complete cases}\xspace}

%% file: tex/math_commands.tex
\usepackage{amsmath,amsfonts,bm}

\newcommand{\cP}{\mathcal{P}}
\newcommand{\cA}{\mathcal{A}}
\newcommand{\cC}{\mathcal{C}}
\newcommand{\cT}{\mathcal{T}}
\newcommand{\cS}{\mathcal{S}}
\newcommand{\cU}{\mathcal{U}}
\newcommand{\cL}{\mathcal{L}}

\newcommand{\bZ}{\mathbf{Z}}
\newcommand{\tbZ}{\tilde{\mathbf{Z}}}

\newcommand{\Dtheta}{G}
\newcommand{\pkeep}{p_{\text{keep}}}
\newcommand{\pisingle}{\pi_{\text{single}}}
\newcommand{\pijoint}{\pi_{\text{joint}}}
\newcommand{\pcf}{\pi_{\text{fine}}}

\def\1{\bm{1}}

\DeclareMathAlphabet{\mathsfit}{\encodingdefault}{\sfdefault}{m}{sl}
\SetMathAlphabet{\mathsfit}{bold}{\encodingdefault}{\sfdefault}{bx}{n}

%% file: tex/abstract.tex
\begin{abstract}

Complete patient-specific heart models for simulation require many anatomical structures{. Clinical datasets, however, are built for specific applications and annotate only the structures each needs. Public data therefore come as} annotation fragments {that are} never annotated together in a complete case. Naive pooling treats an unannotated structure as background, that is, as absent, whereas it is in fact present but unobserved. {Since a case easily reveals its dataset, especially in real data, a model then learns to leave such structures empty instead of learning them.} {Prior} cardiac completion methods avoid the issue by {relying} on complete cases{. This limits} them to small datasets or few structures. We introduce GestaltHeart, a generative model {that learns the whole heart from fragments. Each structure has its own slot of latent tokens. One diffusion model over all slots is trained on each case using only the slots its fragment fills. An unannotated structure is therefore never taken as absent. In a controlled experiment on simulated fragments, learning from the fragments loses only about 2 IoU points on structures never annotated together, compared with a fully observed oracle.} Trained on {4} public datasets {whose fragments never align, with} 29 structures in 2,024 cases, {it} completes each case with the structures its dataset never annotated, generates whole hearts with all {29} structures, and {transfers labels across datasets}. {In a blinded user study, a cardiac surgeon preferred its completed and generated hearts over those of strong baselines.} Code and model weights are available through \url{https://github.com/HINTLab/GestaltHeart}.
\end{abstract}

%% file: fig/fig1_teaser.tex
\begin{figure}[tp]
  \centering
  \providecommand{\arxivteaserwidth}{\linewidth}
  \includegraphics[width=\arxivteaserwidth]{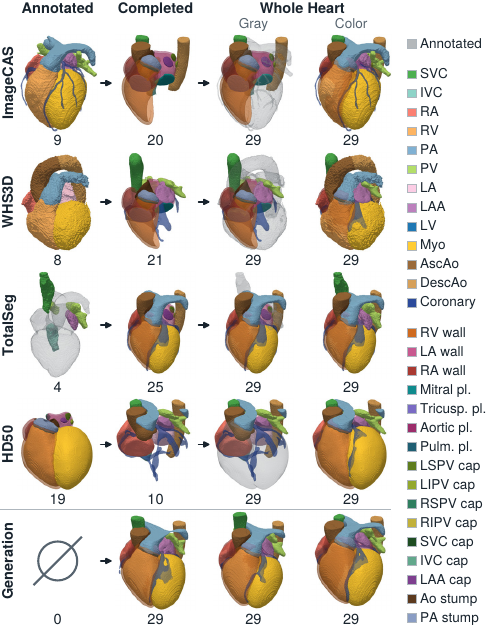}
  \caption{\textbf{From Fragments to Complete Hearts.} Each public dataset annotates a different subset of the
    heart, and no case carries all 29 structures. One model learned from all four datasets completes the structures each dataset never annotated (top four rows, one case each) and generates whole hearts without input (bottom row, three samples). Both whole-heart views draw the annotated structures from the labels, in gray or in their legend colors. The numbers count the structures drawn. The coarse \TS heart label is drawn in gray and not counted. \HD walls and coronary arteries are translucent, as they are the least reliable
    (\cref{sec:conclusion}); coronary arteries then look gray over the myocardium.}
  \label{fig:teaser}

\end{figure}

%% file: tex/intro.tex
\section{Introduction}
\label{sec:intro}

Patient-specific heart models for digital twins and in-silico trials simulate electrophysiology, mechanics and
blood flow~\cite{niederer2020}, and they need many anatomical structures: a recent four-chamber pipeline uses 37
labels~\cite{solislemus2026}. {Complete labels of all these structures are produced case by case for modeling, at hours of work per case~\cite{zhuang2019mmwhs,solislemus2026} and often by the modelers
themselves~\cite{kong2023}. Whole-heart databases with such labels therefore hold only a few tens of
models~\cite{niederer2020,strocchi2020,qian2025,solislemus2026}. Data that do scale are collected for specific clinical
applications, such as coronary artery analysis in CT angiography~\cite{zou2024cardiacct,wang2024cardiovascular}, and
annotate only the structures each application needs. Valve planes and orifices appear only in simulation
meshes~\cite{solislemus2026}. Pooled, these sources cover far more structures than any one of them. Yet no case carries all of them, and some are never annotated in the same case (\cref{fig:teaser}): the annotation fragments never align.}

{Naive} approaches to pooling partially labeled datasets treat unlabeled structures as background. They thus
implicitly assume that these structures are absent{, incorrectly} for partially labeled
images~\cite{shi2021marginal}. {On real fragments this is also easy to fit: a case reveals its dataset
through the structures it carries and through its cohort, field of view and labeling protocol. A model therefore learns
which structures each dataset omits instead of the structures themselves{. Held-out} completion falls from 64.2\% to
0.05\% IoU (\cref{tab:ablation}).} Prior cardiac completion studies sidestep the issue {with complete cases}:
{they keep only those, hide annotated structures, or need some complete cases among partial ones}~\cite{chen2026vecheart,anatomycompletor2023,gazda2026openheart,dou2025}.
This limits training to small datasets {or few structures}. {Learning from pooled datasets is an instance of
structured missingness~\cite{mitra2023structured}: each dataset reveals only the marginal distribution of the structures it annotates. Structures that never co-occur are related only through shared ones.}
{Our literature survey found no cardiac shape model learned in} this setting.

In this paper, we take a different view: an unannotated structure is present but \emph{unobserved}, not absent.
{We learn in two stages. Stage~1 encodes each annotated structure on its own into latent tokens shared by all datasets. It cannot produce a structure that a case lacks. Stage~2 is one diffusion model over a slot per structure. Each case fills only the slots of its own fragment. An unannotated structure is thus never a condition
or a target and receives no loss. Trained on tasks that predict some structures from others or generate them jointly,
the model completes each case with the structures its dataset never annotated and generates complete hearts.
Structures missing from one dataset are transferred from the others through the structures they share. More
interestingly, imaging cases thus receive the valve planes and orifices that only simulation meshes annotate.}
We call the model \ours: {As in traditional Gestalt theory~\cite{Wertheimer38a},} the whole it learns is more than
the parts that any one dataset annotates. {We intend it for building heart models for simulation and virtual
cohorts~\cite{niederer2020}.}

\ifdefined\arxivteaserwidth\else
  \input{fig/fig1_teaser}
\fi

{Our contributions are threefold. (1)~We formulate whole-heart modeling as learning from annotation fragments that
never align. (2)~We show that partial-label pooling fails on real fragments{, which we attribute to a shortcut: a case reveals its dataset.} We avoid this shortcut by training on each case only through the slots its fragment fills. (3)~Trained on 4 public
datasets, one model completes and generates hearts with 29 structures and transfers labels from simulation meshes to imaging datasets. It nearly matches a fully observed oracle on simulated fragments. In a blinded user study, a cardiac surgeon preferred its results over those of strong baselines.}

%% file: tex/related.tex
\section{Related Work}
\label{sec:related}

\input{tab/tab_capability}

\paragraph{Cardiac Shape Models.}
Many deep models represent a 3D shape as a composition of parts, for generation, editing and shape
optimization~\cite{salad2023,difffacto2023,sealion2025,autopartgen2025,partsdf2025,unipart2026}.
3DShape2VecSet encodes a shape as a set of latent vectors decoded into an implicit field and supports diffusion
generation~\cite{zhang2023shape}. Cardiac models extend such representations to several parts (\cref{tab:capability}). ImHeart learns a template, a deformation and an implicit registration, and shows samples qualitatively~\cite{yang2024imheart}. SDF4CHD generates hearts with congenital disease~\cite{kong2024sdf4chd}. CardiacFlow completes sparse CMR segmentations and generates 3D+t four-chamber shapes~\cite{cardiacflow2025}. CHeart generates ventricular anatomy conditioned on clinical variables~\cite{cheart2024}, and keypoint-conditioned models support segmentation~\cite{jacob2023deep}. Anatomica~\cite{anatomica2026} and CardioComposer~\cite{cardiocomposer2026} steer anatomical diffusion models with geometric controls. HeartSSM completes sparse UK Biobank CMR segmentations before fitting a four-chamber shape model~\cite{heartssm2026}.

\parag{Completion from Partial Structures.}
openheart-ssm completes eleven structures from any observed subset~\cite{gazda2026openheart}. It is linear and fitted on one source of complete cases, with artificial missingness. Dou \etal synthesize virtual chimeras from partially
overlapping shape data, including a dependent generator
that can synthesize parts conditioned on observed ones. In their simulated UK Biobank setting, 122 training cases contain all five structures~\cite{dou2025}. VecHeart, built on Hybrid VecSets, masks input parts in training while supervising all five structures~\cite{chen2026vecheart}, and Anatomy Completor recovers structures deleted from complete whole-body segmentations~\cite{anatomycompletor2023}. {Multi-atlas segmentation registers labeled atlases to a target and fuses their labels~\cite{iglesias2015}, and implicit templates learn shape priors~\cite{yang2022implicitatlas} or refine reconstructions~\cite{reshapeit2026}; such atlases transfer only the labels they carry.} In our setting, no case is complete.

\parag{Learning from Partially Labeled Datasets.}
Segmentation from partially labeled datasets treats background as a mixture of unlabeled organs and true background~\cite{shi2021marginal}. Approaches include task-conditioned
networks~\cite{zhang2021dodnet,condnnunet2021}, text-driven class embeddings~\cite{liu2023clip}, multi-dataset training~\cite{multitalent2023,vista3d2025}, ambiguity-aware supervision~\cite{selfdisambiguation2024}, distribution
alignment~\cite{ltuda2025}, and self-training~\cite{cosst2024}. Multi-task dense prediction learns from datasets with different
tasks~\cite{stablemtl2026}. These methods map images to dense predictions and cannot supply the structures that only simulation meshes provide or new hearts. We instead model shapes and apply the same principle
there: an unannotated structure is not background.

\parag{Generative Models from Incomplete Data.}
Missing-data probabilistic PCA fits a linear Gaussian model by EM to data missing at random~\cite{tipping1999,ilin2010}. MisGAN, GAIN~\cite{gain2018,misgan2019} and VAEs~\cite{ma2019eddi,wu2018multimodal} impute or generate from incomplete
data. Ambient diffusion learns from corrupted samples~\cite{ambient2023}, while MissDiff restricts the denoising loss to observed tabular entries and evaluates several
missingness mechanisms~\cite{missdiff2023}. CSDI trains conditional diffusion for imputation by splitting observed
time-series values into conditions and targets~\cite{csdi2021}. Any-to-any MRI imputation~\cite{codebrain2026}, missing-modality segmentation~\cite{liu2025incomplete} and
UniDiffuser~\cite{unidiffuser2023} learn from complete modality sets or paired data, simulating the missing inputs. 
In our setting, whole structures are missing by dataset~\cite{mitra2023structured} and some pairs never co-occur.

%% file: tab/tab_capability.tex
\begin{table}[t]
\centering
\scriptsize
\setlength{\tabcolsep}{1.4pt}
\resizebox{\linewidth}{!}{%
\begin{tabular}{@{}lcrrrcll@{}}
\toprule
Method & Year & Struct. & Cases & Sources & Full labels & Completes & Generates \\
\midrule
CHeart~\cite{cheart2024}                      & 2024 & 3          & 1,383 & 1        & yes & missing frames         & conditional \\
VecHeart~\cite{chen2026vecheart}              & 2026 & 5          & 1,060 & $\geq$3  & yes             & masked parts       & yes \\
CardiacFlow~\cite{cardiacflow2025}            & 2025 & 5          & 1,160 & $\geq$2  & yes & gaps between slices    & yes \\
Dou \etal~\cite{dou2025}                      & 2025 & 5          & 2,360 & 1        & partly      & parts (conditional)    & yes \\
SDF4CHD~\cite{kong2024sdf4chd}                & 2024 & 7          & 109    & 1        & yes             & no                     & yes \\
ImHeart~\cite{yang2024imheart}                & 2024 & 8          & 140   & 1        & yes             & no                     & yes \\
openheart-ssm~\cite{gazda2026openheart}       & 2026 & 11         & 383   & 1        & yes             & removed parts      & -- \\
Anatomica~\cite{anatomica2026}                & 2026 & 11 ch. & 596   & 1        & yes             & no                     & yes \\
Anatomy Compl.~\cite{anatomycompletor2023}    & 2023 & 12     & 18    & 1        & yes             & removed parts          & no \\
\midrule
\ours                                         & Ours      & 29         & 2,024 & 4        & no              & never-annotated structures & yes \\
\bottomrule
\end{tabular}}
\caption{\textbf{Cardiac Shape Models and Their Data.} Struct.: modeled structures; Anatomy Completor models whole-body classes. ch.: output channels.
  Cases: reported modeling cohorts, across splits where given (VecHeart: 3D only; CardiacFlow: 160 whole-heart segmentations + 1,000 UK Biobank cases; Anatomy Completor: training cases).
  Sources: modeling datasets or cohorts; $\geq$: lower bound.
  Full labels: yes/partly/no means that all/some/none of the training cases have a label for every modeled structure, whether manual, automatic or completed by a model.
  Completes: what is missing when the model completes a case; masked or removed parts were annotated before removal, while never-annotated structures were never labeled in their dataset.
  Generates: samples new hearts, possibly conditionally. --: not reported.}
\label{tab:capability}

\end{table}

%% file: tex/method.tex
\section{Method}
\label{sec:method}

\input{fig/fig2_method}

\subsection{Problem Setting}
\label{sec:method:problem}
Let $\cP$ be a set of structures and $\bZ_c$ the shape of structure $c\in\cP$, represented by latent tokens below. Dataset
$s$ annotates only a subset $\cA_s\subset\cP$ {and thus}
reveals only the marginal distribution $p(\bZ_{\cA_s})$. Together, the datasets cover all structures $\cP$, but no case is complete and some pairs of structures never share a case. We still learn one model of the joint distribution $p(\bZ_{\cP})$ in two stages (\cref{fig:method}) and use it in two ways: (1)~\emph{completion} samples
$p(\bZ_{\cT}\mid\bZ_{\cC})$, where $\cC$ are structures annotated in a case and $\cT$ the requested ones that are not;
(2)~\emph{generation} samples $p(\bZ_{\cT})$ without condition.

\parag{Missing Labels.}
An unannotated structure is almost always present; treating it as background teaches a model that it is absent{, and because a case reveals its dataset, the model learns this absence per dataset instead of the structure}. We therefore never let it act as data: it has no tokens, is never a condition or a target and receives no loss. Marginals alone do not determine the joint distribution. We treat all datasets as samples of one population of hearts, although they differ in cohort, modality and labeling protocol. Their shared frame only centers each case on its heart, defined per dataset, and scales it by the heart's size (Supp.~A.3). Structures that never co-occur are related only through shared
structures, the frame and the network, with no guarantee that such relations are identified~\cite{dorazio2006statistical};
\cref{tab:cut} tests this by cutting co-occurrence.

\subsection{Stage 1: Per-Structure Tokenizer}
\label{sec:method:stage1}

Stage~1 encodes each annotated structure of a case separately into a fixed-size set of latent tokens $\bZ_c$. Learned
queries cross-attend to points sampled on the structure's surface, as in 3DShape2VecSet~\cite{zhang2023shape}, and a decoder predicts the signed distance at any query point from the tokens.
Every structure has its own queries, as in VecHeart~\cite{chen2026vecheart}{. Token positions are therefore} indexed alike in
every case. Unlike in VecHeart, structures neither attend to nor complete each other at this stage: with partial labels, how a structure
is decoded would otherwise depend on which others its dataset annotates. Cases from all datasets therefore share one latent space. We train the tokenizer on annotated structures only{, without any complete case,} and then freeze it.

\subsection{Stage 2: Set Generation over Structure Slots}
\label{sec:method:stage2}

\paragraph{Slots.}
Stage~2 learns how structures relate; each structure has a \emph{slot} for its tokens $\bZ_c$. {A case fills only the slots of the structures its dataset annotates. Stage~1 alone cannot produce a structure that a case lacks:} {c}ompleting inside our tokenizer instead performs
poorly. In each training example, a slot is a \emph{condition} (clean tokens), a
\emph{target} (noised tokens) or \emph{inactive} (not annotated, or not selected). Unlike the masked parts of
VecHeart~\cite{chen2026vecheart}, inactive slots take no part in attention across structures (\emph{isolation}) and receive no loss; isolation matters mainly when tasks are not mixed.

\parag{Backbone.}
Blocks within each structure precede and follow one cross-structure stage (Supp.~B), where, to lower its cost, attention runs only over a few summary tokens pooled from each active slot, and every slot reads the result back by cross-attention.

\parag{Mixed Tasks.}
Each training example draws conditions $\cC$ and targets $\cT$ from its annotated structures $\cA_i$ (Supp.~B). With probability $\pisingle$, one structure is predicted from all others (a \emph{single-target}
task). With probability $\pijoint$, a random subset is generated jointly without condition (a \emph{joint} task). Otherwise, the subset is split at random into
conditions and targets, as in CSDI~\cite{csdi2021}. A fraction $\pcf$ of examples imitates another dataset's label set: it conditions on a coarse parent, such as
the heart, and on the structures that dataset annotates with it, and predicts the rest (a \emph{coarse-to-fine} task). Mixing lets one model complete and generate: training only on single-target and coarse-to-fine tasks, or only on joint generation, does
worse at both.

\parag{Loss.}
Targets are noised at level $\sigma$, and the denoiser $\Dtheta$ uses the EDM
preconditioning~\cite{karras2022elucidating}. The loss, with the EDM weighting $\lambda$, covers target slots only,
\begin{equation}
  \cL=\mathbb{E}\Big[\lambda(\sigma)\,\frac{1}{|\cT|}\sum_{t\in\cT}\big\|\Dtheta(\tbZ,\sigma;\cC,\cT)_t-\bZ_t\big\|_F^2\Big],
  \label{eq:loss}
\end{equation}
where $\tbZ$ holds the noised targets and clean conditions.

\parag{Sampling.}
Generation and completion use the Heun sampler of EDM~\cite{karras2022elucidating}; completion draws the requested structures of a case jointly, conditioned on its observed ones{. These} stay clean as in training. The frozen Stage~1 decoder decodes the tokens without post-processing; observed structures keep their reconstruction.

%% file: fig/fig2_method.tex
\begin{figure*}[t]
  \centering
  \includegraphics[width=\textwidth]{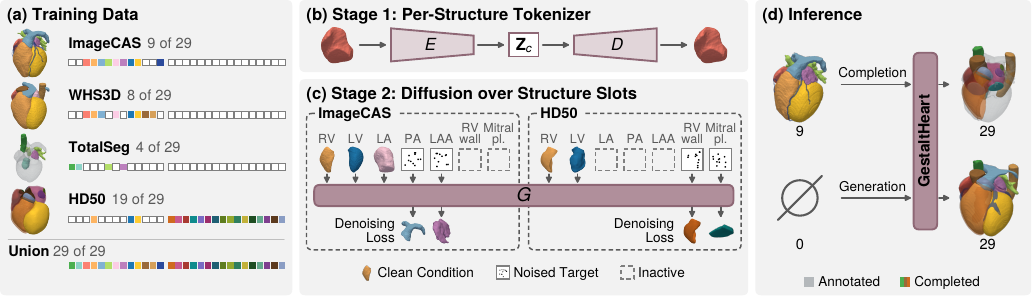}
  \caption{\textbf{GestaltHeart Overview.} (a)~Four datasets annotate different subsets of 29 structures, where colored cells denote the annotated subset. (b)~Stage~1 encodes ($E$) and decodes ($D$) each annotated structure, and all datasets
    share the latent space $\bZ_c$ for the same structure. (c)~Stage~2 holds the encoded tokens $\bZ_c$ with one slot per structure $c$ (seven shown). Training splits the slots into clean conditions and noised targets for $\Dtheta$ to denoise. The two {boxes} are separate examples for two datasets.
    Slots of unannotated structures are inactive: they take no part in attention across
    structures and receive no loss. (d)~The trained model is able to complete a case or generate a whole heart.
    }
  \label{fig:method}
\end{figure*}

%% file: tex/experiments.tex
\section{Experiments}
\label{sec:exp}

\input{fig/fig3_coverage}

\subsection{Setup}
\label{sec:exp:setup}

\paragraph{Datasets.}
We pool four public datasets (\cref{fig:coverage}): the coronary dataset \IC~\cite{zeng2023imagecas} with the whole-heart labels of Hansen
\etal~\cite{hansen2025}, whose chambers, myocardium and great arteries are TotalSegmentator segmentations; \TS, labels
of the multi-organ TotalSegmentator v2 dataset~\cite{wasserthal2023}; \WHS, whole-heart labels~\cite{zhuang2019multivariate,zhuang2016multi}
for images from three challenges~\cite{schaap2009standardized,kirisli2013standardized,tobongomez2015benchmark}; and
\HD, our shorthand for 50 patient-specific simulation meshes without images~\cite{solislemus2026}. Together they annotate 29 structures:
13 imaging-derived ones and 16 walls, valve planes, orifice caps and vessel stumps that only \HD provides. In the four-dataset model, the heart and the aorta are auxiliary coarse labels, never reported. We derive the heart of \IC
and \WHS and the aorta of \WHS from their parts{. This} links \WHS to \TS.
We split each dataset once (1,618 training, 203 validation and 203 test cases in total; Supp.~A).
Four-dataset checkpoints and settings are chosen on validation cases.

\parag{Baselines.}
{All methods share the coordinate frame and the completion tasks, and the learned ones share the tokenizer unless
noted. In every table, published ideas are listed above the line and \ours (GH) and its variants below it.

\emph{Published ideas.} No published method learns a heart shape model from fragments that never align, so few baselines exist. We set them up from the closest directions: atlases and templates (\mClassMean, \mTransplant), a linear shape model (\mEM), diffusion imputation (\mCSDI), completion trained on complete cases (VecHeart) and the geometric construction of simulation pipelines (\mGeom). Published completion models such as VecHeart~\cite{chen2026vecheart} and
openheart-ssm~\cite{gazda2026openheart} are trained on complete cases, and our setting has none. Each cited baseline is
therefore our implementation of the cited idea (Supp.~B). \textbf{\mClassMean}~\cite{iglesias2015} averages the
training masks of each structure, an atlas-style mean shape. \textbf{\mEM}~\cite{tipping1999,ilin2010} is
missing-data probabilistic PCA fitted by EM on the latents, the linear model of shape
completion~\cite{albrecht2013posterior,gazda2026openheart}; its iteration count $T$ is chosen without the test cases
unless noted. \textbf{\mCSDI}~\cite{csdi2021} trains our backbone with the training mask of CSDI instead of our tasks.
\textbf{\mVHS}~\cite{chen2026vecheart}, an oracle, is trained like VecHeart on the complete \IC cases.

\emph{Variants of \ours.} \textbf{\mRegress} keeps both stages and replaces diffusion in Stage~2 by a deterministic
regression of all requested structures, as VecHeart completes missing parts~\cite{chen2026vecheart}. It cannot sample.
\textbf{\mStageOne} has Stage~1 only: like VecHeart trained with partial labels, it completes inside a fine-tuned copy
of the tokenizer and has no model over the slots. \textbf{\mSingle} trains Stage~2 only on single-target and
coarse-to-fine tasks, and \textbf{\mJointOnly} only on joint generation; neither isolates inactive slots. \textbf{\mFull}, an oracle, is \ours
trained on all labels.}

\parag{Settings and Metrics.}
\emph{Never annotated}: structures that a case's dataset does not annotate{; no} reference exists. \emph{Holdout}:
separate Stage-2 trainings withhold from every \IC case the chambers, with the derived heart, or the pulmonary veins and appendage, whose labels serve
as references; the tokenizer has seen them, and the frame comes from the complete heart (Supp.~C.2). \emph{Silver}:
the chambers that \TS never annotated are scored against TotalSegmentator v1 labels. \emph{Indirect}: in the
{simulated-fragment} setting, a target that no Stage-2 training case annotates together with any observed structure.
With a reference, we report IoU; the {simulated-fragment} experiments add the average symmetric surface distance (ASSD).
Without a reference, completed structures are screened by anatomical rules on presence, size, connectivity,
adjacency and overlap; \HD structures add wall coverage and valve position. All rules were fixed before any test case was scored (Supp.~C.1).
We report the share of structures passing all their rules and of hearts whose completed imaging-derived structures all pass. Generation is scored by fidelity (MMD$^2$~\cite{gretton2012} and 1-NN
accuracy~\cite{lopezpaz2017,pointflow2019} of five shape descriptors per structure), the rules, and diversity (mean pairwise $1-$IoU). Stochastic methods average metrics over five
samples per request; learned methods use three seeds ($\pm$ std where given) unless noted.

\parag{Implementation.}
Each structure has 96 tokens of 96 channels. The generative model has 37.5M parameters and 31 slots (29 structures and two coarse parents) and trains in about
30 hours on one H200 GPU. It samples a heart in about a second, plus a minute to decode it on a $256^3$ grid (Supp.~B).

\subsection{Learning from Simulated Fragments}
\label{sec:exp:controlled}

\input{tab/tab1_controlled}
\input{tab/tab2_inthewild}
\input{fig/fig4_completion}
{To measure what learning from fragments costs, we simulate fragments on a fully annotated dataset. Simulated fragments come from one cohort and differ only in their label sets.}
Every \IC case carries all ten \IC labels (nine structures and the aorta), so we split {its} training cases into three pseudo-datasets that each expose only some structures and complete the withheld structures of 100
test cases (\cref{tab:controlled}; Supp.~D.2). Here, learning from fragments costs about one IoU point: \ours stays that close to
\mFull, {the fully observed oracle (the same model trained on all labels)}, and {is best against the published ideas in Overall, Indirect and ASSD}. {On indirect targets, the cost grows to about two IoU points, and \ours stays more than ten points above \mClassMean and \mEM.
\mEM, far above \mClassMean overall, falls below it there.}

\subsection{Learning from Real Fragments}
\label{sec:exp:main}

\input{fig/fig_samples}

{On the 4 public datasets, whose fragments never align, one model completes each case, transfers labels from simulation meshes to imaging datasets and generates whole hearts. Unlike simulated fragments, these datasets also differ in cohort, field of view and labeling protocol. A case therefore reveals its source more easily.}

\paragraph{Completing Imaging-Derived Structures.}
{\ours completes every case of the four datasets with the structures its dataset never annotated (\cref{tab:inthewild}). Among the published baselines and \ours, it has the highest reported whole-heart pass rate and IoU in each reference group. \mCSDI, which differs only in the training mask, {passes the rules as often} but is about three IoU points less accurate on the holdout and silver chambers.}

{Withholding the chambers costs \ours nine to ten IoU points and \mEM twice as much, although \mEM is the most accurate with the chambers annotated. With a frame from the visible structures, \ours stays at least 3 IoU points above \mEM and 5 above \mClassMean (Supp.~D.4). \Cref{fig:samples} fixes the observations and camera while varying sampling noise; Sample~1 is the \ours completion in \cref{fig:completion}.}

\parag{Label Transfer from Simulation Meshes.}

\input{tab/tab3_hd50}

{Completion transfers labels across datasets: the same model completes the 16 structures that only \HD carries, on every test case of \IC and \WHS, which share the ventricles and myocardium with \HD, and of \TS, which shares none. \Cref{tab:hd50} reports the valve planes {and} orifice caps; Supp.~C.3 preserves the full comparison, including {vessel stumps,} walls and GH (regression), and Supp.~E shows completions. \textbf{\mTransplant} copies the 16 structures of the nearest \HD training case after aligning the shared structures (the heart on \TS), the simplest atlas propagation~\cite{iglesias2015}. Valve planes pass for most methods. The orifice caps separate them: \ours has the highest cap pass rate across all three sources, including against PPCA-EM with $T$ selected per column on validation. PPCA-EM has higher valve-plane pass rates on \IC and \WHS.}

{Learned walls almost always fail the wall rules, while \textbf{\mGeom}, a fixed-thickness shell around the case's chambers following the pipeline that produced \HD~\cite{solislemus2026}, nearly always passes on \IC and \WHS (Supp.~C.3).}

\parag{Generation.}
\label{sec:exp:generation}

\input{tab/tab4_bare_generation}

{No training case has all 29 structures, yet} without any condition{,} \ours samples hearts with all {of them}; they pass the rules of all
imaging-derived structures at once more often than the linear \mEM{}'s in every seed (\cref{tab:bare}; samples in Supp.~E). {\mEM wins per-structure fidelity because fidelity scores structures separately; the rules} score how the structures of a sample fit together{, and} for all 26 non-wall structures, 29.3\% of our samples pass against 5.0\% for \mEM (Supp.~C.4).
\mCSDI passes the rules as often as \ours, with samples
farther from the test cases and less diverse. Our samples are less diverse than the reference cases, and with the walls included no sample passes every rule.

\subsection{Analysis and Discussion}
\label{sec:analysis}
\label{sec:exp:ablation}
\input{tab/tab_ablation}
\input{tab/tab_analysis}
\input{tab/tab_userstudy}

\paragraph{User Study.}
\label{sec:exp:userstudy}

A cardiac surgeon {(clinical fellow and cardiac surgery specialist, 10 years of practice)} rated 60 pairs of anony\-mized results in a blinded study ({\cref{tab:userstudy};} Supp.~D.9). For each
pair, the surgeon chose the more anatomically plausible heart or answered ``both poor.'' Among the {answers} that prefer one of the two results, the surgeon preferred \ours to \mEM in 14 of 14 for completion
and in 13 of 16 for generation. Against \mRegress, the preference was weaker (13 of 17), and it did not extend to
two further questions, on the shapes of the individual structures and on how the completed structures join the
observed structures.

\parag{Ablation.}
Treating a missing structure as a known empty shape, so that it can serve as condition and target, collapses completion, transfer and generation (\cref{tab:ablation}). Mixed tasks beat single-target and joint-only training in every column, with or without isolation. Isolation matters
little with mixed tasks, provided a missing structure is never a condition or a target, but doubles the mesh-only pass rate under single-target training. {Without Stage~2, \mStageOne fails on the indirect targets. \mRegress passes fewer rules (Supp.~D.3) and cannot sample.} {Unlike on simulated fragments, where \mRegress is the most accurate, on real fragments it falls behind on the slab scans that differ most from the other datasets.} Dataset sampling, joint share and the derived heart and aorta change completion by at most 1.5
points and generation slightly; without these labels, generation improves (Supp.~B).

%% file: fig/fig3_coverage.tex
\begin{figure*}[t]
  \centering
  \includegraphics[width=0.88\textwidth]{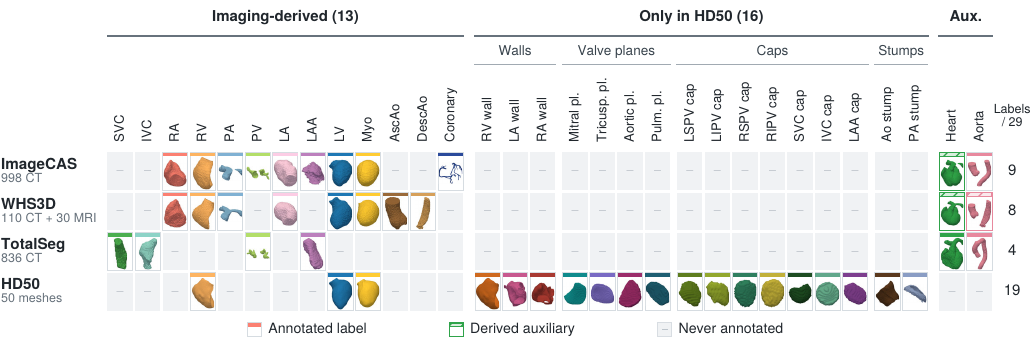}
  \caption{\textbf{Four Datasets Provide Complementary Annotation Fragments.}
    Annotated cells show each structure in the dataset's case of \cref{fig:completion} (for \HD, Supp.~E), oriented and scaled per cell.
    No case carries all 29 structures, and \TS and \HD share none. Abbreviations, definitions and more examples in Supp.~A.2.}
  \label{fig:coverage}

\end{figure*}

%% file: tab/tab1_controlled.tex
\begin{table}[t]
\centering
\scriptsize
\setlength{\tabcolsep}{2.4pt}
\begin{tabular}{@{}lcccc@{}}
\toprule
& \multicolumn{2}{c}{IoU $\uparrow$} & & Diversity \\
\cmidrule(lr){2-3}\cmidrule(lr){5-5}
Method & Overall & Indirect & ASSD $\downarrow$ & $1-$IoU \\
\midrule
\mClassMean~\cite{iglesias2015} & 43.0 & 30.2 & 4.38 & 0.0 \\
\mEM~\cite{tipping1999,ilin2010} & 53.9 & 28.5 & 2.93 & 0.0 \\
\midrule
\ours & {\textbf{54.3}\pmsd{0.4}} & {\textbf{40.6}\pmsd{0.6}} & {\textbf{2.64}} & 18.1\pmsd{0.3} \\
\midrule
\multicolumn{5}{@{}l}{\emph{{Fully observed} oracle: \ours trained on all ten labels}} \\
\mFull & 55.3\pmsd{0.9} & 42.7\pmsd{1.3} & 2.57 & 19.8\pmsd{0.5} \\
\bottomrule
\end{tabular}
\caption{\textbf{{Learning from Simulated Fragments}} ({\IC,} 100 test cases). {Above the line: published ideas; below: {\ours; the oracle last. The variants of \ours are in Supp.~D.2.}} Stage~2 sees three pseudo-datasets that each
  expose part of the ten labels; the tokenizer sees all ten and the frame uses the complete heart; with a tokenizer trained on the fragments, \ours is as accurate (Supp.~D.2). IoU (\%): Overall merges three condition sets; Indirect (PA, LAA) as in \cref{sec:exp:setup}. ASSD in mm. \mEM: conditional mean, tuned on held-out training cases. Bold: best non-oracle result in the columns with an arrow.}
\label{tab:controlled}

\end{table}

%% file: tab/tab2_inthewild.tex
\begin{table*}[t]
\centering
\small
\setlength{\tabcolsep}{2.5pt}
{%
\begin{tabular}{@{}l ccc c cc c@{}}
\toprule
& & & & Never annotated: rule pass rate $\uparrow$
& \multicolumn{2}{c}{\IC holdout: IoU $\uparrow$}
& \TS silver: IoU $\uparrow$ \\
\cmidrule(lr){5-5}\cmidrule(lr){6-7}\cmidrule(lr){8-8}
Method & Cond. & Nonlin. & Gen. & Whole heart & Chambers & PV, LAA & Chambers \\
\midrule
\mClassMean~\cite{iglesias2015} & -- & -- & -- & 61.1 & 54.1 & 18.3 & 48.5 \\
\mEM~\cite{tipping1999,ilin2010} & \checkmark & -- & \checkmark & 50.2 & 57.5 & 15.4 & 52.3 \\
\mCSDI~\cite{csdi2021} & \checkmark & \checkmark & \checkmark & 74.4\pmsd{3.8} & 60.8\pmsd{1.4} & 24.0\pmsd{1.8} & 55.4\pmsd{1.1} \\
\midrule
\ours & \checkmark & \checkmark & \checkmark & \textbf{75.1}\pmsd{3.9} & \textbf{64.2}\pmsd{0.4} & \textbf{25.1}\pmsd{1.6} & \textbf{58.5}\pmsd{1.0} \\
\midrule
\multicolumn{8}{@{}l}{\emph{Oracle: the withheld structures annotated during training}} \\
\mVHS~\cite{chen2026vecheart} & \checkmark & \checkmark & -- & -- & 70.9\pmsd{0.4} & 42.0\pmsd{1.0} & 57.5\pmsd{0.3} \\
\ours & \checkmark & \checkmark & \checkmark & -- & 73.2\pmsd{0.4} & 41.3\pmsd{0.6} & -- \\
\bottomrule
\end{tabular}}
\caption{{\textbf{Completing Imaging-Derived Structures} (test, \%). The first three rows are baselines adapted from published ideas, followed by \ours and the oracle block. Whole heart: pass rate pooled over all 203 cases. The full comparison, including GH variants{, the per-structure pass rates (average over datasets: \mCSDI 93.8, \ours 93.5)} and the dataset breakdown, is in Supp.~D.3. Holdout and silver protocols: \cref{sec:exp:setup}. Chambers: RA, RV, PA, LA, LV and myocardium; PV: pulmonary veins; LAA: left atrial appendage. Cond.: uses the observed structures; Nonlin.: nonlinear; Gen.: samples new hearts. Bold: best among the published baselines and \ours, excluding oracles.}}
\label{tab:inthewild}
\end{table*}

%% file: fig/fig4_completion.tex
\begin{figure*}[t]
  \centering
  \begingroup
  \setlength{\tabcolsep}{0.5pt}
  \fontsize{7}{8}\selectfont
  \newcommand{\NCPairFour}[4]{\includegraphics[viewport=11 #3 #2 #4,clip,height=41pt]{asset/fig4_panels_#1.pdf}}
  \newcommand{\NCAnnotatedFour}[2]{\includegraphics[viewport=9 #1 52 #2,clip,height=41pt]{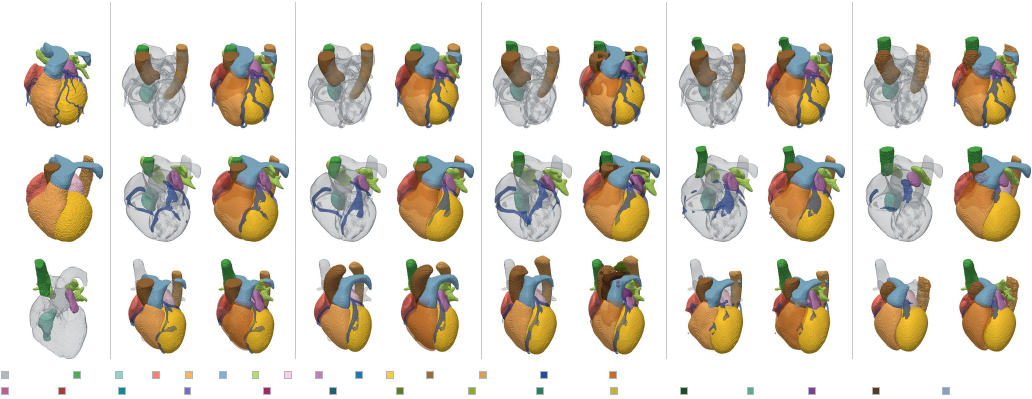}}
  \newcommand{\NCHeadFour}[1]{{\shortstack{#1\\{\fontsize{6}{7}\selectfont Gray\hspace{7pt}Color}}}}
  \begin{tabular}{@{}cc*{6}{c}@{}}
  & {Annotated} & \NCHeadFour{Class mean} & \NCHeadFour{PPCA-EM} & \NCHeadFour{CSDI masking} & \NCHeadFour{GH-Reg} & \NCHeadFour{GH-Single} & \NCHeadFour{\textbf{GestaltHeart}} \\[1pt]
  \raisebox{8pt}{\rotatebox{90}{{\IC}}} & \NCAnnotatedFour{122.2}{175.2}
  & \NCPairFour{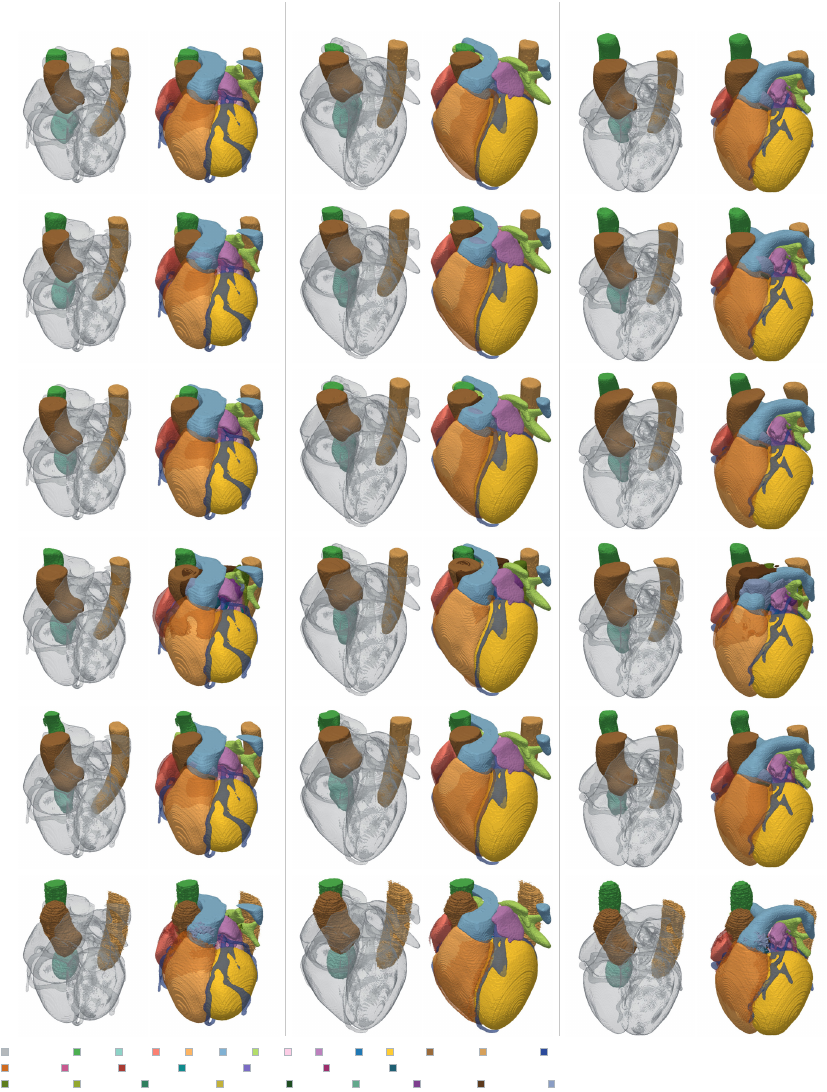}{136}{26}{104} & \NCPairFour{imagecas}{136}{107}{185} & \NCPairFour{imagecas}{136}{350}{428}
  & \NCPairFour{imagecas}{136}{269}{347} & \NCPairFour{imagecas}{136}{188}{266} & \NCPairFour{imagecas}{136}{431}{508.5} \\[2pt]
  \raisebox{8pt}{\rotatebox{90}{{\WHS}}} & \NCAnnotatedFour{69.2}{122.2}
  & \NCPairFour{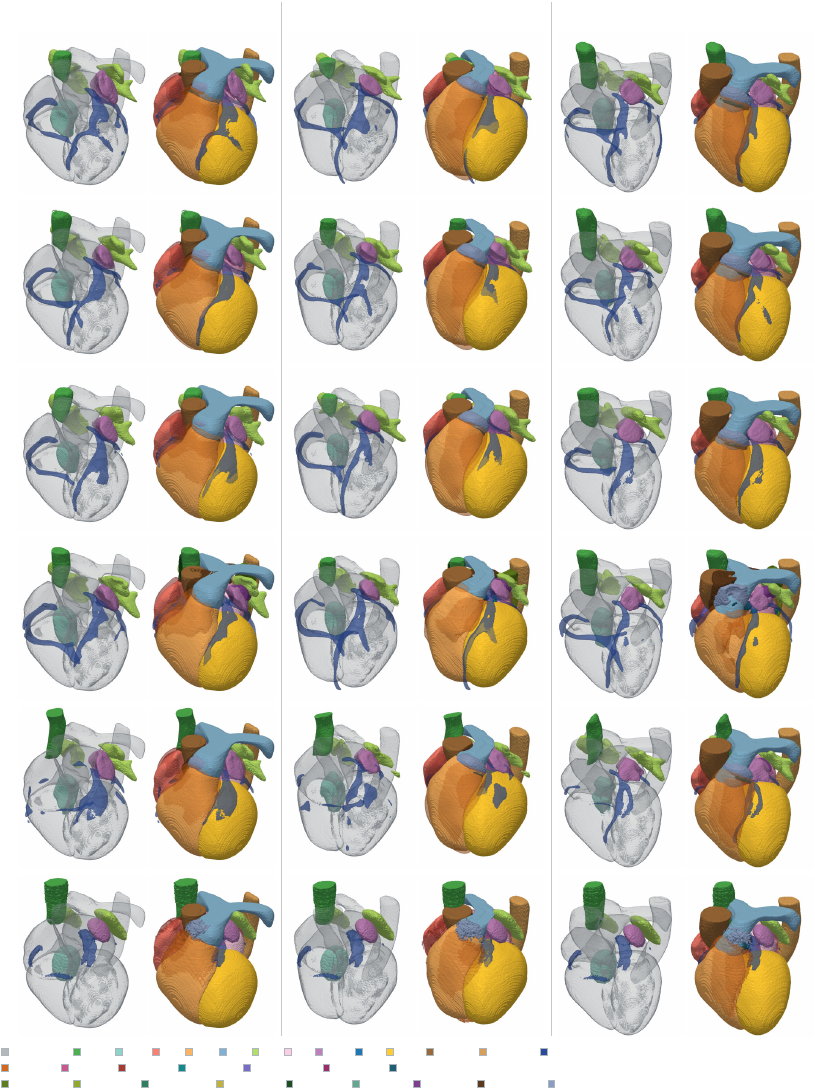}{134}{26}{104} & \NCPairFour{whs3d}{134}{107}{185} & \NCPairFour{whs3d}{134}{350}{428}
  & \NCPairFour{whs3d}{134}{269}{347} & \NCPairFour{whs3d}{134}{188}{266} & \NCPairFour{whs3d}{134}{431}{508.5} \\[2pt]
  \raisebox{8pt}{\rotatebox{90}{{\TS}}} & \NCAnnotatedFour{16.2}{69.2}
  & \NCPairFour{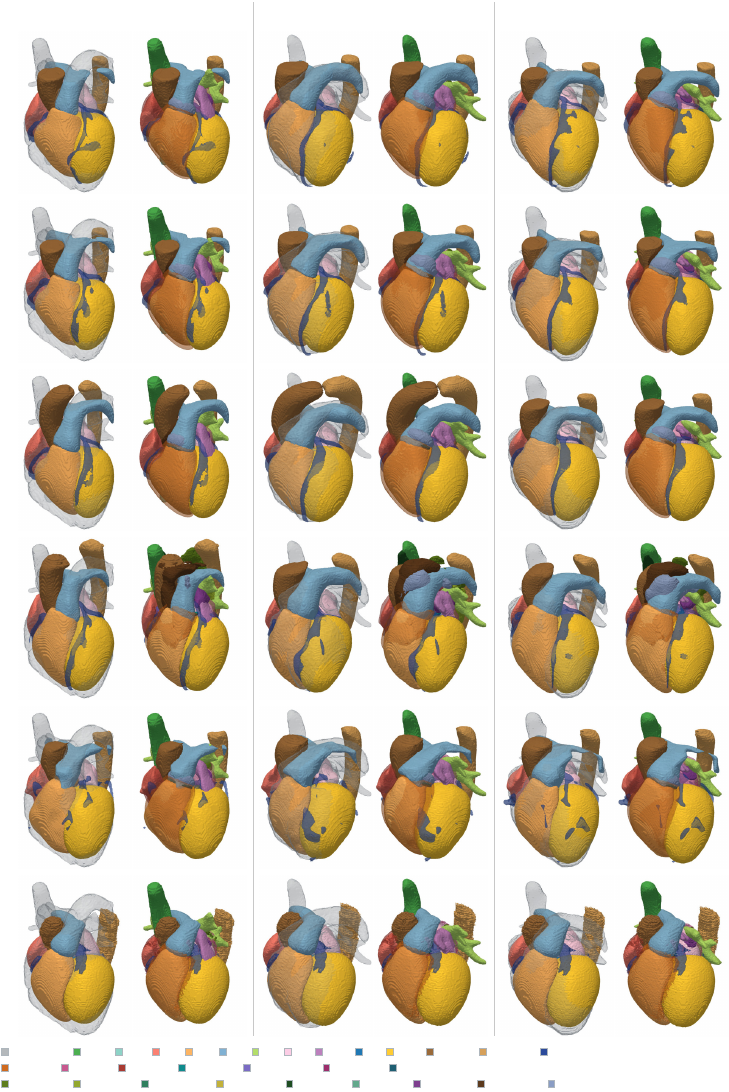}{120}{26}{104} & \NCPairFour{totalseg}{120}{107}{185} & \NCPairFour{totalseg}{120}{350}{428}
  & \NCPairFour{totalseg}{120}{269}{347} & \NCPairFour{totalseg}{120}{188}{266} & \NCPairFour{totalseg}{120}{431}{508.5}
  \end{tabular}
  \par\vspace{1pt}
  \includegraphics[viewport=0 0 495 16,clip,width=\textwidth]{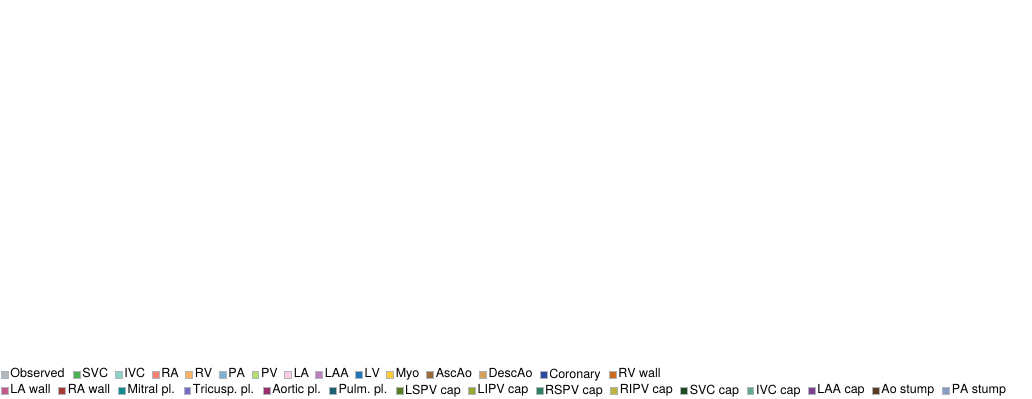}
  \endgroup
  \caption{{\textbf{Completing Structures Never Annotated.} One validation case per imaging dataset, its median by tokenizer reconstruction IoU, selected before inspection. \emph{Annotated}: available labels, not references for missing structures. Paired views show the same completion: \emph{Gray}, observed structures in gray and added imaging-derived ones in color; \emph{Color}, all structures in their legend colors, including added \HD structures. Observed structures are tokenizer reconstructions; the coarse \TS heart is gray. Panels reuse Case~1 from Supp.~E (learned models: seed~42; PPCA-EM $T=3$). The \ours column is Sample~1 of \cref{fig:samples}; CSDI was resampled for visualization. GH-Reg/GH-Single: regression/single-target variants. Translucency as in \cref{fig:teaser}.}}
  \label{fig:completion}
\end{figure*}

%% file: fig/fig_samples.tex
\begin{figure}[t]
  \centering
  \includegraphics[width=\linewidth]{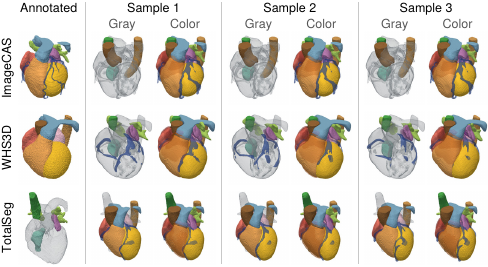}
  \caption{{\textbf{Repeated Completions.} The first three of five stored samples, in index order, for the validation cases in \cref{fig:completion} (\ours, seed-42 model). Sample~1 matches the \ours column of \cref{fig:completion}. Observed structures and camera stay fixed within each row; only the sampling noise changes. All five samples for these three cases and one \HD case, with close-ups, are in Supp.~E. Legend and translucency as in \cref{fig:completion}.}}
  \label{fig:samples}
\end{figure}

%% file: tab/tab3_hd50.tex
\begin{table}[t]
\centering\scriptsize
\setlength{\tabcolsep}{1pt}
{%
\begin{tabular*}{\linewidth}{@{}l@{\extracolsep{\fill}}cccccc@{}}
\toprule
& \multicolumn{2}{c}{\IC (100)} & \multicolumn{2}{c}{\WHS (14)} & \multicolumn{2}{c}{\TS (84)} \\
\cmidrule(lr){2-3}\cmidrule(lr){4-5}\cmidrule(lr){6-7}
Method & V & C & V & C & V & C \\
\midrule
\mClassMean~\cite{iglesias2015} & 94.0 & 39.9 & 92.9 & 42.9 & 94.0 & 43.0 \\
\mTransplant~\cite{iglesias2015} & 96.0 & 67.3 & 98.2 & 59.2 & 73.2 & 49.1 \\
\shortstack[l]{\mEM~\cite{tipping1999,ilin2010}\\ val-selected $T$} & \textbf{99.5} & 77.7 & \textbf{100.0} & 80.6 & 94.0 & 71.6 \\
\midrule
\ours & 97.6 & \textbf{86.2} & 96.4 & \textbf{88.2} & \textbf{94.1} & \textbf{79.1} \\
\bottomrule
\end{tabular*}}
\caption{{\textbf{Label Transfer from Simulation Meshes} (test; rule pass rate in \%). V: four valve planes; C: seven orifice caps. The full 16-structure comparison, including {the vessel stumps (main-table methods within 0.6 points),} walls, Geometric and GH (regression), is in Supp.~C.3. PPCA-EM selects $T\in\{0,1,3,10,30\}$ separately for each column on validation cases (Supp.~B); the corresponding TEST results are shown here. Bold: best among the methods shown, including ties.}}
\label{tab:hd50}
\end{table}

%% file: tab/tab4_bare_generation.tex
\begin{table}[tp]
\centering
\scriptsize
\setlength{\tabcolsep}{3pt}
\renewcommand{\pmsd}[1]{{\tiny$\pm$#1}}
\begin{tabular}{@{}l cc c c c@{}}
\toprule
& \multicolumn{2}{c}{{Per-structure fidelity}} & & {Rules $\uparrow$} & Diversity \\
\cmidrule(lr){2-3}\cmidrule(lr){5-5}\cmidrule(lr){6-6}
Method & MMD$^2\downarrow$ & 1-NN$\downarrow$ & Overlap$\downarrow$ & {Whole heart} & $1-$IoU \\
\midrule
\mClassMean~\cite{iglesias2015} & 0.298 & 99.7 & 1.18 & 0.0 & 0.0 \\
\mEM~\cite{tipping1999,ilin2010} & \textbf{0.068} & \textbf{68.9} & 2.01 & 19.0 & 66.7 \\
\mCSDI~\cite{csdi2021} & 0.266\pmsd{0.016} & 91.5\pmsd{0.6} & \textbf{1.35} & 38.7\pmsd{15.0} & 52.0\pmsd{1.7} \\
\midrule
\ours           & 0.180\pmsd{0.030} & 83.6\pmsd{0.3} & 1.95 & \textbf{39.5}\pmsd{11.7} & 60.8\pmsd{1.4} \\
\midrule
Reference       & -- & -- & 0.18--0.39 & --$^\ast$ & 70.9 \\
\bottomrule
\end{tabular}
\caption{\textbf{Unconditional Generation} ({all slots sampled jointly;} 200 samples per method and seed). Fidelity against the test cases;
  1-NN at chance 59.5. Overlap: share (\%) of imaging-derived voxels claimed twice or more, on eight samples of seed 42 and nine validation references. {Rules: share (\%) of hearts whose 13 imaging-derived structures all pass.} Deterministic {methods}: one heart, copied 200 times{; per-structure rule rates and the variants of \ours: Supp.~C.4}. {Reference: the real labeled cases, scored with the same metrics (overlap on the nine validation references, diversity on the test cases).} $^\ast$Undefined. Bold: best among samplers.}
\label{tab:bare}
\end{table}

%% file: tab/tab_ablation.tex
\begin{table}[tp]
\centering
\scriptsize
\setlength{\tabcolsep}{1.2pt}
\renewcommand{\pmsd}[1]{{\tiny$\pm$#1}}
\resizebox{\linewidth}{!}{%
\begin{tabular}{@{}lccccccc@{}}
\toprule
& & Holdout & \multicolumn{2}{c}{Never annotated} & \multicolumn{2}{c}{Generation} & {Simulated} \\
\cmidrule(lr){3-3}\cmidrule(lr){4-5}\cmidrule(lr){6-7}\cmidrule(l){8-8}
Variant & Iso. & IoU $\uparrow$ & Imaging $\uparrow$ & \HD $\uparrow$ & MMD$^2\downarrow$ & 1-NN$\downarrow$ & {Indirect $\uparrow$} \\
\midrule
\ours            & \checkmark & 64.2\pmsd{0.5} & \textbf{94.5}\pmsd{1.0} & \textbf{72.7}\pmsd{0.4} & \textbf{0.173}\pmsd{0.027} & \textbf{83.5}\pmsd{0.4} & {40.6\pmsd{0.6}} \\
\midrule
\multicolumn{8}{@{}l}{\emph{Missing structures}} \\
w/o isolation    &            & \textbf{64.7}\pmsd{0.1} & 93.5\pmsd{1.1} & 71.0\pmsd{1.0} & 0.199\pmsd{0.009} & 85.5\pmsd{2.4} & {--} \\
as background    & \checkmark & 0.05\pmsd{0.04} & 14.7\pmsd{13.2} & 0.0\pmsd{0.0} & 1.084\pmsd{0.062} & 92.1\pmsd{2.9} & {--} \\
\midrule
\multicolumn{8}{@{}l}{\emph{Training tasks}} \\
\mSingle         & \checkmark & 55.7\pmsd{1.2} & 92.2\pmsd{1.6} & 71.5\pmsd{2.3} & 0.416\pmsd{0.142} & 98.6\pmsd{0.4} & {--} \\
\mSingle         &            & 51.7\pmsd{3.9} & 90.3\pmsd{1.4} & 35.8\pmsd{4.9} & 0.595\pmsd{0.041} & 99.0\pmsd{0.2} & {12.9\pmsd{2.6}} \\
\mJointOnly      & \checkmark & 51.5\pmsd{5.4} & 85.3\pmsd{1.0} & 70.0\pmsd{0.9} & 0.222\pmsd{0.021} & 88.0\pmsd{1.4} & {--} \\
\mJointOnly      &            & 59.0\pmsd{0.9} & 79.1\pmsd{6.8} & 69.2\pmsd{0.3} & 0.446\pmsd{0.354} & 90.7\pmsd{5.8} & {--} \\
\midrule
\multicolumn{8}{@{}l}{{\emph{Two stages and diffusion}}} \\
{\mStageOne} & {--} & {--} & {--} & {--} & {--} & {--} & {4.5\pmsd{1.3}} \\
{\mRegress}  & {\checkmark} & {63.9\pmsd{1.2}} & {89.4\pmsd{0.7}} & {70.2\pmsd{0.1}} & {0.361\pmsd{0.024}} & {99.6\pmsd{0.1}} & {\textbf{43.3}\pmsd{0.6}} \\
\bottomrule
\end{tabular}}
\caption{\textbf{Ablation} (\%; three seeds). {Simulated: indirect IoU on \IC test cases (\cref{tab:controlled}); other columns: four datasets, validation.} Holdout: IoU of the \IC chambers (as in \cref{tab:inthewild}). Never annotated: rule pass rate (Supp.~C.2); {\HD: all 16 structures, including walls (full results in Supp.~C.3); \cref{tab:hd50} displays only the {valve planes and caps}.} Generation: as in \cref{tab:bare}{; \mRegress yields one heart}. Iso.: isolated inactive slots. {Variants} as in \cref{sec:exp:setup}. {--: not run.} Bold: best in each column.}
\label{tab:ablation}
\end{table}

%% file: tab/tab_analysis.tex
\begin{table}[tp]
\centering
\scriptsize
\setlength{\tabcolsep}{2.6pt}
\begin{tabular}{@{}llcccc@{}}
\toprule
& & \multicolumn{2}{c}{IoU $\uparrow$} & \multicolumn{2}{c}{ASSD (mm) $\downarrow$} \\
\cmidrule(lr){3-4}\cmidrule(lr){5-6}
Method & $n_X$ & direct & indirect & direct & indirect \\
\midrule
\mEM~\cite{tipping1999,ilin2010}, with bridge & 40  & 64.9 & 59.3 & 2.84 & 3.41 \\
\mEM{~\cite{tipping1999,ilin2010}}, without bridge  & 40  & 64.8 & 50.4 & 2.84 & 4.45 \\
\mClassMean~\cite{iglesias2015} & 40  & 50.7 & 50.7 & 4.36 & 4.36 \\
\midrule
\ours, with bridge    & 40  & 61.8\pmsd{0.2} & 64.3\pmsd{0.5} & 3.20 & 2.78 \\
\ours, without bridge & 40  & 61.6\pmsd{0.3} & 57.1\pmsd{1.7} & 3.22 & 3.62 \\
\midrule
\multicolumn{6}{@{}l}{\emph{Oracle: all ten labels annotated in every training case}} \\
\mEM{~\cite{tipping1999,ilin2010}}                  & 798 & 71.3 & 76.7 & 2.15 & 1.65 \\
\mFull                 & 798 & 64.2\pmsd{1.0} & 67.2\pmsd{0.5} & 2.84 & 2.46 \\
\bottomrule
\end{tabular}
\caption{\textbf{Cutting Co-occurrence inside \IC} (100 validation cases; IoU in \%). $X=$\{RA, PA, LA\} is annotated
  in $n_X$ cases with $A=$\{RV, LV, myocardium\}. $B=$\{PV, LAA, aorta\} co-occurs with $A$ (with bridge) or never
  (without). The cut also halves $B$ annotations; with the counts matched, the bridge still adds 5.7 indirect IoU points. With the frame estimated from $B$ alone, it adds 5.2 (Supp.~D.5). Direct: $X$ from $A$; indirect: $X$ from $B$. \mEM: best of five iteration counts on the evaluated cases, an upper bound.}
\label{tab:cut}

\end{table}

%% file: tab/tab_userstudy.tex
\begin{table}[tp]
\centering
\footnotesize
\setlength{\tabcolsep}{2pt}
{\begin{tabular*}{\linewidth}{@{}l@{\extracolsep{\fill}}lcccccc@{}}
\toprule
& & \multicolumn{2}{c}{Overall} & \multicolumn{2}{c}{Structures} & \multicolumn{2}{c}{Junction} \\
\cmidrule(lr){3-4}\cmidrule(lr){5-6}\cmidrule(lr){7-8}
Task & Compared with & Pref. & $p$ & Pref. & $p$ & Pref. & $p$ \\
\midrule
Completion & \mEM~\cite{tipping1999,ilin2010} & 100 & $<$0.001 & 88 & 0.07 & 93 & 0.002 \\
Generation & \mEM~\cite{tipping1999,ilin2010} & 81 & 0.021 & 90 & 0.021 & -- & -- \\
\midrule
Completion & \mRegress & 76 & 0.049 & 62 & 0.58 & 44 & 0.80 \\
\bottomrule
\end{tabular*}}
\caption{{\textbf{User Study} (one cardiac surgeon, blinded; 20 pairs per comparison). Pref.: share (\%) of the
  decisive answers that prefer \ours; $p$: two-sided exact sign test. Overall: the more anatomically
  plausible heart; Structures: the better shapes of the individual structures; Junction: the completed structures join
  the observed ones better. Details in Supp.~D.9.}}
\label{tab:userstudy}
\end{table}

%% file: tex/analysis.tex
\paragraph{Shared Structures Support Indirect Completion.}
Removing the co-occurrence bridge lowers indirect completion by about seven IoU points, and by about six after
matching per-structure annotation counts; \mEM depends on it as well (\cref{tab:cut}; Supp.~D.5).

\parag{The Model Uses Its Conditions.}
Given another case's observed structures, our completions of the held-out chambers agree with
the reference less than \mClassMean does and about as well as the other case's own chambers, while \mEM changes
less (Supp.~D.6): these completions follow the given structures rather than an average heart.

%% file: tex/conclusion.tex
\section{Conclusion}
\label{sec:conclusion}

\ours learns one model of cardiac anatomy from {annotation fragments, datasets} that each annotate only some structures, treating unannotated ones as unobserved{. It} completes each case, {transfers labels across datasets, such as} the valve planes and orifices of simulation meshes {to imaging cases}, and generates whole hearts.

\parag{Limitations and Future Work.}
Coronary arteries come out thicker than annotated (Supp.~D.1), and completed \HD walls fail their rules even on \HD's own
cases; a representation for thin, layered structures and a frame computed without the walls (Supp.~D.8) may help. Labels may overlap, and generated pulmonary arteries often fragment (Supp.~C.1). Completions of imaging-derived structures follow the observed ones
(Supp.~D.6--D.7), but a completed structure remains a candidate. Our rules test geometric plausibility, and the
blinded user study with one cardiac surgeon (Supp.~D.9) tests anatomical plausibility; neither tests
patient-specific accuracy. Only some structures have patient references; how
well the mesh-only structures match the patient on the imaging cases is untested, and on the five \HD test cases the
orifice caps that \ours completes are about as close to other cases as to their own (Supp.~D.6). We have not run
simulations on our outputs. {Besides, any} dataset annotating {other} structures could be added.

%% file: tex/acknowledgments.tex
\section*{Acknowledgments}

This work was supported by ELLIS Institute Finland and School of Electrical Engineering, Aalto University, and in
part by the Research Council of Finland through Academy Project 376209 and in part by Business Finland through Rise
to Challenge (FINe-Health Foundry). We acknowledge the computational resources provided by Aalto Science-IT through
the Triton cluster. We also acknowledge CSC -- IT Center for Science, Finland, for providing access to LUMI, owned by
the EuroHPC Joint Undertaking and hosted by CSC Finland in collaboration with the LUMI consortium.
W.B. acknowledges the support of BHF New Horizons Grant (NH/F/23/70013) and EPSRC CVD-Net Programme (EP/Z531297/1).

%% file: tex/llm_usage.tex
\section*{Use of Large Language Models}

Three large language model (LLM) tools supported this work: Gemini (Google), Claude (Anthropic) and ChatGPT (OpenAI). Claude and ChatGPT, through their coding agents Claude Code and Codex, helped generate and revise code under the authors' direction. The tools also pointed us to related studies, including recent preprints, and commented on drafts, both with reviewer-style feedback and with suggestions on grammar, phrasing and clarity.

The research ideas, method, code frameworks and experimental design were developed by the authors, who also conducted all the experiments. When the feedback proposed further analyses, such as ablations of individual components, or asked for a closer look at a comparison or an explanation, the authors decided whether and how to follow up and drew the conclusions from the experimental evidence. The authors also decided which references and baselines to include.

The authors checked each kind of contribution in its own way. They reviewed and tested the code before adopting it, compared each cited work with its original source to confirm that it supports the statement citing it, and revised suggested wording before use. Every reported number comes from experiments run for this study and was compared with the experimental records, and none of the data or results came from an LLM.

The authors are accountable for the content and accuracy of the final manuscript, including its figures and tables.

%% file: tex/suppl.tex
\clearpage
\supplementtitle
\renewcommand{\thesection}{\Alph{section}}
\renewcommand{\thetable}{S\arabic{table}}
\renewcommand{\thefigure}{S\arabic{figure}}
\renewcommand{\thealgorithm}{S\arabic{algorithm}}

\startcontents[supp]
\makeatletter
\renewcommand*\l@section[2]{\addpenalty\@secpenalty\addvspace{1em plus 1pt}%
  \setlength\@tempdima{1.75em}\begingroup\parindent\z@\rightskip\@pnumwidth\parfillskip-\@pnumwidth
  \leavevmode\bfseries\advance\leftskip\@tempdima\hskip-\leftskip
  #1\nobreak\hfil\nobreak\hb@xt@\@pnumwidth{\hss #2}\par\endgroup}
\renewcommand*\l@subsection{\@dottedtocline{2}{1.5em}{2.55em}}
\makeatother
\noindent\textbf{Contents}\par\smallskip
\printcontents[supp]{}{1}{\setcounter{tocdepth}{2}}
\bigskip

\noindent\Cref{supp:data} describes the data, \cref{supp:impl} the implementation and the baselines,
\cref{supp:eval} the evaluation protocol and the anatomical rules, \cref{supp:results} additional results, and
\cref{supp:gallery} additional qualitative results.

\section*{Ethics Statement}
\phantomsection\addcontentsline{toc}{section}{Ethics Statement}
\label{supp:ethics}

\paragraph{Public Data.}
All imaging and mesh data come from public, de-identified releases: \IC~\cite{zeng2023imagecas,hansen2025},
\WHS~\cite{zhuang2019multivariate}, \TS~\cite{wasserthal2023} and \HD~\cite{solislemus2026}. Their ethics approval
and consent are those of the original releases. This work collected no new patient data.

\paragraph{User Study.}
The user study (\cref{supp:userstudy}) has one rater, a cardiac surgeon who is a co-author of this paper. It
therefore involved no participants other than the authors, and no ethics review was carried out. The surgeon took
part knowing how the study works and agreed that the ratings, the final free-text comment and the views in
\cref{supp:structures} are reported in this paper. The study website recorded the answers, this comment and the
response times. The surgeon took no part in developing the methods or preparing the pairs, and saw the results for
the first time in the study.

\section{Data}
\label{supp:data}

\paragraph{Intended Use.}
\ours is meant to help modelers build heart models for simulation and virtual cohorts~\cite{niederer2020}. A completed structure is {sampled given} the observed ones {and does not measure} the patient; only some
structures have patient references (Tables~2 and~3 of the main paper). Before simulation, the decoded voxel labels
still have to be made exclusive (\cref{tab:supp:exclusive}) and meshed, and the walls have to pass their rules
(\cref{supp:walls}); we have not run simulations. Segmenting images first would not fill every gap: none of the three imaging
datasets annotates the 16 mesh-only structures (\cref{tab:supp:structures}), \HD has no images, and the 21 of the 84
\TS test scans that cover only a slab of the heart (\cref{supp:A3}) do not show the structures outside it.

\subsection{Datasets and Splits}

\begin{table*}[!t]
\centering
\footnotesize
\setlength{\tabcolsep}{2.5pt}
\begin{tabular}{@{}l>{\raggedright}p{1.6cm}c c>{\raggedright}p{2.4cm}>{\raggedright}p{4.5cm}c@{}}
\toprule
Dataset & Modality & Cases (train / val / test) & Native & Only in this dataset & Shared with other datasets & Voxel (mm) \tabularnewline
\midrule
\IC  & CT & 998 (798 / 100 / 100) & 10 & coronary arteries & \WHS: RA, RV, PA, LA, LV, Myo; \TS: PV, LAA, aorta; \HD: RV, LV, Myo & 0.614 (0.508--0.809) \tabularnewline
\WHS & CT 110, MRI 30 & 140 (112 / 14 / 14) & 8 & ascending and descending aorta & \IC: RA, RV, PA, LA, LV, Myo; \HD: RV, LV, Myo; \TS: derived heart and aorta only & 0.654 (0.518--0.890) \tabularnewline
\TS  & CT & 836 (668 / 84 / 84) & 6 & SVC, IVC, coarse heart & \IC: PV, LAA, aorta; \WHS: derived heart and aorta only & 0.756 (0.445--1.468) \tabularnewline
\HD  & meshes, no images & 50 (40 / 5 / 5) & 17\,+\,2 & 16 wall, valve-plane and orifice structures & \IC, \WHS: RV, LV, Myo & 0.605 (0.499--0.807) \tabularnewline
\midrule
Total & & 2,024 (1,618 / 203 / 203) & 29 (+2 aux.) & complete cases: 0 & & \tabularnewline
\bottomrule
\end{tabular}
\caption{\textbf{Datasets.} Native: number of structures annotated natively, counting the auxiliary heart and aorta
  where they are native; for \HD, 17 structures built from 21 of its 29 mesh tags plus the LV and RV pools filled
  from the mesh (derived, \cref{supp:processing}); the union is 29 structures plus the two auxiliary parents. Shared structures link the datasets;
  \WHS and \TS are linked only through the heart and aorta that we derive for \WHS, and \TS and \HD share no
  structure. Voxel: median (range) edge length after isotropic resampling.}
\label{tab:supp:data}
\end{table*}

The split is fixed once per dataset: \WHS is stratified by its source subsets, \HD by its three cohorts, and the
\TS validation and test cases are drawn from cases with silver chamber labels.

\paragraph{Label Sources.}
\IC~\cite{zeng2023imagecas} released coronary CT angiographies with coronary labels. Hansen
\etal~\cite{hansen2025} added whole-heart labels to these images: the chambers, myocardium, aorta and pulmonary artery
are TotalSegmentator segmentations~\cite{wasserthal2023}, the left atrial appendage comes from a network of their own,
and the pulmonary veins and coronary arteries are corrected labels. We use 998 of these cases, with the nine
non-coronary structures refined by NeAR~\cite{yang2022near} and the coronary arteries taken from the full-resolution
labels (\cref{supp:processing}). We use \WHS to denote our pool of 140 whole-heart label maps (110 CT, 30 MRI)
released by Zhuang and colleagues~\cite{zhuang2019multivariate,zhuang2016multi}: 32 CT angiographies from the 2008
Coronary Artery Centerline Extraction Challenge~\cite{schaap2009standardized}, 48 CT angiographies from the 2012
Coronary Artery Stenosis Detection Challenge~\cite{kirisli2013standardized}, and 30 CT plus 30 MRI cases from the 2013
Left Atrial Segmentation Challenge~\cite{tobongomez2015benchmark}. Raw label 822 is mapped to DescAo. This pool is distinct from the seven-label MM-WHS 2017 benchmark; ImHeart likewise includes DescAo in its WHS3D definition~\cite{yang2024imheart}. \TS takes six labels of the TotalSegmentator v2 dataset~\cite{wasserthal2023} (venae cavae,
pulmonary veins, left atrial appendage, heart and aorta), in which the heart is a single coarse label. Its silver
chambers are the six chamber labels that the earlier TotalSegmentator v1 dataset provides for the same scans (819 of
our 836 cases, including every validation and test case) and that v2 no longer contains. We treat them as silver
references with errors of their own: they never enter training, and we report agreement with those that pass a
quality check (\cref{supp:protocol4}). \HD~\cite{solislemus2026} provides tetrahedral four-chamber meshes of 50
patients built for simulation, without images: 26 controls and 24 patients with heart failure, 12 with a narrow and
12 with a wide QRS complex. These are the three cohorts of the split.

\subsection{The 29 Structures}
\label{supp:structures}

\input{tab/supp_structures}

\Cref{tab:supp:structures} lists the 29 structures, the datasets that annotate each, and the two auxiliary parents.
The 13 imaging-derived structures are the union of the labels of \IC, \WHS and \TS, and the 16 further structures
are labeled regions of the \HD meshes. Each case is completed with the structures its dataset does not
annotate: 20 for \IC, 21 for \WHS, 25 for \TS and 10 for \HD.
The 29 categories include blood pools, the LV myocardium, chamber walls, valve planes, orifice caps and vascular wall stumps;
the count does not imply voxelwise exclusivity. The auxiliary Heart and Aorta parents are not counted among
the 29 structures. Generated-label overlap is discussed in \cref{supp:rules,supp:walls}.

\paragraph{LA Label Scope.}
\IC provides separate LA, LAA and PV labels~\cite{hansen2025}, whereas \WHS maps raw label 420 to LA
without separate LAA or PV labels. We retain these source definitions without imposing a common boundary at
the appendage and pulmonary-vein openings; sharing the LA class does not establish identical anatomical extent.
Across all splits, the final canonical label maps have median LA volumes of 66.22\,mL
for \IC ($n=998$) and 83.73\,mL for \WHS ($n=140$).

\paragraph{Myocardium.}
Myo is the left ventricular myocardium including the interventricular septum in all three datasets that annotate
it. About a quarter of the RV cavity surface lies within 2\,mm of Myo (median 24.0\% in \IC, 24.1\% in \WHS and
25.5\% in \HD), so the RV cavity borders Myo along the septum; for the LV cavity the share is 88.8--92.4\%. In \HD,
69.3\% of the RV cavity surface lies within 2\,mm of the RV wall: the RV wall is the free wall, and the septum belongs
to Myo.

\begin{figure*}[!t]
  \centering
  \includegraphics[width=\textwidth]{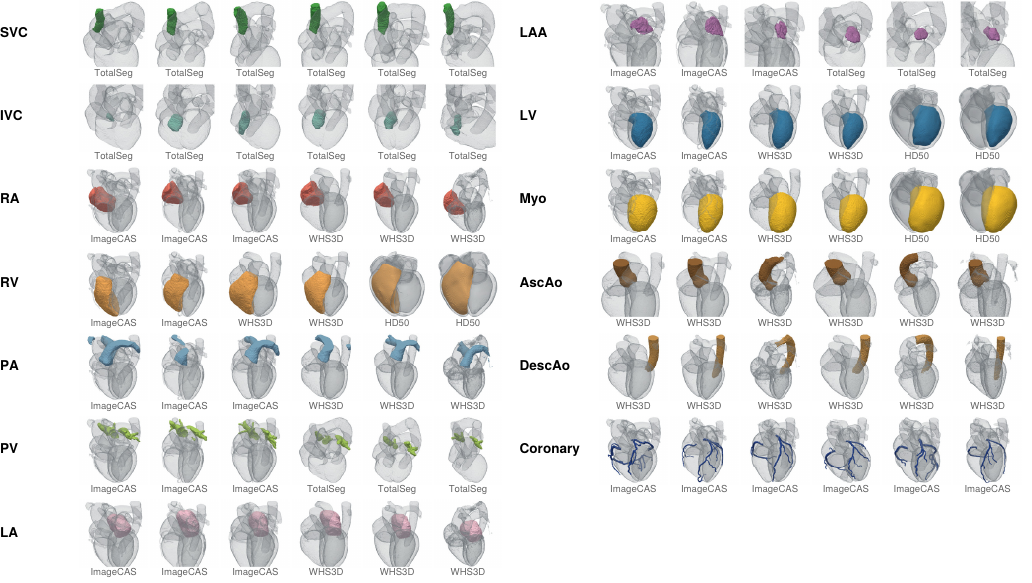}
  \caption{\textbf{The 13 Imaging-Derived Structures}, each in six training cases split evenly over the datasets
    that annotate it (dataset under each panel). Color: the structure; gray: the other labels of the case. The cases
    of a dataset are drawn at random with a fixed seed among its training cases; \TS scans covering only a slab of
    the heart are skipped. {All shown labels come from the datasets and none from our model. The RV and LV of \HD are filled from the mesh (\cref{supp:processing}).}}
  \label{fig:supp:gallery_img}
\end{figure*}

\begin{figure*}[!t]
  \centering
  \includegraphics[width=\textwidth]{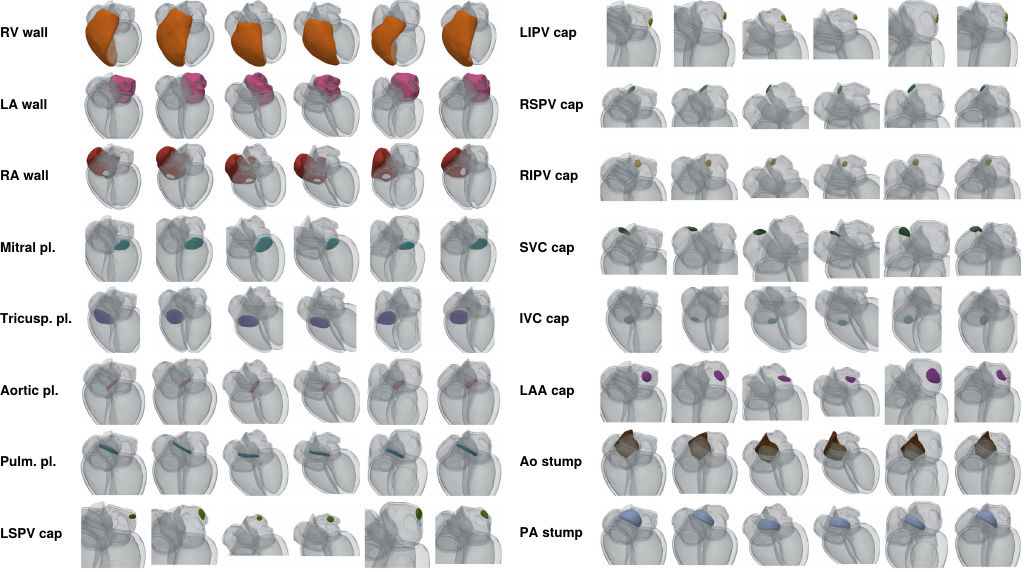}
  \caption{\textbf{The 16 Structures Only \HD Annotates}, in the same six \HD training cases in every row (chosen as
    in \cref{fig:supp:gallery_img}). Color: the structure; gray: the other labels of the case. Planes, caps and
    stumps are framed wider to show where they sit.}
  \label{fig:supp:gallery_hd}
\end{figure*}

\paragraph{Examples.}
\Cref{fig:supp:gallery_img,fig:supp:gallery_hd} show each structure in six training cases drawn from the datasets
that annotate it, so that the definitions can be compared across datasets by eye.

\paragraph{Origin of the \HD Structures.}
The \HD meshes were built for electrophysiology and mechanics simulations, and each mesh is tagged with the labels
that these simulations need~\cite{solislemus2026}. Because CT does not resolve the wall boundaries outside the
LV, the RV free wall and the atrial walls are grown from the blood pools at a fixed thickness, 3.5\,mm for the RV and
2\,mm for the atria~\cite{solislemus2026}; the source labels them as myocardium, and we keep the name \emph{wall} (see below).
The pipeline is based on an earlier one~\cite{strocchi2020}, which describes the other structures: thin planes close
the chambers at each inflow and outflow, at the four valves as a simplification because the CT images did not show the
valve leaflets, and where the veins and the appendage are cut from the atrial blood pools; the aorta and pulmonary
artery are cropped, leaving short wall segments. In the mechanics simulations of both pipelines, the valve planes are
made stiff to limit their deformation, and the vessel walls are passive~\cite{strocchi2020,solislemus2026}. The valve
planes and caps are thus modeling constructs rather than anatomical structures, and the stumps are vessel walls cut
short at the edge of the mesh; a cap spans the opening it closes and can overlap an imaging-derived lumen there
(\cref{supp:rules}). \Cref{tab:supp:structures} gives the role of each structure.

\paragraph{A Cardiac Surgeon's View.}
After rating the user study (\cref{supp:userstudy}), the surgeon was shown renderings of the 29 structures on one
\HD validation case, ten of them completed by \ours, together with their definitions. We described
\HD as meshes for electrophysiology and mechanics simulation and its planes, caps and stumps as cuts made for
modeling rather than anatomical terms, and asked about the definitions and names, not about the completed shapes. On
the imaging-derived structures, the surgeon noted that the left atrial appendage is part of the left atrium but found
a separate label understandable, saw no problem in one pulmonary-vein label beside four pulmonary-vein caps, and had
nothing to change in the definitions of the other eight (SVC, IVC, RA, RV, PA, AscAo, DescAo and Coronary). On naming,
the surgeon took \emph{myocardium} and \emph{ventricular wall} as two names for the same tissue, both understood, but
used in different contexts: \emph{wall} mainly to locate a region, as in the wall segments of echocardiography, and
\emph{myocardium}, as in MRI reports, when the function of the tissue is at issue, such as its motion, ischemia or metabolism. The surgeon
added that, clinically, the left heart (the left atrium and ventricle) includes both its cavities and its myocardium.
Asked whether the RV free wall and the atrial walls of \HD can be regarded anatomically as myocardium, the surgeon said
no, pointing to this difference in usage, and considered the point minor. The surgeon found the \HD structures
generally not often used, rather odd anatomically, and mainly definitions for electrophysiological labeling. The
surgeon regarded the valve planes as notional planes drawn from the annuli rather than real anatomical structures,
since the mitral and tricuspid valves are not planar: the mitral valve is a three-dimensional structure that changes
over the cardiac cycle, and its annulus alone is saddle-shaped. The surgeon thought the planes may matter most for
MRI, where flow and regurgitation are usually measured on planes through the aortic and pulmonary valves and rarely
through the atrioventricular ones. The surgeon could not see what the stumps are for and seldom uses the word \emph{stump}.

\paragraph{A Conjecture on the Caps.}
The surgeon also guessed that the orifice caps mainly serve radiofrequency ablation, which may require isolating the
pulmonary veins. We report this as the surgeon's conjecture only: the sources describe the caps as closing the atria
where the veins and the appendage were cut, and nothing in this paper depends on it.

\subsection{Processing}
\label{supp:processing}

\paragraph{Resampling and Orientation.}
Each annotation is resampled with linear interpolation to an isotropic $256^3$ grid in physical units with a margin
of ten voxels, so voxel sizes differ between cases (\cref{tab:supp:data}). Orientation is unified with discrete
operations only: \TS is mirrored along $x$, the \WHS MRI cases are permuted, and \HD is flipped anterior--posterior.
No continuous registration is applied.
During canonical preprocessing, we do not apply a shared rule to trim the \IC and \WHS PA labels at the main
pulmonary-artery bifurcation. Both include the proximal branches (\cref{fig:supp:gallery_img}) and have similar
extents: median volumes of 39.6 and 46.2\,mL and longest extents of 107 and 109\,mm in \IC and \WHS. The \WHS PA
labels are more fragmented, with a median of six connected components against two in \IC.

\paragraph{Normalization.}
Each case is normalized by its heart $H_i$: the volume centroid of $H_i$ is moved to the origin and coordinates are
scaled by
\begin{equation*}
  s_i=\frac{1.96}{k\,|H_i|^{1/3}},
\end{equation*}
where $|H_i|$ is the heart volume and $k$ is the median ratio of the heart's longest extent to $|H_i|^{1/3}$ over
\IC training cases, so that a typical heart spans $[-0.98,0.98]$. $H_i$ is the union of the chambers, pulmonary
artery and myocardium where these are annotated (\IC, \WHS), the coarse heart label of \TS, and the filled walls and
blood pools of \HD. Structures that extend beyond the unit cube are kept. Because the frame is computed from the
heart, hiding a chamber for evaluation still leaves its extent in the frame (\cref{supp:frame}), while never-annotated
structures are unaffected. The frame depends on a withheld structure only if that structure is part of $H_i$. In \IC
and \WHS the pulmonary veins and the appendage are not, so in the holdout of these two, where all six structures of
$H_i$ stay visible, the frame carries nothing beyond the conditions; the same holds for the silver chambers of \TS,
whose frame comes from the observed coarse heart label. $H_i$ only sets the frame and is distinct from the auxiliary
heart label described next, which \HD does not have.

\paragraph{Derived Parents.}
A derived parent is a coarse parent of the main paper (the heart or the aorta) that we build from a dataset's parts
rather than take from its labels.
For \IC and \WHS the heart is the morphological closing (radius 1\,mm) of the union of the chambers, pulmonary artery
and myocardium, and for \WHS the aorta is the union of its ascending and descending parts.
Their coverage varies across cases, so this parent does not imply the same anatomical extent as the native aorta labels in \IC and \TS.
The \WHS AscAo and DescAo touch in only 34 of 140 cases, so the derived aorta usually has a gap at the arch. Median
aorta volumes and longest extents are 93.1\,mL and 119\,mm for the derived \WHS aorta, 90.7\,mL and 135\,mm in \IC,
and 186.7\,mL and 174\,mm in \TS. Derived parents are never
generation targets. In the four-dataset model neither parent is reported as a result: both serve as auxiliary
training labels only. The {simulated-fragment} \IC setting (\cref{supp:A4}) instead uses the native \IC aorta as one of its ten
targets.

\paragraph{Thin Structures and \HD.}
Linear resampling with a threshold of 0.5 can cut thin necks, so a resampled mask may break into more pieces than its
source. We skeletonize the source mask, map the skeleton onto the target grid, draw 6-connected polylines between
adjacent skeleton points and add them to the mask; this repairs the pulmonary veins and left atrial appendage of \IC
and \TS. The \IC coronary arteries are resampled from the full-resolution labels, keeping the components that the
refined labels keep, and repaired with the skeletons of both. The repair adds a few tens of voxels per structure and
changes median volumes by at most 0.23\%. The \HD meshes are rasterized: a voxel belongs to a tetrahedron when its
center lies inside it. The Bachmann bundle is split between the two atrial walls.
Each tetrahedron carries one of 29 tags. Twenty-one, including the Bachmann bundle, form the 17 \HD structures of
\cref{tab:supp:structures}, with three endocardial layers merged into the myocardium or RV wall that they line. The
other eight are not kept as structures: seven narrow bands next to the orifice caps and a layer at the
atrioventricular junction. The 37 labels of the pipeline that produced \HD~\cite{solislemus2026} (Sec.~1 of the main paper) are those of its segmentation stage; the mesh drops the 13 blood-pool labels and adds the three endocardial layers, the Bachmann bundle and the atrioventricular layer. The enclosed blood pools, found by filling the union of all 29 tags, give the left and
right ventricles (derived).
The derived LA pool extends to the pulmonary-vein and appendage caps, and the RA pool to the caval caps.
We keep these atrial pools out of training to avoid mixing different atrial extents in the shared LA and RA labels
without a validated trimming procedure. They serve as references for the wall rules and in the heart volume.
A consequence is that an \HD case annotates no atrium, and it has no vessel lumen either. The atrial walls, the seven
caps and the two stumps therefore never appear in a training case together with a structure that their rules relate
them to (\cref{tab:supp:rules_hd50}), and each valve plane appears with only one of its two partners, the ventricle.
The data link these structures to the atria and vessels of the imaging datasets only through the three shared
structures (RV, LV and myocardium) and the common frame.

\paragraph{Adding a Dataset.}
The four datasets already differ in modality (CT, MRI and simulation meshes), in the structures they annotate (4 to 19
of the 29) and in size (50 to 998 cases), and one pair shares no structure (\cref{tab:supp:data}); each entered the
pool through the steps above. A further dataset would go through the same steps: its labels or meshes are resampled or rasterized to the grid,
oriented with discrete operations and normalized by the heart, for which any annotation that gives the heart's extent
serves (the coarse heart label of \TS, the filled meshes of \HD); without one, the frame would have to be estimated
from the annotated structures, which we test only at inference (\cref{supp:frame}). A structure that no dataset
annotates yet gets a slot of its own, as the 16 \HD structures did. Both stages are then trained as before, each on
the annotated structures of a case (\cref{supp:impl}): the new cases need not be complete, and no dataset is
registered to another. What the pool gains depends on the structures that the new dataset shares with it
(\cref{tab:supp:data}). Inside \IC, cutting the co-occurrence of two groups of structures lowers indirect completion
by about seven IoU points (Table~7 of the main paper; \cref{supp:A5}). \HD, which shares three structures with \IC and
\WHS and none with \TS, has its 16 structures completed on all three {(Table~4 of the main paper: valve planes and most caps pass their rules; wall and stump results are in \cref{tab:supp:hd50_full_test_20261116}).} \HD contributes 40 of the 1,618 training cases, and whether its
cases are repeated within an epoch changes the validation results little (\cref{tab:supp:sampling}). Adding a
dataset means training both stages on the enlarged pool.

\section{Implementation and Baselines}
\label{supp:impl}

\paragraph{Tokenizer.}
Each structure is given as 16{,}384 points sampled on its surface. A shared encoder maps the points of one structure
to 384 latent tokens: learned queries cross-attend to Fourier-embedded points, followed by self-attention, over 11
blocks. A normalized bottleneck and a small token/channel MLP codec compress each latent to $96\times96$, the
representation that the generative model uses. The decoder decompresses the tokens and predicts the signed distance
at a query point by cross-attention. The tokenizer regresses truncated signed distances at surface, near-surface,
volume and uniform query points, with auxiliary occupancy terms, on annotated structures only. Signed distances are clamped
per structure in normalized units (0.38 for the thin structures, up to 0.95 for the heart); the regression terms at
surface, near-surface, volume and uniform points are weighted 1, 5, 1 and 1, the occupancy terms 0.05 and 0.02, a
multi-class cross-entropy 0.03, an overlap penalty 0.1 and a boundary term 1.5, and per-structure weights raise the coronary arteries (5), the
pulmonary veins and appendage (2.5) and the venae cavae (2). The multi-class and overlap terms act on the decoded
distances of the structures that a case annotates, at shared query points; they add no interaction to the encoder
or decoder, which process one structure at a time. Small adapters (hidden size 256) in the encoder and
decoder serve the pulmonary veins, appendage and coronary arteries. Training augments each case, as augmentation
only, with a random rotation, axis flips and a scaling in $[0.9,1.1]$, repeats \HD cases four times per epoch and runs 3{,}600 epochs with
AdamW (learning rate $3\cdot10^{-5}$, weight decay 0.05, 240 warm-up epochs and cosine decay to $2\cdot10^{-6}$) at
batch size 32 on eight GPUs (B300, then H200), about four days; we keep epoch 3{,}539, selected on validation.
In a shorter run of this recipe (300 epochs, one seed, two runs per variant), replacing six of the eleven encoder blocks by
blocks that attend across the annotated structures of a case changes the validation IoU at sampled query points from
71.1--71.3 to 68.7--69.1 on the 13 imaging-derived structures and from 39.6--42.0 to 47.4--49.5 on the 16 mesh-only
structures (five \HD cases). Neither variant has converged there (the full-length tokenizer reaches 89.8 and 87.6);
we keep the per-structure encoder, so that the tokens of a structure do not depend on which other structures its
dataset annotates.

\paragraph{Generative Model.}
Tokens are projected to 512 dimensions and summed with structure, token-position, state and noise-level embeddings;
an inactive slot carries only noise. Two Transformer blocks act within each structure, four learned queries pool each
structure into summary tokens, which receive the structure, state and noise-level embeddings once more, and four
global blocks attend over the summary tokens of active slots only. A context vector averaged over the condition
structures is added to this global memory, the tokens of every structure read the memory by cross-attention, and four
further within-structure blocks and a zero-initialized projection produce the output, which is zeroed for inactive
slots and read only at target slots. The model has 37.5M parameters.

\paragraph{Training.}
We fix $p_{\text{keep}}=0.75$, $\pi_{\text{single}}=0.25$, $\pi_{\text{joint}}=0.5$ ($0.25$ for the variant with a lower joint share) and a
coarse-to-fine share $\pcf=0.2$ ($0$ for \mJointOnly and without derived parents) before training; coarse-to-fine rows of cases whose dataset has
no derived parent fall back to single-target rows. Only \IC and \WHS have a derived parent, so about 10.5\% of the rows
of an epoch are coarse-to-fine. Because the coarse-to-fine draw comes first, the joint share of every row is 0.40
instead of 0.50, and for the \TS and \HD rows (828 of 1,738 per epoch) the fallback raises the single-target share
from 0.25 to 0.40. Noise levels follow $\log\sigma\sim\mathcal{N}(-1.2,1.2^2)$, with
$20\%$ of the rows drawn from $\mathcal{N}(0.5,1)$ to cover high noise levels, and
$\lambda(\sigma)=(\sigma^2+\sigma_{\text{data}}^2)/(\sigma\,\sigma_{\text{data}})^2$ with $\sigma_{\text{data}}$ set to
the measured standard deviation of the training latents. We train with AdamW (learning rate $10^{-4}$, batch size 16,
EMA $0.999$) for 4{,}800 epochs on one GPU and repeat \HD cases four times per epoch. Every 25 epochs we complete 29
validation cases (eight from each imaging dataset, five from \HD) with a 16-step sampler and keep the checkpoint with
the lowest relative error of the completed latents. One training run takes about 30 hours on one H200 GPU.
The main configuration was fixed before training, including the four-fold repetition of \HD cases; the other
variants are comparisons that select their checkpoints by the same criterion, and no choice is made among them.
\Cref{tab:supp:sampling} reports the variants with a lower joint share, without derived parents, with \WHS sampled
twice and without the repetition of \HD cases.

\input{tab/supp_ablation_sampling}

\paragraph{Training Examples.} \Cref{alg:rows} draws the condition and target sets of one training example.

\begin{algorithm}[t]
\caption{Condition and target sets of one training example. } 
\label{alg:rows}
\begin{algorithmic}[1]
\Require annotated structures $\cA_i$ without the derived parents; $\pkeep,\pisingle,\pijoint,\pcf$
\If{$u\sim\cU(0,1)<\pcf$}
  \State $(\cC,\cT)\gets$ a coarse-to-fine split if one exists, else a single-target split
\Else
  \State $\cS\gets\{c\in\cA_i: u_c<\pkeep\}$, $u_c\sim\cU(0,1)$; if $\cS=\emptyset$, keep one random $c$
  \State draw $m$ from \{single, joint, split\} with probabilities $(\pisingle,\pijoint,1-\pisingle-\pijoint)$
  \If{$m=$ single}
    \State $t\sim\cA_i$; $\cT\gets\{t\}$; $\cC\gets\cA_i\setminus\{t\}$
  \ElsIf{$m=$ joint \textbf{or} $|\cS|=1$}
    \State $\cT\gets\cS$; $\cC\gets\emptyset$
  \Else
    \State split $\cS$ at random into non-empty $\cC$ and $\cT$
  \EndIf
\EndIf
\State derived parents (\cref{supp:processing}): never in $\cT$. Outside coarse-to-fine splits, in $\cC$ exactly when $\cC\neq\emptyset$ and $\cT$ contains none of their parts
\State \Return $(\cC,\cT)$
\end{algorithmic}
\end{algorithm}

\paragraph{Sampling and Decoding.}
We integrate the probability-flow ODE with the second-order Heun sampler of EDM~\cite{karras2022elucidating}
(64 steps, $\sigma$ from 80 to 0.002, $\rho=7$, no stochastic churn) while condition slots stay clean; drawing the
latents of one heart takes about one second on one GPU. Latents are
decoded at the voxel centers of the $256^3$ grid, about a minute per heart, and a negative signed distance marks
the inside.
Stochastic methods draw five samples per request from the same five noise realizations.

\paragraph{Baselines.}
\begin{table*}[!tp]
\centering\scriptsize
\setlength{\tabcolsep}{3pt}
\begin{tabular}{@{}>{\raggedright}p{4.4cm}ccc>{\raggedright}p{8.3cm}@{}}
\toprule
Results & Rank & Scale & $T$ & Choice of the setting \tabularnewline
\midrule
\multicolumn{5}{@{}l}{\emph{Four datasets: 31 slots, fitted on the 1,618 training cases, $T\in\{0,1,3,10,30\}$}} \tabularnewline
{\cref{supp:A3}, dataset average; \cref{tab:supp:inthewild_full_test_20261116}, per dataset}; \cref{tab:supp:A3nat,tab:supp:tsslab} & 384 & 256 & 0 & {One value for the four dataset rates and their average}, best on
  the validation cases on average over them (alone, \IC and \WHS would take $T{=}3$) \tabularnewline
Tab.~3, whole heart; \cref{tab:supp:tsslab,tab:supp:wholeheart}; \cref{supp:userstudy} (C2) & 384 & 256 & 3 & Best on
  the validation cases \tabularnewline
Tab.~3, holdout chambers; \cref{tab:supp:A3ref,tab:supp:A8,tab:supp:A9} & 384 & 256 & 30 & Best on the validation
  cases; fitted without the withheld \IC structures, as the learned models \tabularnewline
Tab.~3, holdout PV, LAA; \cref{tab:supp:A3ref,tab:supp:A9} & 384 & 256 & 0 & As for the chambers \tabularnewline
Tab.~3, silver; \cref{tab:supp:A3ref} & 384 & 256 & 30 & Best on the validation cases \tabularnewline
{Tab.~4, validation-selected row} & 384 & 256 & {varies} & {Best validation rule pass rate separately for each dataset/group column, over $T\in\{0,1,3,10,30\}$. The test value of that $T$ is reported} \tabularnewline
{\cref{tab:supp:hd50_full_test_20261116}, diagnostic ranges}; caps in \cref{tab:supp:tsslab} & 384 & 256 & all & None: lowest and highest value over $T$ \tabularnewline
\cref{tab:supp:A8b,tab:supp:A7} & 384 & 256 & 0, 30 & None: both shown; the holdout groups are fitted as in
  Tab.~3 \tabularnewline
\cref{tab:supp:occl} & 384 & 256 & 3 & None: as for the whole heart \tabularnewline
Tab.~5; \cref{supp:gen,fig:supp:generation}; \cref{supp:userstudy} (G) & 384 & -- & 3 & Lowest MMD$^2$ and 1-NN on
  the validation cases \tabularnewline
\midrule
\multicolumn{5}{@{}l}{\emph{{Simulated-fragment} setting (\cref{supp:A4}): 10 slots, fitted on the 4,597 latents that the
  pseudo-datasets expose in the 798 training cases}} \tabularnewline
Tab.~2; \cref{tab:supp:A4} & 128--384 & 256, 1024 & 0--10 & Per condition set (per target in SD), lowest relative
  latent error on a held-out fifth of the cases of one pseudo-dataset (81 of 407, 11 of 56 or 67 of 335), over rank
  $\{64,128,192,256,384\}$, scale $\{1,4,16,64,256,1024\}$ and $T\in\{0,1,2,3,5,10\}$; then refitted on all
  fragments \tabularnewline
\cref{tab:supp:A4gen} & 384 & -- & 30 & Lowest MMD$^2$ on the validation cases, over $T\in\{0,1,3,10,30,100\}$
  \tabularnewline
\midrule
\multicolumn{5}{@{}l}{\emph{Cutting co-occurrence (\cref{supp:A5}): 10 slots, fitted on the 798 \IC training cases
  with the labels of each training design, $T\in\{0,1,3,10,30\}$}} \tabularnewline
Tab.~7; \cref{supp:A5} & 384 & 256 & 0--30 & Best per row and column on the evaluated validation cases: an upper
  bound \tabularnewline
\bottomrule
\end{tabular}
\caption{\textbf{\mEM Settings.} Tabs.~2--5 and 7 are those of the main paper. A case is one vector: the $96\times96$
  latents of the modeled slots, flattened and concatenated in slot order ($31\times9{,}216=285{,}696$ dimensions on
  four datasets, $10\times9{,}216=92{,}160$ within \IC); a slot that the case does not carry is missing. $T{=}0$ is PCA
  of the latents with each missing slot filled by its training mean; each of the $T$ EM iterations then ignores the
  missing slots. Completion returns the conditional mean of the requested slots given the observed ones, with the
  fitted residual variance multiplied by the scale (a larger scale pulls completions toward the mean): one
  deterministic output per request. Generation draws $\mu+Wz+\epsilon$ from the fitted mean $\mu$ and loadings $W$,
  with $z\sim\mathcal{N}(0,I)$ and $\epsilon$ at the unscaled residual variance, so no scale applies (--). Ranges give
  the values chosen across the tasks of a result.}
\label{tab:supp:em}
\end{table*}
\begin{table*}[!tp]
\centering\scriptsize
\setlength{\tabcolsep}{3pt}
\begin{tabular}{@{}>{\raggedright}p{3.7cm}c>{\raggedright}p{7.2cm}c>{\raggedright}p{3.9cm}@{}}
\toprule
Method & Tables & Trained on & Iso. & Output per request \tabularnewline
\midrule
\multicolumn{5}{@{}l}{{\emph{Published ideas, implemented in our setting}}} \tabularnewline
\mClassMean~\cite{iglesias2015} & 2--5, 7 & nothing: the mean training mask of each structure, thresholded at the
  median training volume{; in generation, the decoded mean training latent} & -- & one fixed shape \tabularnewline
\mTransplant{~\cite{iglesias2015}} & 4 & nothing: the nearest \HD training case, aligned by a similarity transform on the shared structures
  (on \TS, on the heart) & -- & one output \tabularnewline
\mGeom~\cite{solislemus2026} & {\ref{tab:supp:hd50_full_test_20261116}} & nothing: each wall is a shell of fixed thickness outside the case's own chamber &
  -- & one output \tabularnewline
\mEM~\cite{tipping1999,ilin2010} & 2--5, 7{, 8} & probabilistic PCA on the concatenated latents, fitted by EM with missing
  slots (\cref{tab:supp:em}) & -- & conditional mean; samples in generation \tabularnewline
\mCSDI~\cite{csdi2021} & 3, 5 & a random share of the annotated structures as targets, the rest as conditions;
  coarse-to-fine share kept & yes & five samples \tabularnewline
\mVHS (oracle)~\cite{chen2026vecheart} & 3 & the 798 \IC training cases with all ten labels; one or two structures
  are hidden per example and supervised & yes & one output; \IC structures only \tabularnewline
\midrule
\multicolumn{5}{@{}l}{{\emph{\ours (GH) and its variants}}} \tabularnewline
\ours & 2--{8} & single-target, joint and random-split tasks; coarse-to-fine share 0.2 (0 on the simulated fragments) & yes & five samples \tabularnewline
\mStageOne & {6, }{\ref{tab:supp:controlled_full}} & {Stage~1 only, like VecHeart~\cite{chen2026vecheart} with partial labels:} a copy of the {simulated-fragment} tokenizer, fine-tuned to decode target
  structures from the surface points of the observed ones; no Stage~2 & -- & one output \tabularnewline
\mSingle & {\begin{tabular}[t]{@{}c@{}}6{, \ref{tab:supp:bare_full}}\\\ref{tab:supp:controlled_full}, \ref{tab:supp:inthewild_full_test_20261116}\end{tabular}} & single-target and coarse-to-fine tasks only & no & five samples \tabularnewline
\mJointOnly & 6{, \ref{tab:supp:bare_full}} & joint generation of all annotated structures only & no & five samples \tabularnewline
\mBackground & 6{, \ref{tab:supp:controlled_full}} & the tasks of \ours; a missing structure enters as an all-zero latent and counts as annotated &
  yes & five samples \tabularnewline
\mRegress & {\begin{tabular}[t]{@{}c@{}}{6, }8, \ref{tab:supp:hd50_full_test_20261116}{, \ref{tab:supp:bare_full}}\\\ref{tab:supp:controlled_full}, \ref{tab:supp:inthewild_full_test_20261116}\end{tabular}} & the tasks of \ours{; Stage~2 regresses instead of diffusing, as VecHeart completes~\cite{chen2026vecheart}} & yes & one output; all requested structures in one
  pass \tabularnewline
\mRegressSingle & {\ref{tab:supp:controlled_full}} & the tasks of \mSingle & no & one output \tabularnewline
\mFull (oracle) & 2{, 7} & the tasks of \ours on all ten \IC labels & yes & five samples \tabularnewline
\bottomrule
\end{tabular}
\caption{\textbf{Methods at a Glance.} Tables: those of the main paper{; S, supplementary}. Iso.: inactive slots are isolated; Table~6 of
  the main paper also reports \ours without isolation and \mSingle and \mJointOnly with it, and calls \mBackground \emph{as background}, and in the {simulated-fragment} setting \mRegress predicts
  one target per pass (\cref{supp:A4}). A citation marks the published idea that a row
  implements in our setting; no row reproduces a published model.}
\label{tab:supp:baselines}
\end{table*}
All methods receive the same frame and disjoint condition and target sets; a derived parent that contains a target
is removed from the conditions, and no post-processing is applied. \Cref{tab:supp:baselines} gives an overview of
the methods. The baselines are our implementations of published ideas. {\mbox{VecHeart}~\cite{chen2026vecheart} and openheart-ssm~\cite{gazda2026openheart} themselves are fitted on complete cases and are not reproduced.} The framework of
Dou \etal~\cite{dou2025} is not included either. It represents every part as a surface mesh with point-wise
correspondence and identical connectivity across subjects, obtained by registering one heart atlas to each subject,
and it assembles the parts through the vertices that adjacent structures share in that atlas. Our structures are
voxel labels, rasterized for \HD, for which no such correspondence is given; they include branching structures whose
topology varies between cases and adjacent structures that no dataset annotates together. \mClassMean
thresholds the mean training mask of each structure at the median training volume. On the validation holdout,
decoding the mean training latent instead gives 54.8 and 14.8 IoU on the two groups, against 54.9 and 18.1 for the
mean mask; in generation, \mClassMean is the decoded mean latent (\cref{supp:gen}). \mEM is missing-data probabilistic PCA on the latents of
all 31 slots (rank 384, residual-variance scale 256), run for $T\in\{0,1,3,10,30\}$ EM iterations from a mean-imputed
initialization ($T{=}0$); for the holdout columns it is fitted with the same structures withheld as the learned
models. The rank and variance scale are fixed, and the iteration count is chosen on the validation cases per column, {the four dataset rule pass rates and their dataset average sharing one value}
(\cref{supp:protocol4}); {Table~4 of the main paper applies this validation-only rule separately to each dataset/group column; different columns may use different $T$. The ranges of the test values over $T$ in \cref{tab:supp:hd50_full_test_20261116} are sensitivity diagnostics only.} On the validation chamber holdout, extending the grid to rank 512 or to 100 iterations changes \mEM by $-0.1$ to $+0.3$ IoU points (58.0 with the setting used). These settings are those of the four datasets; \cref{tab:supp:em} lists the settings behind the main tables and the supplementary tables that extend them,
including the experiments within \IC (\cref{supp:A4,supp:A5}); the other tables and figures state their own.
\mRegress keeps our backbone, tasks and isolation and regresses all requested structures in
one deterministic pass (in the {simulated-fragment} setting, one target per pass;
\cref{supp:A4}), and \mRegressSingle is this regressor trained on the tasks of \mSingle without isolation.
\mCSDI keeps the backbone, isolation, coarse-to-fine share and schedule of \ours and replaces the mixture of
single-target, joint and random-split tasks with the training mask of CSDI~\cite{csdi2021}: for each training example a
ratio $r\sim U(0,1)$ is drawn, $\mathrm{round}(rn)$ of the $n$ annotated structures (at least one) become targets and the
rest conditions, so an example with every structure as a target is unconditional.
\mStageOne fine-tunes a copy of the {simulated-fragment} tokenizer (\cref{supp:A4}) and has no Stage~2. Every target
slot reads the surface points of all observed structures, each point tagged by adding a learned embedding of its
structure to the point embedding. The embedding starts at zero, so training starts from the tokenizer itself. Each
training example splits the structures exposed by the case's pseudo-dataset at random into observed and target sets,
and the tokenizer's unchanged reconstruction loss is applied to the targets only. Training runs for 840 epochs in
three warm-started stages of 120, 360 and 360 epochs. Each stage uses a new AdamW optimizer with a five-epoch warm-up
and a cosine learning rate from $3\times10^{-5}$ to $2\times10^{-6}$ ($10^{-3}$ for the structure embedding), and
batch size 16 on four GPUs. We use the final weights of three training seeds. \mSingle and \mJointOnly
keep our backbone but do not isolate inactive slots (Table~6 of the main paper also reports both with isolation).
At inference they receive the same requests as \ours, with the observed structures as clean conditions, although
\mJointOnly never saw a condition in training and \mSingle never sampled without one.
The \emph{as background} variant (Table~6 of the main paper{ and \cref{tab:supp:controlled_full}}) keeps the backbone, tasks and schedule of \ours and
changes only how a missing structure enters training: its latent is set to zero and the structure is treated as
annotated, so it is supervised as a target and can be drawn as a condition. Decoded by the frozen tokenizer, the
all-zero latent gives an empty shape for each of the 31 slots (no occupied voxel on a $128^3$ grid with 1.3\,mm
voxels), so this variant supervises every missing structure as absent.
{In the simulated-fragment setting, the structures that a case's pseudo-dataset does not expose enter in the
same way. The \IC-only tokenizer also decodes the all-zero latent to an empty shape in each of its ten slots (no
occupied voxel on the $256^3$ evaluation grid). Such structures make up 42.4\% of the conditions and of the targets
drawn in training, their share of the labels of the training cases.}
In the holdout and the {simulated-fragment} setting, single-target methods predict each target separately; no method feeds
generated targets back. \mVHS is trained on the
798 \IC training cases, which carry all ten \IC labels, hiding one or two structures per training example and
supervising them; it cannot request any other structure. For the \HD structures, \mClassMean uses the voxel
templates of the \HD training cases, \mTransplant aligns the nearest \HD training case to the case by a similarity
transform on the shared structures (on \TS, on the heart), and \mGeom builds each wall as a shell of fixed thickness
outside the case's own chamber, which is designed to satisfy the wall rules.

\section{Evaluation Protocol}
\label{supp:eval}

\subsection{Anatomical Rules}
\begin{table}[!htbp]
\centering\scriptsize
\begin{tabular}{@{}p{0.35\linewidth}p{0.57\linewidth}@{}}
\toprule
Criterion & Origin of the threshold \\
\midrule
Adjacency (3\,mm) & A five-voxel criterion at the median \IC voxel size; holds for every relation of the training cases \\
Wall coverage (0.60 / 0.75 / 0.80) & The RV / LA / RA training minima (0.627 / 0.785 / 0.827), rounded down \\
Wall inside cavity ($\leq 0.05$) & A fixed tolerance; the training labels do not overlap \\
Volume ($\leq 3\times$ training maximum) & The largest share of the grid a structure takes in a training case, with a three-fold tolerance \\
One major component & 26-connected components; a component counts at or above 1\% of the structure volume \\
\bottomrule
\end{tabular}
\caption{\textbf{Origin of the \HD Rule Thresholds} (40 \HD training cases).}
\label{tab:supp:rule_origins}
\end{table}
\label{supp:rules}
All rules were fixed before any test case was scored.
\Cref{tab:supp:rules_img} lists the rules for the imaging-derived structures, \cref{tab:supp:rules_hd50} the 58
rules for the 16 \HD structures, and \cref{tab:supp:rule_origins} the origin of each \HD threshold. A requested structure
passes when all its applicable rules pass. The main whole-heart completion rate requires all requested
imaging-derived structures to pass; the \HD groups are reported separately. The rules screen geometry; they are not
clinical validity thresholds. They do not check which pulmonary vein a cap belongs to, how a plane is oriented,
or whether \HD structures overlap each other. The imaging-derived exclusivity check does not constrain overlaps
between the \HD caps or vessel-wall stumps and the imaging-derived lumens they meet: SVC, IVC, PV and LAA for the
caps, AscAo and PA for the stumps. No label map carries both, so their overlap has no reference; a cap spans the
opening it closes, so some overlap is expected. In our outputs, the median share of a cap or stump that lies inside
its lumen ranges from 19\% (IVC cap) to 86\% (LIPV cap) over eight generated hearts of the seed-42 model. Over the
completions of the nine imaging cases in \crefrange{fig:supp:hd50}{fig:supp:hd50:totalseg}, it ranges from 35\%
(aortic stump in AscAo) to 85\% (LAA cap) where the lumen is observed.

\begin{table}[!htb]
\centering\scriptsize
\setlength{\tabcolsep}{3pt}
\begin{tabular}{@{}l p{0.70\linewidth}@{}}
\toprule
Rule & A requested imaging-derived structure passes if \\
\midrule
Present & it has at least 32 voxels on the $256^3$ grid \\
Size & its share of the $256^3$ grid stays below three times a fixed cap: 2\% for the venae cavae and coronary
  arteries, 2.5\% for the appendage, 3.5\% for the pulmonary veins, 5\% for the pulmonary artery and the two aortic
  segments, and 8\% for the chambers and myocardium \\
Connected & it forms exactly one 26-connected component holding at least 1\% of its voxels (not required for the
  pulmonary veins and coronary arteries, which have several branches) \\
Adjacent & it lies within 3\,mm, after removing fragments below 1\% of each mask, of each structure it must touch:
  SVC--RA, IVC--RA, PV--LA, LAA--LA, PA--RV, ascending aorta--LV, coronaries--ascending aorta, coronaries--myocardium \\
Exclusive & its IoU with every other generated imaging-derived structure is at most 0.10 \\
\bottomrule
\end{tabular}
\caption{\textbf{Rules for the Imaging-Derived Structures} (Tables 3, 5 and 6 of the main paper). A request passes when every rule
  that applies to it passes; a heart passes when all requested structures of the case pass.}
\label{tab:supp:rules_img}
\end{table}

\begin{table*}[!tp]
\centering\scriptsize
\setlength{\tabcolsep}{3pt}
\begin{tabular}{@{}l l p{0.5\linewidth} r@{}}
\toprule
\HD structure & Partners & Relation rules & Volume cap (voxels) \\
\midrule
RV wall & RV & covers $\ge$0.60 of the cavity surface within 2\,mm; within 3\,mm of its partner; $\le$0.05 of its voxels inside the cavity & 1,741,475 \\
LA wall & LA & covers $\ge$0.75 of the cavity surface within 2\,mm; within 3\,mm of its partner; $\le$0.05 of its voxels inside the cavity & 548,614 \\
RA wall & RA & covers $\ge$0.80 of the cavity surface within 2\,mm; within 3\,mm of its partner; $\le$0.05 of its voxels inside the cavity & 684,510 \\
Mitral valve plane & LA / LV & centroid projects between the two partner centroids; within 3\,mm of both partners & 113,246 \\
Tricuspid valve plane & RA / RV & centroid projects between the two partner centroids; within 3\,mm of both partners & 145,458 \\
Aortic valve plane & LV / aorta & centroid projects between the two partner centroids; within 3\,mm of both partners & 52,848 \\
Pulmonary valve plane & RV / PA & centroid projects between the two partner centroids; within 3\,mm of both partners & 94,120 \\
LSPV orifice cap & PV / LA & within 3\,mm of both partners & 14,092 \\
LIPV orifice cap & PV / LA & within 3\,mm of both partners & 10,569 \\
RSPV orifice cap & PV / LA & within 3\,mm of both partners & 21,139 \\
RIPV orifice cap & PV / LA & within 3\,mm of both partners & 19,629 \\
SVC orifice cap & SVC / RA & within 3\,mm of both partners & 51,841 \\
IVC orifice cap & IVC / RA & within 3\,mm of both partners & 41,775 \\
LAA orifice cap & LAA / LA & within 3\,mm of both partners & 36,238 \\
Aortic wall stump & aorta & within 3\,mm of its partner & 186,227 \\
PA wall stump & PA & within 3\,mm of its partner & 61,907 \\
\bottomrule
\end{tabular}
\caption{\textbf{The 58 Frozen Rules for the 16 \HD Structures} (configuration frozen on the 40 \HD training cases
  before the four-source generative models were trained). Every structure must also be present (an output without
  voxels fails), form exactly one 26-connected component holding at least 1\% of its voxels and stay below its
  volume cap, three times the largest share of the
  $256^3$ grid it takes in a training case; a structure passes when all its rules pass. Distances are surface
  distances after removing fragments below 1\% of each mask; a plane or cap must lie within 3\,mm of both partners.
  Between means a projection parameter strictly inside $0<t<1$ along the partner-centroid segment.
  On the training labels every relation rule holds in 40 of 40 cases. As \HD has no vessel lumen and its atria are
  derived pools (\cref{supp:processing}), this check used the pools for the atria, the chamber alone for a cap, the
  wall stump in place of the vessel for the aortic and pulmonary planes, and the valve plane in place of the vessel
  for a stump. The wall coverage thresholds are the training minima (0.627, 0.785, 0.827) rounded down.}
\label{tab:supp:rules_hd50}
\end{table*}

\paragraph{Thresholds of the Imaging-Derived Rules.}
The constants of \cref{tab:supp:rules_img} were set before the generative models were trained, and none was fitted to
model outputs. The 32-voxel floor, the
1\% share of a fragment and the IoU bound of 0.10 are fixed tolerances{; they were not measured on labels.} The size
caps are fixed shares of the grid: the rejection threshold lies between 3.5 (RV) and 22 (coronary arteries) times the
largest share that the structure takes in a training case (112 to 1,414 training cases annotate a structure), so
the rule rejects only grossly oversized outputs. The 3\,mm of the adjacency rule is five voxels at the median \IC
voxel size, as for the \HD rules (\cref{tab:supp:rule_origins}). Labels that a dataset annotates together touch: in
all 798 \IC and 112 \WHS training cases, the two labels of each such pair (PV--LA, LAA--LA, PA--RV and
coronary arteries--myocardium in \IC; PA--RV and ascending aorta--LV in \WHS) are at most 1.1\,mm apart. Three of
the eight relations are annotated together in no dataset: SVC--RA and IVC--RA, because the venae cavae are labeled
only in \TS and the right atrium only in \IC and \WHS, and coronary arteries--ascending aorta, because \IC labels its
aorta as a whole. For these three, the 3\,mm could not be checked on labels. As a proxy, in a random sample of 28
\TS training cases the SVC lies within 3\,mm of the coarse heart label in all 23 cases that label it, and the IVC in
27 of 28. Applied to the labels of all 1,618 training cases, the Size and Exclusive rules hold for each of the
10,566 annotated imaging-derived structures, and 7 \TS labels have fewer than 32 voxels. Of the labels that the
Connected rule applies to, 387 of the 910 pulmonary arteries are in more than one piece, as described below, and
so are 23 of the 2,550 venae cavae and appendages, all in \TS. All rules hold in 433 of the 798 \IC, 90 of the
112 \WHS and 638 of the 668 \TS training cases, and in all 40 of \HD, where they apply to the two ventricles and
the myocardium.

\paragraph{Sensitivity of Fixed Thresholds.}
We re-score the existing validation predictions of \ours (three training seeds, five samples per case), changing
one threshold at a time and leaving all other rules fixed (\cref{tab:supp:threshold_sensitivity}). These are post-hoc
sensitivity checks; the original 3\,mm adjacency, 0.05 inside-cavity tolerance and three-fold volume cap remain the
reported protocol. The absolute cap pass rate depends on the adjacency tolerance. For the seven \TS caps, volume
caps at two, three and five times the training maximum all give 77.85\%. Relaxing the wall inside-cavity tolerance
to 0.20 leaves the \IC and \WHS all-rule pass rates at zero and raises the \TS rate only to 12.51\%; widespread wall
failures persist. These checks do not establish clinical validity.

\begin{table}[!htbp]
\centering\scriptsize
\setlength{\tabcolsep}{3pt}
\begin{tabular}{@{}lrrrr@{}}
\toprule
Adjacency tolerance (mm) & 2 & \textbf{3} & 4 & 5 \\
\midrule
\TS caps, all rules & 69.86 & 77.85 & 82.94 & 85.77 \\
\bottomrule
\end{tabular}

\medskip
\begin{tabular}{@{}lrrr@{}}
\toprule
Wall inside-cavity tolerance & \textbf{0.05} & 0.10 & 0.20 \\
\midrule
\IC (100 cases) & 0.00 & 0.00 & 0.00 \\
\WHS (14 cases) & 0.00 & 0.00 & 0.00 \\
\TS (84 cases) & 0.21 & 2.41 & 12.51 \\
\bottomrule
\end{tabular}
\caption{\textbf{Threshold Sensitivity of \ours} (validation; all-rule pass rate in \%). Top: seven \TS caps on all
  84 cases. Bottom: three walls per source. Each scan changes only the stated threshold. We average samples within
  a case, then cases, structures and three seeds. Bold: the original frozen thresholds.}
\label{tab:supp:threshold_sensitivity}
\end{table}

\paragraph{What the \HD Rules Detect.}
We take caps, valve planes and vessel-wall stumps that pass all their rules, introduce one error at a time and score
them again with the frozen rules (\cref{tab:supp:rule_perturbation}). The rules catch swaps of the
SVC and IVC caps and of two valve planes, where one of 484 swapped structures passes, but only about half of the LSPV
and LAA caps after they are swapped with each other. Shifted by 24\,mm, a cap or plane still passes in 11\% of the
generated and 17\% of the completed instances, and a stump in 94\% and 91\%. Every swapped or duplicated PV cap and
every rotated plane passes, as the rules do not check which pulmonary vein a cap belongs to or how a plane is oriented;
below the volume cap, size is not checked either, and most caps and planes shrunk to a 2\,mm ball or dilated by 2 or
4\,mm pass.

\begin{table}[!htbp]
\centering\scriptsize
\setlength{\tabcolsep}{3pt}
\begin{tabular}{@{}lrr@{}}
\toprule
Perturbation & Generated & Completed \\
\midrule
Two PV caps swapped & 340/340 & 106/106 \\
Three PV caps replaced by the fourth & 690/690 & 222/222 \\
LSPV and LAA caps swapped & 61/118 & 17/38 \\
SVC and IVC caps swapped & 0/116 & 0/42 \\
Two valve planes swapped & 0/240 & 1/86 \\
Valve plane rotated by 90$^\circ$ & 480/480 & 174/174 \\
\midrule
Cap or plane shifted by 3\,mm & 3,798/3,918 & 1,312/1,392 \\
Cap or plane shifted by 6\,mm & 3,392/3,918 & 1,150/1,392 \\
Cap or plane shifted by 12\,mm & 1,914/3,918 & 755/1,392 \\
Cap or plane shifted by 24\,mm & 428/3,918 & 234/1,392 \\
Stump shifted by 3, 6 or 12\,mm & 2,160/2,160 & 774/774 \\
Stump shifted by 24\,mm & 677/720 & 235/258 \\
\midrule
Cap or plane shrunk to a 2\,mm ball & 619/653 & 185/232 \\
Cap or plane dilated by 2 or 4\,mm & 1,304/1,306 & 450/464 \\
Cap, plane or stump emptied & 0/773 & 0/275 \\
\bottomrule
\end{tabular}
\caption{\textbf{Perturbation Check of the \HD Rules} (instances that still pass / perturbed instances). Generated:
  60 unconditional samples of \ours, 20 per training seed. Completed: 22 completions by the seed-42 model, generated
  as in \cref{supp:protocolhd}, on ten validation cases of \IC, \WHS and \TS (five samples of one case per dataset and
  one of each other case). Only structures that pass all their rules are perturbed, one structure or one pair at a
  time; a swap scores both structures. PV caps are swapped LSPV with RSPV, LIPV with RIPV and LSPV with LIPV; valve
  planes mitral with tricuspid and aortic with pulmonary. Planes are rotated about their centroid around each of their two
  in-plane principal axes; shifts follow the six grid directions. The walls are not perturbed: 2 of 180 and 0 of 66
  pass unperturbed.}
\label{tab:supp:rule_perturbation}
\end{table}

\paragraph{Truncated Scans and the One-Piece Rule.}
The pulmonary artery is one vessel, yet 37 of the 100 \IC test labels split it in two (validation: 50). In all 37
(validation: 49 of the 50), both pieces end at the upper boundary of the scan, so the part that joins them lies
outside the image. Decoded by the tokenizer, the test labels fail only one-piece rules (36 arteries, 2 appendages):
62.0\% of these reference hearts pass all rules (\cref{tab:supp:A4gen}), and 98.0\% without the rule of the artery.
About half of our generated arteries are split as well (\cref{tab:supp:pa_relax}). Without this rule, \ours passes
1.8 times as often as \mEM (1.5 to 2.0 over the seeds), \mCSDI passes more often than \ours in every seed, and each
deterministic {method}, a single heart, passes. Removing the smaller piece gives one component but not the missing
part of the artery.

\begin{table}[!htb]
\centering\scriptsize
\setlength{\tabcolsep}{3pt}
\begin{tabular}{@{}lccc@{}}
\toprule
Method & PA in one piece & Heart & Heart, PA may split \\
\midrule
\mClassMean{~\cite{iglesias2015}}      & 0.0 & 0.0 & 100.0 \\
\mEM{~\cite{tipping1999,ilin2010}} ($T{=}0$)   & 57.5 & 22.5 & 40.0 \\
\mEM{~\cite{tipping1999,ilin2010}} ($T{=}1$)   & 51.5 & 16.0 & 34.0 \\
\mEM{~\cite{tipping1999,ilin2010}} ($T{=}3$)   & 41.5 & 19.0 & 41.5 \\
\mEM{~\cite{tipping1999,ilin2010}} ($T{=}10$)  & 45.5 & 19.0 & 38.0 \\
\mEM{~\cite{tipping1999,ilin2010}} ($T{=}30$)  & 42.5 & 9.5 & 20.0 \\
\mCSDI{~\cite{csdi2021}}           & 45.3\pmsd{16.2} & 38.7\pmsd{15.0} & \textbf{89.2}\pmsd{7.8} \\
\midrule
\mSingle         & \textbf{90.3}\pmsd{14.6} & 0.0\pmsd{0.0} & 0.0\pmsd{0.0} \\
\mJointOnly      & 35.7\pmsd{14.6} & 8.8\pmsd{8.0} & 30.8\pmsd{30.8} \\
\mRegress        & 0.0\pmsd{0.0} & 0.0\pmsd{0.0} & 100.0\pmsd{0.0} \\
\ours            & 52.0\pmsd{13.1} & \textbf{39.5}\pmsd{11.7} & 74.5\pmsd{10.0} \\
\bottomrule
\end{tabular}
\caption{\textbf{Whole Hearts without the One-Piece Rule of the Pulmonary Artery} (the samples of {\cref{tab:supp:bare_full}}: four datasets, 200 per method and seed; \%). Heart: all 13 imaging-derived structures pass, as in
  Table~5; PA may split: the same with the pulmonary artery allowed several pieces, all other rules unchanged.
  Mean $\pm$ std over three seeds for learned methods. A deterministic {method} gives one heart per seed, so its
  heart rate is 0 or 100. \mEM: every iteration count that was sampled; Table~5 reports $T{=}3$. Bold: best among
  samplers.}
\label{tab:supp:pa_relax}
\end{table}

\subsection{Completion on Four Datasets}
\label{supp:protocol4}
In the never-annotated setting, each test case of \IC (100), \WHS (14), \TS (84) and \HD (5) is completed with the
imaging-derived structures its dataset never annotated (4, 5, 9 and 10 structures), conditioned on all structures it
has, and scored with the rules of \cref{tab:supp:rules_img}; the coronary rules check adjacency to the ascending aorta
and the myocardium, not the tree. {The per-dataset columns of \cref{tab:supp:inthewild_full_test_20261116} average the pass rates of each dataset's structures. The dataset average reported in \cref{supp:A3} first averages the four unrounded dataset rates equally within each seed, then reports the mean and standard deviation across seeds;} the whole-heart column is the share of the 203 completed cases in which every completed
imaging-derived structure passes; {the \HD structures are generated in the same sample. Table~4 of the main paper reports the four valve planes and seven orifice caps; \cref{tab:supp:hd50_full_test_20261116} reports all 16.}
The imaging-derived column of Table~6 of the main paper averages the 18 dataset--structure cells of \IC, \WHS and \TS on the validation cases. {Its \HD column pools the requests for all 16 \HD structures on the same cases, and \cref{tab:supp:hd50_full_test_20261116} gives the four groups on the test cases.} Stochastic methods draw five samples per case. In the cross-source holdout, Stage-2 training and
model selection treat \IC as if it never annotated the chamber group (RA, RV, PA, LA, LV, myocardium, together with
the heart derived from them; 100 cases, 600 targets) or the pulmonary veins and left atrial appendage (100 cases, 200
targets), and the \IC labels are opened only for scoring; each withheld structure is requested on its own. All rows share one tokenizer, which has seen the withheld
shapes but encodes each structure on its own. The holdout frame comes from the complete heart and can carry
information on the withheld structures; \cref{supp:frame} estimates it from the visible structures instead.
Table~6 of the main paper reports the same holdout on the 100 validation cases {and \cref{tab:supp:inthewild_full_test_20261116} on the 100 test cases;}
the means of \ours (64.2) and \mSingle (51.7) coincide to the first decimal, while the seeds differ (\ours: 64.5,
64.5 and 63.6 on the validation cases; 64.1, 64.6 and 63.8 on the test cases). The \TS
silver column scores the six chambers \TS never annotated against quality-controlled TotalSegmentator v1 labels (82
cases, 394 pairs) in the frame of the case. A silver chamber is scored if (i) the union of the six silver chambers
of the case lies at least 70\% inside its \TS heart label, (ii) no silver chamber overlaps the pulmonary-vein,
appendage or aorta label of the case by more than 15\%, and (iii) the chamber is not empty and its share of the
six-chamber volume lies between the 1st and 99th percentiles of that share over the \IC and \WHS validation
cases. All 84 test cases pass (i) and (ii); (iii) removes 88 of their 482 non-empty silver chambers, 57 of them on
the 21 slab scans (\cref{supp:A3}). The condition-swap experiment runs on the 79 validation cases with quality-controlled silver labels (370 pairs) and excludes one case without an eligible donor, leaving 78 cases and 369 pairs (\cref{supp:A7}).
For \mEM, {the per-dataset rule pass rates and their dataset average share the setting} that is best on the validation cases on average over them,
$T{=}0$, and every other column uses its own best: $T{=}3$ per heart, $T{=}30$ on the chambers and the silver labels,
and $T{=}0$ on the veins and appendage (\cref{tab:supp:em}).

\subsection{Label Transfer from \HD}
\label{supp:protocolhd}
Every structure that a case lacks, imaging-derived or from \HD, is generated in one joint sample, and each structure
and relation is scored on that sample; no structure is generated from previously generated ones. In Table~4 of the
main paper {and \cref{tab:supp:hd50_full_test_20261116}}, entries average the samples of a case, then the cases, the structures of a group and the three seeds;
\ours draws five samples per case and \mRegress one. {The full 16-structure evaluation in \cref{tab:supp:hd50_full_test_20261116} comprises 1,600 (\IC), 224 (\WHS) and 1,344 (\TS) requests. Table~4 of the main paper displays the four valve planes and seven orifice caps; vessel stumps, walls and the wall-only Geometric baseline are reported here.} \mEM is fitted for $T\in\{0,1,3,10,30\}$, {and the main table selects $T$ on validation cases separately for each dataset/group column, then reports the test result of that setting. \Cref{tab:supp:hd50_full_test_20261116} also lists the lowest and highest test value over $T$ in each cell as sensitivity diagnostics, which play no part in the selection.}

\begin{table*}[t]
\centering
\small
\setlength{\tabcolsep}{3pt}
{%
\resizebox{\textwidth}{!}{%
\begin{tabular}{lrrrrrrrrrrrr}
\toprule
& \multicolumn{4}{c}{\IC (100)} & \multicolumn{4}{c}{\WHS (14)} & \multicolumn{4}{c}{\TS (84)} \\
\cmidrule(lr){2-5}\cmidrule(lr){6-9}\cmidrule(lr){10-13}
Method & Walls & Valves & Caps & Stumps & Walls & Valves & Caps & Stumps & Walls & Valves & Caps & Stumps \\
\midrule
\mClassMean~\cite{iglesias2015} & 0.0 & 94.0 & 39.9 & \textbf{100.0} & 0.0 & 92.9 & 42.9 & \textbf{100.0} & 0.0 & 94.0 & 43.0 & 90.5 \\
\mTransplant~\cite{iglesias2015} & 0.0 & 96.0 & 67.3 & \textbf{100.0} & 0.0 & 98.2 & 59.2 & \textbf{100.0} & 0.0 & 73.2 & 49.1 & \textbf{91.1} \\
\mGeom~\cite{solislemus2026} & \textbf{99.7} & --    & --    & --    & \textbf{100.0} & --    & --    & --    & --    & --    & --    & --    \\
\mEM~\cite{tipping1999,ilin2010}, val-selected $T$ & 0.0 & 99.5 & 77.7 & \textbf{100.0} & 0.0 & \textbf{100.0} & 80.6 & \textbf{100.0} & 0.0 & 94.0 & 71.6 & \textbf{91.1} \\
\mEM~\cite{tipping1999,ilin2010}, min over $T$ & 0.0 & 87.8 & 72.3 & 100.0 & 0.0 & 89.3 & 75.5 & 100.0 & 0.0 & 92.3 & 63.6 & 91.1 \\
\mEM~\cite{tipping1999,ilin2010}, max over $T$ & 0.0 & 99.5 & 77.7 & 100.0 & 0.0 & 100.0 & 80.6 & 100.0 & 0.0 & 94.0 & 71.6 & 91.1 \\
\midrule
\mRegress & 0.0 & \textbf{99.8} & \textbf{87.1} & \textbf{100.0} & 0.0 & 97.6 & \textbf{89.8} & \textbf{100.0} & \textbf{1.9} & 90.7 & 69.3 & 82.3 \\
\ours              & 0.0 & 97.6 & 86.2 & \textbf{100.0} & 0.0 & 96.4 & 88.2 & \textbf{100.0} & 0.3 & \textbf{94.1} & \textbf{79.1} & \textbf{91.1} \\
\bottomrule
\end{tabular}}}
\caption{{\textbf{Full Label-Transfer Comparison on the Test Split.} Rule pass rates (\%) for the 16 structures only \HD annotates: three walls, four valve planes, seven orifice caps and two vessel stumps. \mEM selects $T\in\{0,1,3,10,30\}$ separately for each column on validation cases; the test results of the selected $T$ are shown along with the lowest and highest test value over $T$. --: not applicable. Bold: best among the methods and GH variants, excluding the diagnostic range rows. These rules assess geometric plausibility, not patient-specific accuracy.}}
\label{tab:supp:hd50_full_test_20261116}
\end{table*}

\subsection{Unconditional Generation}
\label{supp:gen}

Each method draws 200 samples per seed (Table~5 of the main paper{, with the variants of \ours in \cref{tab:supp:bare_full},} and \cref{tab:supp:A4gen}). Fidelity compares five shape descriptors per
structure (log volume, log surface area and the log spread along three principal axes) between the samples and
tokenizer reconstructions of reference cases, by MMD$^2$~\cite{gretton2012} and leave-one-out 1-NN accuracy~\cite{lopezpaz2017,pointflow2019}, averaged over structures.
The descriptors are standardized with their mean and standard deviation over validation cases, and a sixth, binary
descriptor marks an empty shape. MMD$^2$ is the unbiased estimate with a Gaussian kernel whose squared bandwidth is
the median squared distance between these validation cases. The 1-NN accuracy uses the Euclidean distance on the
pooled generated and reference shapes; with $m$ generated and $n$ reference shapes its chance level is
$\frac{m(m-1)+n(n-1)}{(m+n)(m+n-1)}$, which gives the 55.4 and 59.5 quoted with the two tables.
In the {simulated-fragment} setting the reference is the 100 \IC test cases and \mEM uses $T{=}30$, chosen on validation. On the
four datasets the reference of each of the 13 imaging-derived structures is the test cases that carry it (14 to
175 cases), and \mEM uses $T{=}3$, selected by validation distance. Overlap is the share of the
voxels of the 13 imaging-derived structures claimed by two or more of them; on the four datasets it was measured on
eight samples of seed 42 (for \mRegress, on its one heart of each of three seeds) and, for the reference row, on the observed structures of nine validation cases of \IC, \WHS and \HD decoded by the tokenizer. Fidelity decodes each structure on a grid fitted to its extent
in the training cases; the rules and the diversity decode all structures on one shared $256^3$ grid. A deterministic {method} produces one heart, copied 200 times, so its diversity is zero by
construction: \mClassMean decodes the mean training latent of each structure, and \mRegress is asked for all
structures without condition. The rules of the reference row are undefined on the four datasets, because some rules
relate structures that no reference case carries together, such as the venae cavae and the right atrium. The whole-heart rate requires all 13 imaging-derived structures to
pass; requiring also the 13 non-wall \HD structures, 29.3\% of the samples of \ours (three seeds, 600 samples) and
5.0\% of those of \mEM (200) pass, and with the walls none. Diversity is the mean pairwise $1-$IoU between the samples
of a structure, averaged over structures (on the four datasets, the 13 imaging-derived ones). In the reference row,
the samples are replaced by the test cases that carry the structure, decoded by the tokenizer on the same grid.

\input{tab/supp_bare_full}

\subsection{Statistics}
\label{supp:stats}
The case is the statistical unit: the structures of one sample and the samples of one case are not independent. For
stochastic methods each of the five samples of a request is scored on its own and the five scores are averaged first,
then the requests of a structure and case (other summaries of the samples: \cref{tab:supp:samples}); learned methods
report the mean and the sample standard deviation ($n-1$) over three training seeds. Intervals are 95\% case-bootstrap
intervals with 5,000 resamples, and paired differences use the cases scored for both methods. An empty prediction
receives zero IoU, and undefined distances are counted rather than dropped. Results are reported per dataset and
structure group rather than pooled over the 29 structures. The fixed priorities in the post-hoc exclusive-label analysis use Stage-1 test reconstruction IoU (\cref{supp:walls}); the main results use raw predictions.

\section{Additional Results}
\label{supp:results}

\subsection{Tokenizer Reconstruction}
\label{supp:A1}

\Cref{tab:supp:A1} reports the full-resolution reconstruction of the tokenizer. The coronary arteries come out thicker than annotated, at a median of 1.53 times their reference volume. The heart and aorta are reported
separately for native and derived labels; in this data each of them is native or derived for a whole dataset, so
the two rows also differ by dataset. The 16 \HD structures have five cases each.

\begin{table}[!htb]
\centering
\scriptsize
\setlength{\tabcolsep}{2.5pt}
\begin{tabular}{@{}lrcccc@{}}
\toprule
Structure & $n$ & Test IoU & Val.\ IoU & Vol.\ ratio & ASSD (mm) \\
\midrule
SVC & 63 & 91.8 & 91.2 & 0.98 & 0.37 \\
IVC & 84 & 93.6 & 93.8 & 0.99 & 0.32 \\
RA & 114 & 97.2 & 97.3 & 1.00 & 0.24 \\
RV & 119 & 97.3 & 97.3 & 1.00 & 0.24 \\
PA & 114 & 93.2 & 92.7 & 1.00 & 0.29 \\
PV & 175 & 76.9 & 77.4 & 1.09 & 0.59 \\
LA & 114 & 97.5 & 97.4 & 1.00 & 0.21 \\
LAA & 163 & 86.5 & 87.0 & 1.00 & 0.35 \\
LV & 119 & 97.8 & 97.7 & 1.00 & 0.23 \\
Myocardium & 119 & 93.7 & 93.6 & 0.99 & 0.27 \\
Ascending aorta & 14 & 95.6 & 96.0 & 1.00 & 0.25 \\
Descending aorta & 14 & 92.8 & 91.5 & 1.00 & 0.35 \\
Coronary arteries & 100 & 54.2 & 54.6 & 1.53 & 0.54 \\
\midrule
Heart, native & 84 & 95.3 & 95.5 & 1.00 & 0.54 \\
Heart, derived & 114 & 96.1 & 96.1 & 1.00 & 0.44 \\
Aorta, native & 184 & 94.6 & 94.6 & 1.00 & 0.29 \\
Aorta, derived & 14 & 94.1 & 93.4 & 1.00 & 0.31 \\
\midrule
\multicolumn{6}{@{}l}{\emph{Structures only \HD annotates (five cases each)}} \\
RV wall & 5 & 88.4 & 88.2 & 0.99 & 0.26 \\
LA wall & 5 & 73.4 & 68.2 & 1.10 & 0.36 \\
RA wall & 5 & 73.9 & 75.3 & 1.01 & 0.35 \\
Mitral valve plane & 5 & 93.5 & 93.5 & 1.00 & 0.15 \\
Tricuspid valve plane & 5 & 92.4 & 92.8 & 0.99 & 0.18 \\
Aortic valve plane & 5 & 93.8 & 94.4 & 1.00 & 0.15 \\
Pulmonary valve plane & 5 & 92.7 & 92.8 & 0.99 & 0.19 \\
LSPV cap & 5 & 90.4 & 87.2 & 0.99 & 0.16 \\
LIPV cap & 5 & 86.9 & 84.0 & 0.99 & 0.15 \\
RSPV cap & 5 & 91.2 & 90.9 & 0.97 & 0.15 \\
RIPV cap & 5 & 88.1 & 91.2 & 0.96 & 0.17 \\
SVC cap & 5 & 90.1 & 88.9 & 1.00 & 0.23 \\
IVC cap & 5 & 93.1 & 92.8 & 0.99 & 0.14 \\
LAA cap & 5 & 91.1 & 91.4 & 0.97 & 0.17 \\
Aortic wall stump & 5 & 81.4 & 82.1 & 0.96 & 0.25 \\
PA wall stump & 5 & 78.4 & 78.6 & 1.00 & 0.24 \\
\bottomrule
\end{tabular}
\caption{\textbf{Tokenizer Reconstruction} at full resolution. IoU (\%) pooled over cases (summed intersections over
  summed unions); $n$: test cases carrying the structure (validation counts differ by at most six). Vol.\ ratio and
  ASSD: medians over test cases of the reconstructed over the reference volume and of the average symmetric surface
  distance. The heart is native in \TS and derived in \IC and \WHS; the aorta is native in \IC and \TS and derived
  in \WHS.}
\label{tab:supp:A1}
\end{table}

\subsection{Learning from Simulated Fragments}
\label{supp:A4}

\begin{table}[!htb]
\centering
\scriptsize
\setlength{\tabcolsep}{2.1pt}
\begin{tabular}{@{}lcccccccccc@{}}
\toprule
& RA & RV & PA & PV & LA & LAA & LV & Myo & Cor. & Aorta \\
\midrule
\multicolumn{11}{@{}l}{\emph{Structures each pseudo-dataset exposes to Stage~2}} \\
407 cases & \checkmark & \checkmark &  & \checkmark & \checkmark &  & \checkmark & \checkmark & \checkmark & \checkmark \\
335 cases &  &  &  & \checkmark &  & \checkmark &  &  &  & \checkmark \\
56 cases & \checkmark & \checkmark & \checkmark &  & \checkmark &  & \checkmark & \checkmark &  &  \\
Cases & 463 & 463 & 56 & 742 & 463 & 335 & 463 & 463 & 407 & 742 \\
\midrule
\multicolumn{11}{@{}l}{\emph{Condition sets on the 100 test cases}} \\
SD & \multicolumn{10}{c}{each structure (t) from the other nine (c)} \\
C3 & t & t & i & c & t & c & t & t & t & c \\
C6 & c & c & c & t & c & i & c & c & t & t \\
Myo only & t & t & t & t & t & i & t & c & t & t \\
Myo + LAA & t & t & t & t & t & c & t & c & t & t \\
\bottomrule
\end{tabular}
\caption{\textbf{{The Simulated Fragments of \IC.}} Top: structures that each pseudo-dataset exposes to
  Stage~2 (\checkmark; no training case exposes all ten) and the number of the 798 training cases that expose each.
  Bottom: c, condition; t, target; i, indirect target, which no training case exposes together with any of the
  conditions. Overall
  (Table~2 of the main paper) merges SD, C3 and C6, with 10, 7 and 4 targets per case; Indirect averages the three
  targets marked i per case. Myo only and Myo + LAA (9 and 8 targets) are reported in \cref{tab:supp:A4}; the LAA of Myo only also enters Indirect. Cor.:
  coronary arteries.}
\label{tab:supp:fragments}
\end{table}
\Cref{tab:supp:A4} reports {completion on the simulated fragments of \IC} for each condition set: one structure from the other nine (SD), the remaining structures
from the pulmonary veins, left atrial appendage and aorta (C3), the remaining structures from the chambers, myocardium
and pulmonary artery (C6), from the myocardium only, and from the myocardium with the left atrial appendage.
The three pseudo-datasets of the {simulated-fragment} setting (Table~2 of the main paper) expose
RA, RV, PV, LA, LV, myocardium, coronary arteries and aorta (407 training cases), PV, LAA and aorta (335) or RA, RV,
PA, LA, LV and myocardium (56). \Cref{tab:supp:fragments} lists them together with the five condition sets{, and
\cref{tab:supp:controlled_full} repeats Table~2 with the variants of \ours}. The Overall IoU of Table~2 merges the first three condition sets into one class- and
case-weighted IoU, with 95\% case-bootstrap intervals
{[41.6, 44.5] (\mClassMean),} [52.9, 55.0] (\mEM), [54.6, 56.2] (\mRegressSingle), {[55.2, 56.9]
(\mRegress),} [45.7, 46.7] (\mStageOne), [44.4, 45.9] (\mSingle), [53.5, 55.1] (\ours) and [54.4, 56.1] (\mFull). Indirect targets are PA
from the pulmonary veins, appendage and aorta, and LAA from the chambers or from the myocardium. Stochastic methods are
scored on each of their five samples, and the five scores are averaged; the others give one prediction per request. 1-CC excludes
the pulmonary veins, coronary arteries and aorta; the \IC labels themselves are single components in 94.7\% of the
scored structures, and only the pulmonary artery falls short, so a higher 1-CC is not better. The tokenizer reconstructs the test labels at 84.2 IoU and 0.33\,mm
ASSD. ASSD of \mStageOne covers only 30 cases: in the other 70, seed 42 predicts no appendage for at least one request
(81 requests in all). {\Cref{tab:supp:controlled_full}} averages the three seeds on these 30 cases; seeds 43 and 44 leave no structure empty
and reach 4.83 and 6.00\,mm on all 100 cases.
\mStageOne cannot generate: it has no generative model, and fine-tuning moves its decoder away from the shared latent
space, so on validation latents the decoder of seed 42 agrees with the shared decoder at only 3.0 IoU; the {simulated-fragment} generation table (\cref{tab:supp:A4gen}) therefore has no \mStageOne row. There, \mRegressSingle is asked for all ten
labels without condition, a request it never saw in training, and gives one heart per seed.
The {simulated-fragment} setting uses an \IC-only tokenizer trained on all ten labels of the 798 training cases, without the
derived heart; only Stage~2 sees the fragments, and the frame comes from the complete heart of each case. Its Stage-2
models use their final EMA weights, \mStageOne its final weights, and \mEM predicts the conditional mean.
For completion in this setting, \mEM selects its rank, variance scale and iteration count per condition set on a
held-out fifth of the cases of one pseudo-dataset; as no case exposes all ten labels, the selection scores proxy
tasks restricted to the structures that pseudo-dataset exposes, and the model is then refitted on all fragments.
Stage~2 has no coarse-to-fine share here ($\pcf{=}0$), as no parent is derived. {\mRegress isolates inactive slots
in training as \ours does. At inference it predicts one target per pass, and the other targets of the condition set
are then inactive slots that it does not isolate. On seed 42, predicting the targets of a condition set in one pass,
which leaves no slot inactive,}
instead changes the Overall and Indirect IoU by less than 0.02 points. With a tokenizer that is itself trained only on the fragments, \ours
reaches 54.3 $\pm$ 0.6 overall and 40.8 $\pm$ 0.5 on indirect targets. \mEM, selected and refitted in the same way on
the latents of this tokenizer, reaches 54.2 and 29.3; as in Table~2, \ours is level with it overall ($+0.1$ [$-0.6$, 0.8])
and 11.5 [9.6, 13.4] points above it on indirect targets (paired over the 100 cases). The merged IoU averages the requests of a
case and structure, then the ten labels and the cases; the last two condition sets are not part of it.

\paragraph{Five Samples.}
Because the five scores are averaged, Table~2 {and \cref{tab:supp:controlled_full}} report the IoU that one sample of \ours
reaches on average. {\Cref{tab:supp:controlled_full} sets it against the one prediction of \mRegress.} \Cref{tab:supp:samples} (top) summarizes the same samples in three other ways. A majority
vote of the five masks, which keeps the voxels set in at least three, adds 0.4 IoU points overall and 0.8 on indirect
targets but stays below \mRegress: vote minus \mRegress is $-1.3$ [$-1.6$, $-1.0$] overall and $-1.9$ [$-2.7$, $-1.2$]
on indirect targets. The best of the five samples is above \mRegress, by $+0.4$ [0.1, 0.7] and $+1.3$ [0.5, 2.1], but
choosing it needs the reference, so it is an upper bound and not a prediction. On indirect targets, \ours minus \mFull
is $-2.1$ [$-3.0$, $-1.2$]. \mFull is \ours trained on all ten labels and is scored on its samples in the same way; it is the
reference for \ours and not an upper bound on \mRegress, which is 0.8 and 0.6 points above it in {\cref{tab:supp:controlled_full}}. Differences are paired over the 100 cases after averaging the three seeds, and their
case-bootstrap intervals leave out the variation between seeds; each difference has the same sign for every seed
except best minus \mRegress overall, which is negative for one seed.

\paragraph{Samples Scored as a Distribution.}
The mean score rates each sample alone and gives no credit for offering several. To score the five samples of a
request as a predictive distribution, we use the energy score~\cite{gneiting2007strictly} with the distance
$d=1-\mathrm{IoU}$: the mean distance of the samples to the reference minus half the mean distance between two
samples, the diversity of Table~2. Lower is better, a single prediction scores $1-$IoU, and the score is proper
because the IoU of two sets is a positive-definite kernel~\cite{bouchard2013jaccard}. \Cref{tab:supp:energy} lists it for both settings. In the
{simulated-fragment} setting, \ours is below \mRegress by 7.3 [7.0, 7.6] points overall and 11.1 [10.3, 11.9] on indirect targets, and below
\mEM by 9.4 [8.8, 10.1] and 25.9 [24.1, 27.8]; on 813 of the 900 indirect requests of the three seeds its score is the
lower one. Sampling alone is not rewarded: \mSingle is 7.0 [6.5, 7.4] and 26.7 [25.4, 28.0] points above \mRegress. \mFull is
1.8 [1.5, 2.1] and 5.1 [4.3, 5.9] points below \ours. Each difference has the same sign for every seed, and weighting the pairwise
term by 0.4 instead of 0.5, as for the empirical distribution of five samples, changes no sign (\ours minus
\mRegress: $-5.5$ and $-8.3$). Differences are paired and bootstrapped as above.

The advantage over \mRegress comes from the pairwise term alone: one sample of \ours is farther from the reference
on average (45.7 against 43.9 overall and 59.4 against 56.7 on indirect targets, 100 minus the IoU of
{\cref{tab:supp:controlled_full}}). The samples are also narrower than a calibrated posterior. Their mean pairwise distance is 0.40
(overall) and 0.47 (indirect) of their mean distance to the reference, and the two would be equal if the reference
were distributed as the samples. The reference volume lies within the range of the five sample volumes in
15.7\% of the requests overall and 22.2\% on indirect targets, against 66.7\% if the reference were
exchangeable with the samples; overall it is below all five volumes in 52\% of the requests and above all five
in 32\%. \mFull is also well below it (18.4\% and 35.9\%), so the fragments are not the main cause. Of the voxels
set in exactly one, two, three, four and five of the five samples, 29.5, 34.9, 40.1, 46.2 and 83.1\% lie inside the reference (pooled over
the requests of the Overall column), and 16.2\% of the reference voxels are set in no sample.

\paragraph{{Missing Structures as Background.}}
{On the four datasets, completion collapses when a missing structure is treated as background (Table~6 of the
main paper). There, a case can reveal its dataset through its cohort, field of view and labeling protocol as well as
through the structures it carries. The three pseudo-datasets of \IC share one cohort and differ only in the
structures they expose. We therefore also train \mBackground, the \emph{as background} variant of
\cref{tab:supp:baselines}, on the simulated fragments with three seeds and score it as \ours
(\cref{tab:supp:controlled_full,tab:supp:A4}). It reaches 14.8 IoU overall and 0.0 on indirect targets, 39.5 [38.8,
40.2] and 40.6 [39.1, 42.0] points below \ours (paired over the 100 cases). On indirect targets it thus keeps none of
the IoU of \ours, as the held-out chambers of the four datasets keep 0.05 of 64.2 (Table~6, validation cases).

The variant leaves empty the structures that the pseudo-dataset indicated by the conditions does not expose. We
count a prediction with fewer than 32 voxels as empty and pool the three seeds. C3 and C6 condition on exactly the
structures of the 335- and the 56-case pseudo-dataset, and 99.8\% of their predictions are empty. In SD, every
target except the pulmonary artery has it as a condition, and only the 56-case pseudo-dataset exposes it. The other
structures of that pseudo-dataset (RA, RV, LA, LV and myocardium) are empty in 1.5--16.8\% of the predictions, and
the pulmonary veins, appendage, coronary arteries and aorta, which it lacks, in 88--100\%. As an SD target, the
pulmonary artery is always empty. The myocardium alone is exposed by both the 407- and the 56-case pseudo-dataset.
From it, the variant leaves the pulmonary artery and appendage, which the larger one lacks, empty in 94 and 100\%
of the predictions, and the other seven targets in at most 6.5\%. Indirect targets are empty in every prediction.
Myo + LAA, a pair that no pseudo-dataset exposes, varies most between seeds (30.4, 7.3 and 26.4 IoU).

The structures a case carries thus suffice for the shortcut, without any difference in cohort or field of view.
Both settings fall to zero on these targets, so the comparison cannot tell whether the other differences of real
fragments strengthen it. The empty predictions also explain the other columns of
\cref{tab:supp:controlled_full}: every case has one, so no ASSD is defined, an empty output counts as not
single-component, and the five samples of 72.7\% of the Overall requests are all empty, which lowers the diversity.}

\input{tab/supp_a4_full}

\begin{table}[!htbp]
\centering
\scriptsize
\setlength{\tabcolsep}{0.8pt}
\begin{tabular}{@{}lccccc@{}}
\toprule
Method & SD & C3 & C6 & Myo only & Myo + LAA \\
\midrule
{\mClassMean~\cite{iglesias2015}} & {43.0} & {49.0} & {23.1} & {42.5} & {44.1} \\
\mEM{~\cite{tipping1999,ilin2010}} & 61.2 & 51.5 & 28.4 & 53.0 & 54.9 \\
\midrule
\mStageOne & 51.5\pmsd{0.8} & 48.4\pmsd{1.7} & 18.7\pmsd{0.6} & 44.0\pmsd{0.2} & 46.3\pmsd{1.0} \\
\mSingle & 53.2\pmsd{1.0} & 40.8\pmsd{3.7} & 23.5\pmsd{1.3} & 42.1\pmsd{1.0} & 47.9\pmsd{0.8} \\
\mRegressSingle & 58.6\pmsd{0.0} & 57.1\pmsd{0.4} & 32.9\pmsd{0.6} & 45.5\pmsd{1.5} & 51.2\pmsd{0.5} \\
{\mRegress} & {57.8\pmsd{0.6}} & {59.4\pmsd{0.3}} & {33.9\pmsd{0.3}} & {51.5\pmsd{0.3}} & {54.3\pmsd{0.9}} \\
{\mBackground} & {29.5\pmsd{2.4}} & {0.1\pmsd{0.1}} & {0.0\pmsd{0.0}} & {31.7\pmsd{1.3}} & {21.3\pmsd{12.4}} \\
\ours & 56.6\pmsd{0.3} & 57.3\pmsd{0.4} & 31.6\pmsd{0.6} & 47.8\pmsd{0.6} & 52.0\pmsd{0.5} \\
\mFull\ {(oracle)} & 57.8\pmsd{0.9} & 57.4\pmsd{0.7} & 33.3\pmsd{1.2} & 46.7\pmsd{0.8} & 51.1\pmsd{0.9} \\
\bottomrule
\end{tabular}
\caption{\textbf{{Simulated Fragments: Completion per Condition Set}} (100 test cases; IoU in \%; learned rows: three
  seeds).}
\label{tab:supp:A4}
\end{table}

\input{tab/supp_a4_generation}

\begin{table}[!htbp]
\centering
\scriptsize
\setlength{\tabcolsep}{3pt}
\begin{tabular}{@{}llcc@{}}
\toprule
\multicolumn{2}{@{}l}{{Simulated fragments} (Table~2{, \ref{tab:supp:controlled_full}})} & Overall & Indirect \\
\midrule
\ours & mean score & 54.3\pmsd{0.4} & 40.6\pmsd{0.6} \\
 & majority vote & 54.7\pmsd{0.4} & 41.4\pmsd{0.5} \\
 & worst sample & 52.1\pmsd{0.4} & 36.5\pmsd{0.9} \\
 & best sample$^\dagger$ & 56.4\pmsd{0.4} & 44.6\pmsd{0.5} \\
\mRegress & one prediction & 56.1\pmsd{0.4} & 43.3\pmsd{0.6} \\
\mFull (oracle) & mean score & 55.3\pmsd{0.9} & 42.7\pmsd{1.3} \\
\bottomrule
\end{tabular}

\medskip
\begin{tabular}{@{}llcc@{}}
\toprule
\multicolumn{2}{@{}l}{\IC holdout (Table~3)} & Chambers & PV, LAA \\
\midrule
\ours & mean score & 64.2\pmsd{0.4} & 25.1\pmsd{1.6} \\
 & worst sample & 62.5\pmsd{0.4} & 22.4\pmsd{1.5} \\
 & best sample$^\dagger$ & 65.9\pmsd{0.5} & 27.7\pmsd{1.8} \\
\mRegress & one prediction & 63.5\pmsd{1.4} & 29.5\pmsd{0.9} \\
\bottomrule
\end{tabular}
\caption{\textbf{Five Samples per Request} (test; IoU in \%; mean $\pm$ std over three seeds). Top: {simulated fragments of} \IC
  completion, 100 cases, Overall and Indirect as in Table~2 of the main paper. Bottom: the \IC holdout of Table~3,
  {with the full method comparison in \cref{tab:supp:inthewild_full_test_20261116}}, 100 cases, 600 and 200 requests per seed. Mean score: each sample is scored and the five scores are averaged, {the corresponding entries in Table~2 of the main paper and \cref{tab:supp:inthewild_full_test_20261116}}. Majority vote ({simulated-fragment} setting only): one mask per request with the voxels set in at
  least three of the five samples. Worst and best sample: the lowest and highest of the five scores. $^\dagger$Picking
  the best sample needs the reference, so it is an upper bound.}
\label{tab:supp:samples}
\end{table}

\begin{table}[!htbp]
\centering
\scriptsize
\setlength{\tabcolsep}{1.1pt}
\begin{tabular}{@{}lcccc@{}}
\toprule
 & \multicolumn{2}{c}{\shortstack{{Simulated fragments}\\{(Table~2{, \ref{tab:supp:controlled_full}})}}} & \multicolumn{2}{c}{\IC holdout (Table~3)} \\
\cmidrule(lr){2-3}\cmidrule(l){4-5}
Method & Overall & Indirect & Chambers & PV, LAA \\
\midrule
\mEM{~\cite{tipping1999,ilin2010}} & 46.1 & 71.5 & 42.5 & 84.6 \\
\mCSDI{~\cite{csdi2021}} & -- & -- & 35.5\pmsd{1.2} & 68.4\pmsd{1.5} \\
\midrule
\mSingle & 50.9\pmsd{0.4} & 83.4\pmsd{3.0} & 43.9\pmsd{3.2} & 69.7\pmsd{1.2} \\
\mRegress & 43.9\pmsd{0.4} & 56.7\pmsd{0.6} & 36.5\pmsd{1.4} & 70.5\pmsd{0.9} \\
\mFull (oracle) & 34.8\pmsd{1.1} & 40.5\pmsd{1.1} & -- & -- \\
\ours & \textbf{36.7}\pmsd{0.3} & \textbf{45.6}\pmsd{0.2} & \textbf{29.9}\pmsd{0.7} & \textbf{58.9}\pmsd{2.2} \\
\bottomrule
\end{tabular}
\caption{\textbf{Energy Score of the Completions} (test; $\times100$; lower is better; mean $\pm$ std over three
  seeds). With the distance $1-$IoU: the mean distance of the five samples to the reference minus half their mean
  pairwise distance; a single prediction scores $1-$IoU, {100 minus its IoU in {\cref{tab:supp:controlled_full}} or \cref{tab:supp:inthewild_full_test_20261116} (which include the GH variants).} Cases, requests and
  aggregation as in \cref{tab:supp:samples}.
  \mEM: one fit, with the setting of the same column in Tables~2 and~3. Bold: lowest without the oracle.}
\label{tab:supp:energy}
\end{table}

\subsection{Completion on Four Datasets per Structure}
\label{supp:A3}

{\Cref{tab:supp:inthewild_full_test_20261116} extends Table~3 of the main paper with GH (single-target), GH (regression) and the four per-dataset rule pass rates. The main table lists the published baselines, \ours and the oracle block, with the whole-heart and reference-based metrics. For its non-oracle methods, the unweighted dataset averages are Class mean $92.7$, PPCA-EM $85.8$, CSDI masking $93.8\pm0.7$ and \ours $93.5\pm0.7$ (\%; mean $\pm$ std across seeds where applicable).}

\begin{table*}[t]
\centering
\scriptsize
\setlength{\tabcolsep}{2.2pt}
{%
\begin{tabular}{@{}l ccc cccc c cc c@{}}
\toprule
& & & & \multicolumn{5}{c}{Never annotated: rule pass rate $\uparrow$}
& \multicolumn{2}{c}{\IC holdout: IoU $\uparrow$}
& \TS silver: IoU $\uparrow$ \\
\cmidrule(lr){5-9}\cmidrule(lr){10-11}\cmidrule(lr){12-12}
Method & Cond. & Nonlin. & Gen. & \IC & \WHS & \TS & \HD & Whole heart & Chambers & PV, LAA & Chambers \\
\midrule
\mClassMean~\cite{iglesias2015}            & -- & -- & -- & 89.2 & 90.0 & \textbf{93.5} & \textbf{98.0} & 61.1 & 54.1 & 18.3 & 48.5 \\
\mEM~\cite{tipping1999,ilin2010}  & \checkmark & -- & \checkmark & 86.8 & 92.9 & 79.8 & 84.0 & 50.2 & 57.5 & 15.4 & 52.3 \\
\mCSDI~\cite{csdi2021}                     & \checkmark & \checkmark & \checkmark & 97.0\pmsd{1.2} & 97.7\pmsd{1.3} & 91.9\pmsd{0.6} & 88.5\pmsd{0.5} & 74.4\pmsd{3.8} & 60.8\pmsd{1.4} & 24.0\pmsd{1.8} & 55.4\pmsd{1.1} \\
\midrule
\mSingle                                   & \checkmark & \checkmark & \checkmark & \textbf{98.4}\pmsd{0.3} & 97.1\pmsd{1.2} & 83.8\pmsd{1.4} & 47.5\pmsd{8.8} & 76.5\pmsd{1.0} & 51.7\pmsd{3.8} & 24.4\pmsd{1.2} & 59.1\pmsd{0.3} \\
\mRegress          & \checkmark & \checkmark & -- & \textbf{98.4}\pmsd{0.6} & \textbf{99.5}\pmsd{0.8} & 83.0\pmsd{2.1} & 90.0\pmsd{2.0} & \textbf{79.6}\pmsd{1.4} & 63.5\pmsd{1.4} & \textbf{29.5}\pmsd{0.9} & \textbf{59.5}\pmsd{1.4} \\
\ours                                      & \checkmark & \checkmark & \checkmark & 98.0\pmsd{0.4} & 98.9\pmsd{0.5} & 90.6\pmsd{2.0} & 86.4\pmsd{1.4} & 75.1\pmsd{3.9} & \textbf{64.2}\pmsd{0.4} & 25.1\pmsd{1.6} & 58.5\pmsd{1.0} \\
\midrule
\multicolumn{12}{@{}l}{\emph{Oracle: the withheld structures annotated during training}} \\
\mVHS~\cite{chen2026vecheart}             & \checkmark & \checkmark & -- & -- & -- & -- & -- & -- & 70.9\pmsd{0.4} & 42.0\pmsd{1.0} & 57.5\pmsd{0.3} \\
\ours                                      & \checkmark & \checkmark & \checkmark & -- & -- & -- & -- & -- & 73.2\pmsd{0.4} & 41.3\pmsd{0.6} & -- \\
\bottomrule
\end{tabular}}
\caption{{\textbf{Completion on Four Datasets: Full Comparison} (test, \%). Table~3 of the main paper with the GH variants and the per-dataset rule pass rates. Never annotated: \IC 100, \WHS 14, \TS 84 and \HD 5 cases; Whole heart pools all 203 cases. Protocols and validation-selected PPCA-EM settings: \cref{supp:protocol4}. Mean $\pm$ std over three seeds where given. Bold: best non-oracle result in this full comparison, including GH variants.}}
\label{tab:supp:inthewild_full_test_20261116}
\end{table*}

\Cref{tab:supp:A3nat} lists the rule pass rate of every structure that a dataset never annotated, and
\cref{tab:supp:A3ref} the IoU of every structure with a reference. On the chamber group of the validation holdout
(predictions regenerated as in \cref{supp:A9}), 95.0 (\ours), 91.6 (\mSingle) and 95.2 (\mEM) percent of the outputs are single components, only the pulmonary artery failing; on
the appendage all are.

\input{tab/supp_a3_natmiss}
\input{tab/supp_a3_reference}

\paragraph{GH Variants.}
{\mRegress is comparable to \ours on holdout and silver chambers, completes more whole hearts (79.6 vs.\ 75.1), and has higher IoU on pulmonary veins and the appendage (29.5 vs.\ 25.1), but cannot sample. {Per structure, \mRegress passes fewer rules than \ours on \TS (83.0 vs.\ 90.6), because of the slab scans (42.2 vs.\ 77.2, \cref{tab:supp:tsslab}), and more on the other three datasets. Averaged over the 18 dataset--structure cells of the imaging datasets, as in Table~6 of the main paper, it passes fewer (89.4 vs.\ 94.5 on the validation cases).} \mSingle falls behind on holdout chambers (51.7 vs.\ 64.2) and on the \HD never-annotated structures (47.5 vs.\ 86.4). On slab scans, \ours and \mCSDI each pass 77.2\% of the per-structure rules, whereas \mSingle and \mRegress pass fewer than half. These results qualify the main-table comparison with the published baselines. For \HD caps on the 21 \TS slab scans, \ours also exceeds \mRegress (52.8\% vs.\ 13.4\%; \cref{tab:supp:tsslab}); both score 87.9\% on the other 63 scans.}

\paragraph{Five Samples on the Holdout.}
\Cref{tab:supp:samples} (bottom) {splits the holdout columns of \cref{tab:supp:inthewild_full_test_20261116} by sample}. On the chambers, the best of the
five samples of \ours is above \mRegress for every seed; on the pulmonary veins and appendage, even the best sample is
below \mRegress for every seed. The diversity of the five samples, their mean pairwise $1-$IoU as in Table~2, needs no
reference. Its Spearman correlation with their error, one minus their mean IoU, is 0.75 over the 600 chamber requests
of a seed but only 0.08 to 0.51 within one structure (100 requests; highest for PA): the diversity separates PA and
the myocardium, the least accurate and most diverse of the six, from the other four more than it ranks the
completions of one structure. Over the 200 vein and appendage requests it is 0.04, and 0.30 and 0.19 within PV and
LAA. Correlations are means over the three seeds. Scored as a distribution (\cref{tab:supp:energy}; definition in \cref{supp:A4}), \ours is below \mRegress by 6.6 [6.1, 7.1] points on the chambers and by 11.6 [10.8, 12.4] on the pulmonary veins and appendage, where its mean IoU is the lower one, with the same sign for every seed.
Here too the samples are narrow: their mean pairwise distance is 0.33 and 0.43 of their mean distance to the reference. The masks of the holdout samples were not stored, so the volume and
voxel checks of \cref{supp:A4} are not repeated here.

\paragraph{Scans Covering a Slab of the Heart.}
In 21 of the 84 \TS test cases (and 27 of the 84 validation cases) the labels span less than 90\,mm along one axis,
so the scan covers only a slab of the heart; the rule was fixed on the label extents before any test case was scored.
\Cref{tab:supp:tsslab} {reports the \TS results of \cref{tab:supp:inthewild_full_test_20261116,tab:supp:hd50_full_test_20261116} (some of the methods also appear in Tables~3 and 4 of the main paper)} on all 84 test cases, on the other
63 and on the 21 slab scans.

\input{tab/supp_ts_slab}

\paragraph{Whole Hearts per Dataset.}
\Cref{tab:supp:wholeheart} {splits the whole-heart column of \cref{tab:supp:inthewild_full_test_20261116} by dataset (some of the methods also appear in Table~3 of the main paper)}. The datasets
request different numbers of structures per heart, so the rates compare methods {only} within a dataset.

\input{tab/supp_wholeheart_dataset}

\subsection{Frame and Fragmentation}
\label{supp:frame}

\paragraph{Visible-Only Frame.}
In the chamber holdout the frame is derived from the complete \IC heart. We instead regress the
heart's centroid and volume from the visible structures (pulmonary veins, left atrial appendage, coronary arteries,
aorta) on \IC training cases, renormalize the held-out cases with this estimate, re-encode their visible structures,
complete them, and score the result after mapping it back to the original frame (\cref{tab:supp:A8}); \mClassMean
places its templates in the estimated frame. The
regressor is fitted either on \IC training cases or, without touching any \IC chamber label, on \TS training cases
from the pulmonary veins, left atrial appendage and aorta. Every method loses accuracy with the estimated frame, between
3.9 and 11.6 IoU points; \ours stays ahead of \mClassMean and \mEM and within 0.4 points of \mRegress.

\begin{table}[!htb]
\centering
\scriptsize
\setlength{\tabcolsep}{1.7pt}
\begin{tabular}{@{}lccc@{}}
\toprule
& Original & \multicolumn{2}{c}{From visible structures} \\
\cmidrule(lr){3-4}
Method & frame & fit on \IC & fit on \TS \\
\midrule
\mClassMean{~\cite{iglesias2015}} & 54.9 & 51.0 & 47.0 \\
\mEM{~\cite{tipping1999,ilin2010}} ($T{=}30$) & 58.0 & 53.6 & 49.5 \\
\midrule
\mRegress & 63.9 & 58.0 & 53.0 \\
\ours & 64.2 & 57.7 & 52.6 \\
\ours $-$ \mClassMean & $+9.3$ {\tiny[8.2, 10.3]} & $+6.7$ {\tiny[5.8, 7.6]} & $+5.6$ {\tiny[5.0, 6.3]} \\
\ours $-$ \mEM & $+6.2$ {\tiny[5.1, 7.2]} & $+4.1$ {\tiny[3.2, 5.0]} & $+3.1$ {\tiny[2.5, 3.7]} \\
\ours $-$ \mRegress & $+0.3$ {\tiny[$-$0.1, 0.8]} & $-0.3$ {\tiny[$-$0.6, 0.1]} & $-0.4$ {\tiny[$-$0.7, $-$0.0]} \\
\bottomrule
\end{tabular}
\caption{\textbf{Chamber Holdout with the Frame Estimated from Visible Structures} (100 validation cases, 600
  targets; IoU in \%; \ours and \mRegress: three seeds). The frame regressor is fitted on \IC or on \TS training cases. Differences are paired over the cases, with 95\% case-bootstrap intervals. The tokenizer reconstructs the references at 96.2,
  96.1 and 96.1.}
\label{tab:supp:A8}
\end{table}
\paragraph{Cost of Fragmentation.}
The same conditions as in the holdout, completed by the models trained with the group annotated in \IC
(\cref{tab:supp:A8b}): \ours loses 9.8 [9.2, 10.4] IoU points on the chamber group and 16.6 [15.1, 18.1] on the veins
and appendage from never having seen them annotated, \mRegress 9.6 and 15.8, and \mEM 19--21 and 33--39 ($n=100$
cases). With the group annotated, \mEM scores highest on both groups.

\begin{table}[!htb]
\centering\scriptsize
\setlength{\tabcolsep}{3pt}
\begin{tabular}{@{}lcc cc@{}}
\toprule
& \multicolumn{2}{c}{Chamber group} & \multicolumn{2}{c}{PV, LAA} \\
\cmidrule(lr){2-3}\cmidrule(lr){4-5}
Method & held out & annotated & held out & annotated \\
\midrule
\mEM{~\cite{tipping1999,ilin2010}} ($T{=}0$)  & 54.8 & 75.7 & 15.3 & 47.9 \\
\mEM{~\cite{tipping1999,ilin2010}} ($T{=}30$) & 58.0 & 77.3 & 10.1 & 49.4 \\
\midrule
\mRegress       & 63.9 & 73.5 & 28.7 & 44.5 \\
\ours           & 64.2 & 74.0 & 25.2 & 41.8 \\
\bottomrule
\end{tabular}
\caption{\textbf{Cost of Fragmentation}: the holdout conditions completed by models trained with the group held out
  or annotated in \IC (100 validation cases; three seeds for learned rows; IoU in \%).}
\label{tab:supp:A8b}
\end{table}

\subsection{Cutting Co-occurrence}
\label{supp:A5}

\paragraph{Cutting Co-occurrence (Table~7 of the Main Paper).}
Only the 798 \IC training cases are used; the tokenizer and its latents are unchanged, and the heart derived from the
chambers is hidden throughout. The training cases are shuffled once: the first $n_X$ are carriers (annotating $A$ and
$X$), and the rest are split into two halves, $M$ and $S$. With bridge, $M$ annotates $A$, $B$ and the other native
structures and $S$ annotates $B$; without bridge, $M$ annotates $A$ and the other structures and $S$ annotates $B$
only. Each structure of $B$ is thus annotated in 758 training cases with the bridge and in 379 without it (718 and 359
at $n_X=80$), while $A$ (419) and $X$ (40) are unchanged. Each structure of $X$ is completed on 100 validation cases with five samples, using the final weights. Paired
differences ($n=100$ cases): indirect, with minus without bridge, $+7.2$ [6.2, 8.2] at $n_X=40$ and $+6.2$ [5.4, 7.1]
at 80; direct, $+0.2$ [$-0.2$, 0.6]; oracle minus with bridge, $+2.4$ and $+2.9$. With $n_X=80$ (one seed), \ours reaches 63.2 / 65.5 IoU (direct / indirect) with the bridge and 61.5 / {59.2}
without it. Without the bridge, the centroid
error of indirect completions grows from 5.19 to 6.62\,mm ($n_X=40$). \mClassMean in Table~7 uses the 40 carriers of $X$ and reaches 50.7 IoU; building it from all 798 training
cases gives 51.1 IoU. With $X=$ coronary arteries, every {non-oracle} method stays below 10 IoU and the bridge adds 0.9--1.7 for \ours.

\paragraph{Matched Annotation Counts.}
Without the bridge, $B$ is also annotated in half as many cases. A matched bridge keeps every per-structure count of
the cut and changes only which structures co-occur: $M$ annotates $A$ and $B$, and $S$ annotates the remaining native
structure, the coronary arteries ($X=$\{RA, PA, LA\}, $n_X=40$, three seeds; training is otherwise identical). Each
case of $S$ then annotates a single structure, so these 379 cases enter training only as unconditional generation of
that structure, whereas in the cut they also give completion tasks within $B$. With the matched bridge, \ours reaches
61.0 / 62.8 IoU (direct / indirect). Paired differences ($n=100$ cases): indirect, matched bridge minus without
bridge, $+5.7$ [4.7, 6.8], and with bridge minus matched bridge, $+1.5$ [1.0, 1.9]; direct, $-0.6$ [$-1.1$, $-0.2$]
and $+0.8$ [0.5, 1.2]. Of the 7.2 points that the bridge adds to indirect completion, 5.7 thus remain when the counts
are matched. \mEM, with $T$ chosen on the evaluated cases as in Table~7 of the main paper (an upper bound), reaches 64.8 / 63.8 with the matched bridge.

\paragraph{Frame Estimated from the Conditions.}
In Table~7 of the main paper the frame of a case comes from its complete heart, which contains $X$. We repeat the
indirect completions in a frame estimated from $B$ alone, using the regressor of \cref{supp:frame} that is fitted on
\TS training cases: its inputs are the pulmonary veins, the appendage and the aorta, that is, $B$, and it uses no \IC
chamber label. $B$ is re-encoded in the estimated frame, the models with bridge, without bridge and with the matched
bridge ($n_X=40$, three seeds each) complete $X$ from it with the same noise as before, and the completions are
scored after mapping them back to the original frame (\cref{tab:supp:cut_frame}). No model is retrained, and
\mClassMean places its templates in the estimated frame. The estimated heart centroid is off by 7.4\,mm on average.
In this frame the bridge adds 5.2 [4.5, 6.0] IoU points, against 7.2 [6.2, 8.2] in the original frame, and 4.3
[3.6, 5.0] with matched counts, against 5.7 [4.7, 6.8] ($n=100$ cases). The effect of the bridge is thus 1.9
[1.1, 2.8] points smaller when the frame is estimated without $X$, and it remains for each of the three structures
(4.1 to 6.8 points). Our models lose 2.6 to 4.6 points with the estimated frame, mostly on the right atrium (7.6 to
10.1 points, against at most 2.2 on the other two structures). \mClassMean loses 6.3 points on the right atrium and
gains 3.4 and 5.1 on the pulmonary artery and the left atrium, so that it does not lose overall. Without the bridge,
\ours is then 3.1 [2.4, 3.9] points above \mClassMean, against 6.5 [5.3, 7.6] in the original frame, and level with
it on the right atrium ($-0.1$ [$-0.9$, 0.6]).

\begin{table}[!htb]
\centering
\scriptsize
\setlength{\tabcolsep}{2.5pt}
\begin{tabular}{@{}lcc@{}}
\toprule
& Original & Frame \\
Method & frame & from $B$ \\
\midrule
\mClassMean{~\cite{iglesias2015}} & 50.7 & 51.4 \\
\midrule
\ours, with bridge & 64.3 & 59.7 \\
\ours, matched bridge & 62.8 & 58.8 \\
\ours, without bridge & 57.1 & 54.5 \\
\midrule
with $-$ without bridge & $+7.2$ {\tiny[6.2, 8.2]} & $+5.2$ {\tiny[4.5, 6.0]} \\
matched $-$ without bridge & $+5.7$ {\tiny[4.7, 6.8]} & $+4.3$ {\tiny[3.6, 5.0]} \\
without bridge $-$ \mClassMean & $+6.5$ {\tiny[5.3, 7.6]} & $+3.1$ {\tiny[2.4, 3.9]} \\
\bottomrule
\end{tabular}
\caption{\textbf{Cutting Co-occurrence with the Frame Estimated from $B$} (indirect completion of $X$ from $B$,
  $n_X=40$; 100 validation cases, 300 targets; IoU in \%; three seeds for \ours). Differences are paired over the
  cases, with 95\% case-bootstrap intervals. The tokenizer reconstructs the references at 96.0 and 95.9.}
\label{tab:supp:cut_frame}
\end{table}

\subsection{Condition Dependence}
\label{supp:A7}

To test whether the conditions are used, we repeat the holdout and \TS silver completions with the condition latents
of a case replaced by those of another case of the same dataset and visible set (the donor; one fixed assignment),
with the noise unchanged, and score the output against the reference of the original case. The donor baseline is the
agreement of the donor's own tokenizer reconstruction, placed in the original case's frame, with that reference
(\cref{tab:supp:A7}). For \ours the swap lowers the chamber group by 15.6 [14.2, 17.1] IoU points and the veins and
appendage by 13.2 [11.6, 14.9] ($n=100$ cases), to 2.3 above and 2.7 below this baseline, and below \mClassMean on both groups (54.9 and 18.1); on the \TS silver chambers it
lowers \ours by 13.2--14.6 points per seed ($n=78$ cases), to this baseline. \mSingle and \mRegressSingle follow the
conditions as well; \mEM loses 0.6--4.3 points on the holdout and 3.4--7.7 on \TS, smaller changes than for \ours.
The consistency of simultaneously generated structures is reported through the rules of the main tables.

\begin{table*}[!tp]
\centering\scriptsize
\setlength{\tabcolsep}{3pt}
\begin{tabular}{@{}lccc ccc ccc@{}}
\toprule
& \multicolumn{3}{c}{Chamber group} & \multicolumn{3}{c}{PV, LAA} & \multicolumn{3}{c}{\TS silver} \\
\cmidrule(lr){2-4}\cmidrule(lr){5-7}\cmidrule(lr){8-10}
Method & matched & swapped & donor & matched & swapped & donor & matched & swapped & donor \\
\midrule
\mEM{~\cite{tipping1999,ilin2010}} ($T{=}0$)  & 54.8 & 54.2 & --    & 15.3 & 14.5 & --    & 47.3 & 44.0 & -- \\
\mEM{~\cite{tipping1999,ilin2010}} ($T{=}30$) & 58.0 & 53.7 & --    & 10.1 & 7.8 & --    & 49.6 & 42.0 & -- \\
\midrule
\mSingle        & 51.7 & 42.4 & 46.3 & 24.2 & 12.8 & 14.7 & 59.0 & 45.5 & 43.1 \\
\mRegressSingle & --    & --    & --    & --    & --    & --    & 57.9 & 43.2 & 43.1 \\
\ours           & 64.2 & 48.6 & 46.3 & 25.2 & 12.0 & 14.7 & 57.1 & 43.2 & 43.1 \\
\bottomrule
\end{tabular}
\caption{\textbf{Matched versus Swapped Conditions} (validation; IoU in \%; three seeds for learned rows). Holdout groups:
  100 \IC cases, 600 and 200 targets; \TS silver: matched on the 79 cases with quality-controlled silver labels (370 pairs), swapped
  and donor on the 78 of them with a donor (369 pairs). Donor: the donor's own
  structures against the reference. \mEM uses one deterministic output. The \TS differences in the text are paired over the 78 cases.}
\label{tab:supp:A7}
\end{table*}

\paragraph{Mesh-Only Structures within \HD.}
The imaging cases have no reference for the 16 mesh-only structures, but the \HD cases do. On the five \HD test cases
we withhold these structures and complete them from the case's right ventricle, left ventricle and myocardium, the
structures that \HD shares with \IC and \WHS, in one joint sample with the ten imaging-derived structures that \HD
lacks, which are not scored. Each output is compared with the labels of its own case and, placed in the frame of each
of the other four test cases, with theirs (\cref{tab:supp:occl}). For \ours, in IoU, the valve planes are closer to their own
case than to the others (25.7\% against 13.6\%), the walls, mostly the RV wall, and the stumps less so (19.0\%
against 15.0\% and 7.4\% against 5.3\%), but the orifice caps are not (7.4\% against 7.6\%): on average, the completed
caps match their own case about as well as \mClassMean does (7.4\%). In the own columns, \mRegress is closer than
\ours in every group, in IoU and in ASSD, \mTransplant is the closest for the valve planes and stumps, and every
method stays far from the tokenizer reconstruction. The setup favors own over others: the frame of an \HD case is
computed from its filled mesh, which includes the withheld structures, and its ventricles are the blood pools that
the mesh encloses (\cref{supp:processing}), so the valve planes, the RV wall and, in part, the stumps border the
conditions by construction; the models also saw these structures together with the ventricles in the 40 \HD training
cases. With five cases the result is descriptive: for \ours, the IoU difference, own minus others, is positive in
four of the five cases over all 16 structures and in two for the caps; for \mClassMean, whose difference is zero on
average by construction, it is positive in three and three. This is evidence within \HD only and does not validate
the mesh-only structures on the imaging cases, which have no reference for them.

\input{tab/supp_hd50_occlusion}

\paragraph{Chamber Volumes.}
All methods complete in a frame scaled by the heart size of the case, so the volume of a completed chamber in mL
follows the heart even for the fixed \mClassMean: on the \TS silver chambers (test cases with the whole heart in view,
63 cases, 347 case--structure pairs), completed and reference volumes have a Spearman correlation of 0.88 for
\mClassMean and 0.91 for \ours. We therefore compare the share of the heart volume that each chamber takes
(\cref{tab:supp:volume}). The completed shares of \ours rank the cases (correlation with the reference share 0.43,
95\% case-bootstrap interval 0.33--0.51; \mClassMean, whose share is nearly constant, 0.07), more clearly than those of \mEM
(0.29) and comparably to \mRegress (0.48). They are not closer to the reference than a constant share: once the
median bias of each method is removed, the median volume error is 7.3\% for \ours and 7.8\% for \mClassMean
(difference $-0.5$, interval $-1.9$ to $0.6$). On the \IC chamber holdout (100 validation cases, 600 pairs), where
the frame is computed from the withheld chambers themselves, both differences are clear (correlation 0.50 against
0.01; error 9.6\% against 13.0\%), and \mRegress is again comparable to \ours. The settings, metrics and criteria of
this analysis were fixed before any of its numbers were computed; the silver references are the quality-controlled
TotalSegmentator~v1 labels of \cref{supp:protocol4}.

\begin{table}[!htbp]
\centering\scriptsize
\setlength{\tabcolsep}{1.5pt}
\begin{tabular}{@{}lcccc@{}}
\toprule
& Share corr. & Error (\%) & Total error (\%) & mL corr. \\
\midrule
\multicolumn{5}{@{}l}{\emph{\TS silver chambers, test, whole heart in view (63 cases, 347 pairs)}} \\
\mClassMean{~\cite{iglesias2015}} & 0.07 {\tiny[$-0.03$, 0.15]} & 7.8 {\tiny[6.5, 9.4]} & 13.9 & 0.88 \\
\mEM{~\cite{tipping1999,ilin2010}} & 0.29 {\tiny[0.20, 0.37]} & 9.2 {\tiny[7.5, 10.5]} & 15.2 & 0.87 \\
\midrule
\mRegress & 0.48 {\tiny[0.37, 0.56]} & 7.0 {\tiny[6.1, 8.0]} & 11.9 & 0.91 \\
\ours & 0.43 {\tiny[0.33, 0.51]} & 7.3 {\tiny[6.5, 8.2]} & 12.9 & 0.91 \\
\midrule
\multicolumn{5}{@{}l}{\emph{\IC chamber holdout, validation (100 cases, 600 pairs)}} \\
\mClassMean{~\cite{iglesias2015}} & 0.01 {\tiny[$-0.06$, 0.09]} & 13.0 {\tiny[10.7, 16.3]} & 12.5 & 0.75 \\
\mEM{~\cite{tipping1999,ilin2010}} & 0.18 {\tiny[0.09, 0.27]} & 9.4 {\tiny[7.9, 10.9]} & 10.7 & 0.82 \\
\midrule
\mRegress & 0.52 {\tiny[0.45, 0.57]} & 9.4 {\tiny[8.4, 10.5]} & 11.2 & 0.85 \\
\ours & 0.50 {\tiny[0.42, 0.56]} & 9.6 {\tiny[8.5, 10.6]} & 10.5 & 0.86 \\
\bottomrule
\end{tabular}
\caption{\textbf{Volumes of Completed Chambers} (six structures, equal weight). Share corr.: Spearman correlation
  across cases between the completed and the reference share of the heart volume. Error: median absolute volume
  error after removing the median bias of the method. Total error: median absolute relative volume error. mL corr.:
  Spearman correlation of the volumes in mL, which the shared scale inflates. Brackets: 95\% case-bootstrap intervals
  (5,000 resamples). \ours: each of five samples per case and three seeds scored on its own, then averaged;
  \mRegress: three seeds{; \mEM: $T{=}30$}.}
\label{tab:supp:volume}
\end{table}

\subsection{Rules versus IoU}
\label{supp:A9}

On the cross-source holdout we resample the predictions of the holdout runs of the main table and of \mEM with the
same seeds, decode them, and compute both IoU and the label-free rules and structural measures used for
never-annotated structures; we then compare how the two rank methods and cases. This tests whether the rules, which carry the
never-annotated columns, agree with a reference where one exists (\cref{tab:supp:A9}). Across 11 sets of
predictions (six Stage-2 runs and five \mEM settings), the Spearman correlation between mean IoU and all-rule pass rate is 0.636
(chamber group) and 0.436 (pulmonary veins and appendage) for single requests, and 0.882 and 0.527 for joint
requests. The rules also respond to wrong combinations: reassembling the 200 unconditional samples of \ours so that
each structure comes from a different sample lowers the per-structure pass rate from 91.6 / 91.5 / 94.3\% to 72.4 /
76.1 / 77.5\% (three seeds) and the share of samples with all 13 imaging-derived structures passing from 36.0 / 30.0
/ 52.5\% to 8.0 / 7.5 / 11.5\%. We also swap the conditions of the never-annotated completions (as in \cref{supp:A7}; seed 42,
first sample). This control uses the three imaging datasets (198 cases before pairing), excluding the five \HD cases;
197 cases have outputs in both the matched and donor-swapped arms under the same-source, same-visible-mask donor
policy. On this paired set, swapping the conditions lowers the per-structure pass rate from 93.7 to 85.3\% and the whole-heart rate from 72.1 to
45.2\%.

\begin{table}[!htbp]
\centering
\scriptsize
\setlength{\tabcolsep}{2.5pt}
\begin{tabular}{@{}lcccc@{}}
\toprule
& \multicolumn{2}{c}{Chamber group} & \multicolumn{2}{c}{PV, LAA} \\
\cmidrule(lr){2-3}\cmidrule(lr){4-5}
Method & single & joint & single & joint \\
\midrule
\mEM{~\cite{tipping1999,ilin2010}}    & 58.0 / 94.5 & 58.0 / 94.5 & 15.3 / 80.5 & 15.3 / 80.5 \\
\midrule
\mSingle & 51.7 / 91.5 & 52.1 / 89.7 & 24.2 / 93.5 & 24.1 / 93.5 \\
\ours   & 64.2 / 95.0 & 65.0 / 95.3 & 25.2 / 91.4 & 25.2 / 91.8 \\
\bottomrule
\end{tabular}
\caption{\textbf{IoU / All-Rule Pass Rate on Held-Out Predictions} (100 validation cases; \%). Single: one target per
  request; joint: the whole group per request. \mEM is deterministic, so both columns coincide ($T{=}30$ and
  $T{=}0$).}
\label{tab:supp:A9}
\end{table}

\subsection{Walls}
\label{supp:walls}

On the five \HD validation cases we complete each wall from the remaining structures with \ours (three seeds, five
samples; 75 samples per wall) and measure it against the reference cavity: the share of the cavity surface within
2\,mm of the wall (coverage), the share of wall voxels inside the cavity, and the signed distance of the wall voxels
to the cavity surface (\cref{tab:supp:walls}). The reference walls and their tokenizer reconstructions are measured
the same way; the reconstructions of the LA and RA walls already fail the inside-cavity threshold (0 of 5 cases pass). On
the other datasets the inside-cavity share of the generated walls (seed 42, first sample) has medians of 0.52 / 0.38
/ 0.54 on \IC, 0.55 / 0.48 / 0.43 on \WHS and 0.17 / 0.36 / 0.53 on \TS for the RV / LA / RA walls, and in the
shared frame the median \HD chamber volumes are 0.77 (RA), 0.78 (RV), 0.86 (LA) and 0.90 (LV) of those of \IC
(training cases: 40 and 798). {The heart that sets the frame of an \HD case includes its walls, and that of an \IC
case does not (\cref{supp:processing}).}

\begin{table}[!htb]
\centering\scriptsize
\setlength{\tabcolsep}{3pt}
\begin{tabular}{@{}llcccc@{}}
\toprule
Wall & Source & Coverage & Inside & Signed dist.\ (mm), median / p10 & IoU \\
\midrule
RV & reference      & 0.706 & 0.000 & $+2.48$ / $+0.66$ & -- \\
   & reconstruction & 0.700 & 0.025 & $+2.48$ / $+0.66$ & -- \\
   & \ours          & 0.473 & 0.235 & $+3.18$ / $-2.01$ & 25.4 \\
LA & reference      & 0.882 & 0.000 & $+1.47$ / $+0.65$ & -- \\
   & reconstruction & 0.902 & 0.108 & $+1.37$ / $-0.56$ & -- \\
   & \ours          & 0.524 & 0.303 & $+1.78$ / $-2.23$ & 14.4 \\
RA & reference      & 0.874 & 0.000 & $+1.54$ / $+0.65$ & -- \\
   & reconstruction & 0.882 & 0.066 & $+1.54$ / $+0.65$ & -- \\
   & \ours          & 0.565 & 0.347 & $+1.26$ / $-2.84$ & 16.7 \\
\bottomrule
\end{tabular}
\caption{\textbf{Walls on the \HD Validation Cases} (five cases; \ours: 75 samples per wall; IoU in \%). Coverage: share of the
  cavity surface within 2\,mm of the wall (rule thresholds 0.60 / 0.75 / 0.80 for RV / LA / RA); inside: share of
  wall voxels inside the cavity (threshold 0.05); signed distance of wall voxels to the cavity surface, negative
  inside {(median and 10th percentile, p10, over the wall voxels)}; IoU against the reference wall. {IoU is the
  mean over the 75 samples, and all other values are medians over cases or samples.} Thickness proxy (volume over cavity surface
  area): 3.99 / 2.86 / 2.98\,mm for \ours against 3.96 / 2.39 / 2.94\,mm in the reference.}
\label{tab:supp:walls}
\end{table}

\begin{figure*}[t]
  \centering
  \includegraphics[width=.84\textwidth,height=.68\textheight,keepaspectratio]{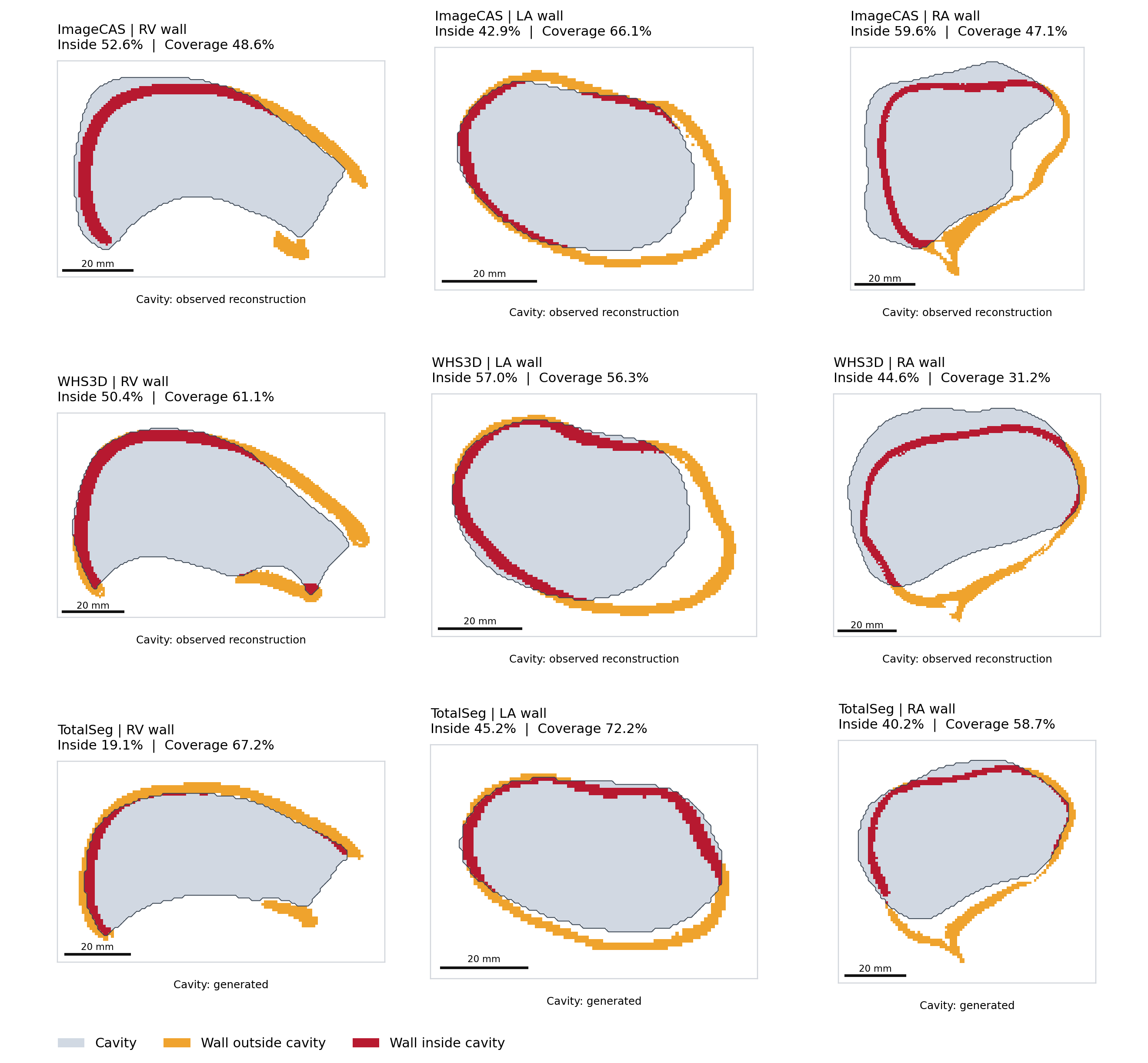}
  \caption{\textbf{Wall--Cavity Overlap for the Figure~4 Validation Cases.}
    {Rows show the ImageCAS, WHS3D and TotalSeg case, and columns the RV, LA and RA walls.} Gray denotes the paired cavity,
    orange the predicted wall outside it, and red the predicted wall inside it.
    Percentages use the full three-dimensional masks; slices are fixed at the
    median cavity-voxel coordinate along {the first axis of the $256^3$ grid}. Cavities are observed
    tokenizer reconstructions for ImageCAS and WHS3D, and generated for TotalSeg.
    All nine pairs exceed the 5\% inside-cavity tolerance. The WHS3D and TotalSeg
    RV walls pass the 60\% coverage threshold but still fail the inside-cavity
    criterion. These fixed examples provide a spatial diagnostic of overlap.}
  \label{fig:supp:wall_overlap_cases}
\end{figure*}

\Cref{fig:supp:wall_overlap_cases} illustrates wall--cavity overlap in the three
validation cases shown in Figure~4 of the main paper. Across the nine wall--cavity pairs, 19.1--59.6\% of wall
voxels lie inside the paired cavity. Two RV walls pass the coverage
threshold but fail the inside-cavity criterion.

\input{tab/supp_exclusive}

\paragraph{Exclusive-Label Analysis (\cref{tab:supp:exclusive}).}
We apply both priority schemes to the same decoded predictions of \ours: seeds 42, 43 and 44, with five samples for
each of the 198 validation cases of \IC (100), \WHS (14) and \TS (84). The exclusive assignment acts on the 29
structure channels; the auxiliary heart and aorta parents are left unchanged and are not part of this assignment.
In scheme A (chambers first), observed structures precede generated structures.
In scheme B (planes first), valve planes, caps and stumps precede chambers and myocardium, then vessels and appendage, then walls; observed structures precede generated structures
within each tier. Each voxel is retained only in the first structure that claims it. The fixed order of
imaging-derived structures within these groups is LV, LA, RV, RA, Myo, AscAo, IVC, PA, DescAo, SVC, LAA, PV,
and coronary arteries; the order of the non-wall \HD structures is mitral valve plane, tricuspid valve plane,
aortic valve plane, pulmonary valve plane, aortic wall stump, PA wall stump, LSPV orifice cap,
LIPV orifice cap, RSPV orifice cap, RIPV orifice cap, SVC orifice cap, IVC orifice cap,
and LAA orifice cap, followed by RV, LA and RA walls in scheme A or in the wall tier of scheme B.

The table averages the three seed results equally. Within each seed, imaging-derived structure pass rates are
averaged equally over the 18 dataset--structure cells (four in \IC, five in \WHS and nine in \TS; 6,130 requests),
whereas the whole-heart rate pools the 990 case--sample hearts. The non-wall rate pools 12,870 requests
(990 hearts $\times$ 13 structures); a request passes only if all applicable rules pass. Each wall rate first
averages the three dataset-specific rates equally. Empty targets or missing required rule values fail, and remain
in the denominator.

The fixed imaging-derived priority was chosen with reference to Stage-1 test reconstruction IoU. These exclusive-label schemes are post-hoc diagnostics evaluated on validation predictions; the main results use the raw decoded predictions.

\subsection{User Study Details}
\label{supp:userstudy}

\input{fig/supp_userstudy_interface}

The user study is a blinded pairwise comparison between \ours and {another method (\mEM or \mRegress)}. Each pair shows one result of \ours and
one result of the other method, where a result is either a completion or a generated sample. One cardiac surgeon{, a clinical fellow and cardiac surgery specialist with 10 years of practice,} rated all pairs. The surgeon took no part in developing the methods or preparing the pairs. In addition, the
surgeon had seen no result of any method before the study and did not know which method produced which result.

\parag{Pairs.}
The study has three comparisons of 20 pairs each: completion against \mRegress (C1), completion against \mEM (C2),
and unconditional generation against \mEM (G). In C1 and C2, the two results of a pair complete the same test case of
\IC, \WHS or \TS. {The completions of \ours and \mRegress come from the seed-42 runs in \cref{tab:supp:inthewild_full_test_20261116}, and the \ours row is also in Table~3 of the main paper.}
Because \ours draws five samples per case, we use the first one. C1 and C2 share no case, but they have the same
dataset mix: 12 \TS cases, 2 of which are slab scans (\cref{tab:supp:tsslab}), 5 \WHS cases and 3 \IC cases. In G, the
two methods have no shared input, so we pair their generated samples by sample index (seed 42 for \ours; Table~5 of
the main paper). In C2 and G, \mEM uses $T{=}3$ (\cref{supp:protocol4,supp:gen}).

\parag{Interface and Protocol.}
The surgeon rated the pairs in an interactive 3D interface (\cref{fig:supp:userstudy_interface}). The two results of a
pair are anonymized as A and B and shown side by side with a synchronized camera. The surgeon can rotate and zoom the
view, hide structures and change their opacity. In a completion pair, the observed structures are the dataset labels
of the case, so they are identical on both sides and only the completed structures differ. For each pair, the surgeon
answers up to three questions, each with A, B or ``both poor.'' Overall asks which heart is more anatomically
plausible. Structures asks which result has the better shapes of the individual structures. Junction asks in which
result the completed structures join the observed structures better; it is asked only for completion pairs, because
a generated sample has no observed structures. All three questions concern anatomical plausibility{ only}. We call an answer decisive if it prefers one of the two results, that is, if it is A or B.
To balance the two sides, the result of \ours is on the left in half of the pairs. The pairs are shown in a random
order that was fixed before the study. To check that the answers are repeatable, four pairs are shown a second time
with the sides swapped; these repeats are not counted in \cref{tab:supp:userstudy}.

\input{tab/supp_userstudy}

\parag{Results.}
On Overall, the surgeon preferred \ours to \mEM in 14 of 14 decisive answers for completion and in 13 of 16 for
generation (\cref{tab:supp:userstudy}). Against \mRegress, the preference on Overall was weaker (13 of 17). It also
did not extend to the other two questions: \ours was preferred in 8 of 13 decisive answers on Structures and in 7 of
16 on Junction. On Structures, ``both poor'' was a frequent answer in all three comparisons (7, 12 and 10 of the 20
pairs). The surgeon thus often judged the shapes of both results as poor. {At the end of the study, the surgeon's only comment concerned the left anterior descending artery, which
differed greatly between results. The coronary arteries are also the structure with the lowest
tokenizer IoU (\cref{tab:supp:A1}).} Finally, in all four
repeated pairs the surgeon gave the same answer on Overall as in the first showing.

\section{Qualitative Results}
\label{supp:gallery}

\begin{figure*}[t]
  \centering
  \includegraphics[width=\textwidth]{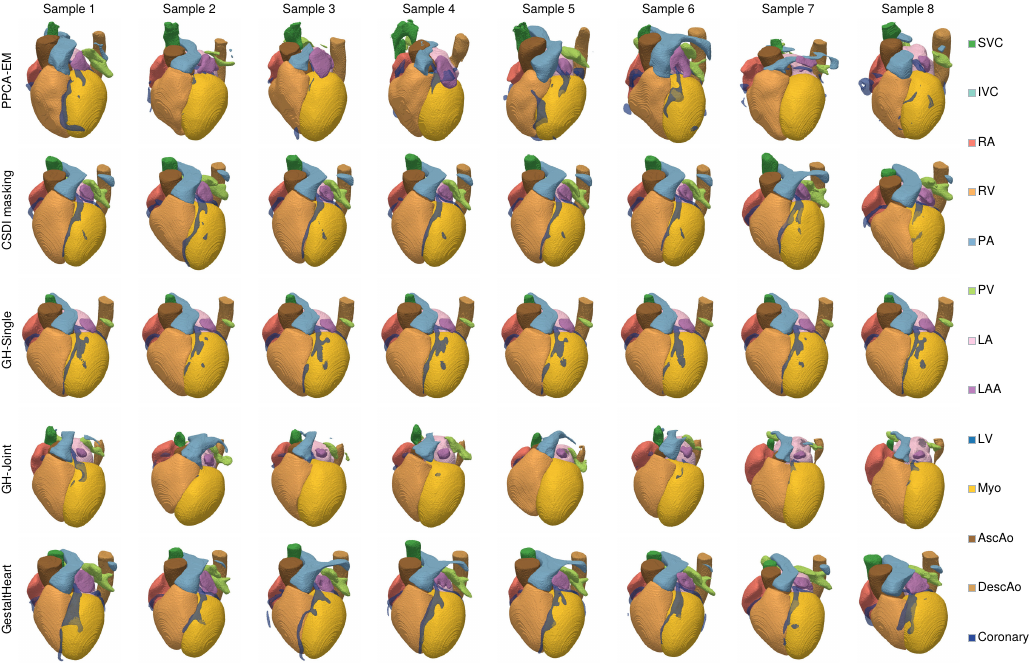}
  \caption{\textbf{Unconditional Samples}, the first eight of 200 per method (seed-42 models; \mEM with $T{=}3$),
    imaging-derived structures only (the \HD structures are generated as well; \cref{fig:supp:generated29} draws them for \ours); coronary arteries translucent. \mCSDI: our backbone trained with the random
    masks of CSDI.}
  \label{fig:supp:generation}
\end{figure*}

\begin{figure*}[t]
  \centering
  \includegraphics[width=\textwidth]{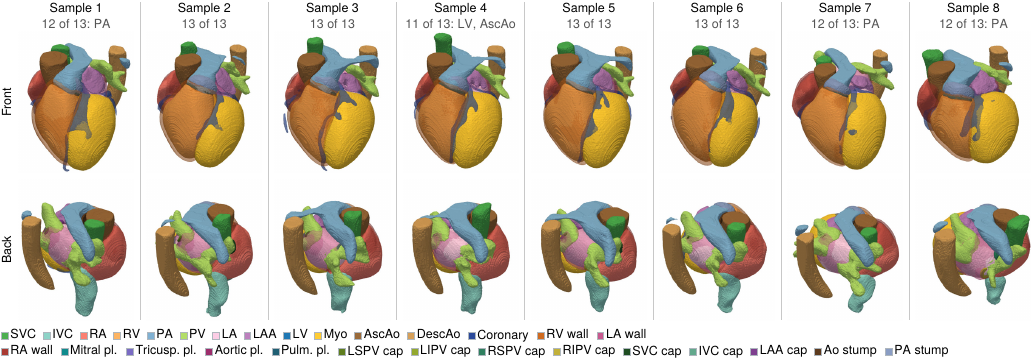}
  \caption{\textbf{Generated Whole Hearts with All 29 Structures.} The eight samples of \ours in \cref{fig:supp:generation}
    (the first eight of seed~42; none is selected), drawn with the 16 \HD structures as well, from the front and from
    the back (turned by 180\textdegree{} about the vertical axis). All eight share one camera and one scale. \HD walls
    and coronary arteries are translucent as in Figure~1 of the main paper. The line under each sample number gives how many of the 13
    imaging-derived structures pass all their rules, and which fail. Four of the eight pass all 13, as do 36.0\% of the 200
    samples of this seed; the 13 non-wall \HD structures pass in all eight and the three walls in none.}
  \label{fig:supp:generated29}
\end{figure*}

{In the figures, GH-Reg, GH-Single and GH-Joint denote \mRegress, \mSingle and \mJointOnly.}
{\Crefrange{fig:supp:completion}{fig:supp:completion:zenodo_hd} show imaging-derived completions on selected validation cases; Case~1 from each imaging dataset appears in Figure~4 of the main paper.}
\Cref{fig:supp:transfer} and \crefrange{fig:supp:hd50}{fig:supp:hd50:totalseg} show mesh-only completions on the imaging
cases. {\Cref{fig:supp:samples} contains the full five-sample sequences for those three cases and Case~1 of
\cref{fig:supp:completion:zenodo_hd}, with observations and camera fixed per case. Samples~1--3 of the imaging cases are shown in Figure~5 of the main paper, and
\cref{fig:supp:closeup_laa,fig:supp:closeup_coronary} enlarge selected structures from those stored samples.} \Cref{fig:supp:closeup_caps,fig:supp:closeup_mitral} enlarge the
pulmonary-vein caps and the mitral valve plane of the cases of \cref{fig:supp:transfer}. {\Cref{fig:supp:failure} shows selected test failure cases}
and \cref{fig:supp:wall_overlap_cases} wall--cavity overlap failures. \Cref{fig:supp:generation} shows eight
unconditional samples per method and \cref{fig:supp:generated29} those of \ours with all 29 structures, and \cref{fig:supp:gallery_img,fig:supp:gallery_hd} show per-structure examples.

\input{fig/suppE_paired}

\clearpage

%% file: tab/supp_structures.tex
\begin{table*}[!t]
\centering
\scriptsize
\setlength{\tabcolsep}{3pt}
\begin{tabular}{@{}r l l >{\raggedright}p{4.3cm} >{\raggedright}p{4.1cm} cccc@{}}
\toprule
\# & Structure & Short name & Definition & Role & \IC & \WHS & \TS & \HD \tabularnewline
\midrule
\multicolumn{9}{@{}l}{\emph{Imaging-derived structures (13)}} \tabularnewline
1  & Superior vena cava       & SVC    & Vein draining into the RA from above                               & Returns upper-body blood to the RA & & & \checkmark & \tabularnewline
2  & Inferior vena cava       & IVC    & Vein draining into the RA from below                               & Returns lower-body blood to the RA & & & \checkmark & \tabularnewline
3  & Right atrium             & RA     & Right atrial cavity                                                & Receives the systemic venous blood & \checkmark & \checkmark & & \tabularnewline
4  & Right ventricle          & RV     & Right ventricular cavity                                           & Pumps blood into the PA & \checkmark & \checkmark & & derived \tabularnewline
5  & Pulmonary artery         & PA     & Pulmonary artery lumen from the pulmonary valve, with the proximal branches & Carries the RV output to the lungs & \checkmark & \checkmark & & \tabularnewline
6  & Pulmonary veins          & PV     & All pulmonary veins as one label                                   & Return oxygenated blood to the LA & \checkmark & & \checkmark & \tabularnewline
7  & Left atrium              & LA     & Left atrial cavity                                                 & Receives the pulmonary venous blood & \checkmark & \checkmark & & \tabularnewline
8  & Left atrial appendage    & LAA    & Left atrial appendage                                              & Part of the LA; common site of thrombi in atrial fibrillation & \checkmark & & \checkmark & \tabularnewline
9  & Left ventricle           & LV     & Left ventricular cavity                                            & Pumps blood into the aorta & \checkmark & \checkmark & & derived \tabularnewline
10 & LV myocardium            & Myo    & Left ventricular myocardium, including the septum                  & Contracts to eject the LV blood & \checkmark & \checkmark & & \checkmark \tabularnewline
11 & Ascending aorta          & AscAo  & Aortic trunk from the aortic valve                                 & Carries the LV output to the arch & & \checkmark & & \tabularnewline
12 & Descending aorta         & DescAo & Descending thoracic aorta                                          & Carries blood toward the lower body & & \checkmark & & \tabularnewline
13 & Coronary arteries        & Coronary & Left and right coronary trees as one label                         & Supply blood to the heart muscle & \checkmark & & & \tabularnewline
\midrule
\multicolumn{9}{@{}l}{\emph{Structures only \HD annotates (16)}} \tabularnewline
14 & RV wall                  & RV wall      & Right ventricular free wall                                  & \multirow{3}{=}{\raggedright Wall tissue in the electrophysiology and passive-mechanics simulations~\cite{solislemus2026}} & & & & \checkmark \tabularnewline
15 & LA wall                  & LA wall      & Atrial wall around the LA cavity                             &  & & & & \checkmark \tabularnewline
16 & RA wall                  & RA wall      & Atrial wall around the RA cavity                             &  & & & & \checkmark \tabularnewline
17 & Mitral valve plane       & Mitral pl.   & Plane between LA and LV                                      & \multirow{4}{=}{\raggedright Close the chambers at the valves; stiff in the mechanics, to limit their deformation~\cite{strocchi2020,solislemus2026}} & & & & \checkmark \tabularnewline
18 & Tricuspid valve plane    & Tricusp.\ pl. & Plane between RA and RV                                     &  & & & & \checkmark \tabularnewline
19 & Aortic valve plane       & Aortic pl.   & Plane between LV and aorta                                   &  & & & & \checkmark \tabularnewline
20 & Pulmonary valve plane    & Pulm.\ pl.   & Plane between RV and PA                                      &  & & & & \checkmark \tabularnewline
21 & LSPV orifice cap         & LSPV cap     & Plane closing the left superior pulmonary vein at the LA      & \multirow{7}{=}{\raggedright Close the atria where the veins and the appendage are cut off~\cite{strocchi2020}; both sources call them planes~\cite{strocchi2020,solislemus2026}} & & & & \checkmark \tabularnewline
22 & LIPV orifice cap         & LIPV cap     & Plane closing the left inferior pulmonary vein at the LA      &  & & & & \checkmark \tabularnewline
23 & RSPV orifice cap         & RSPV cap     & Plane closing the right superior pulmonary vein at the LA     &  & & & & \checkmark \tabularnewline
24 & RIPV orifice cap         & RIPV cap     & Plane closing the right inferior pulmonary vein at the LA     &  & & & & \checkmark \tabularnewline
25 & SVC orifice cap          & SVC cap      & Plane closing the SVC at the RA                               &  & & & & \checkmark \tabularnewline
26 & IVC orifice cap          & IVC cap      & Plane closing the IVC at the RA                               &  & & & & \checkmark \tabularnewline
27 & LAA orifice cap          & LAA cap      & Plane closing the LAA at the LA                               &  & & & & \checkmark \tabularnewline
28 & Aortic wall stump        & Ao stump     & Wall of the proximal aorta, truncated in the meshes          & \multirow{2}{=}{\raggedright Walls of the cropped aorta and PA, passive in the mechanics~\cite{strocchi2020,solislemus2026}} & & & & \checkmark \tabularnewline
29 & PA wall stump            & PA stump     & Wall of the proximal pulmonary artery, truncated in the meshes &  & & & & \checkmark \tabularnewline
\midrule
\multicolumn{5}{@{}l}{Annotated / completed by \ours (of 29)} & 9 / 20 & 8 / 21 & 4 / 25 & 19 / 10 \tabularnewline
\midrule
\multicolumn{9}{@{}l}{\emph{Auxiliary parents of the four-dataset model (trained and sampled; not counted among the 29 structures)}} \tabularnewline
-- & Heart & Heart & Coarse heart label                                                                 & Auxiliary label & derived & derived & native & \tabularnewline
-- & Aorta & Aorta & Aorta as each dataset labels it; the extent differs (\cref{supp:processing})          & Auxiliary label & native & derived & native & \tabularnewline
\bottomrule
\end{tabular}
\caption{\textbf{The 29 Structures.} \checkmark: annotated natively. Every structure is annotated by at least one
  dataset and none by all four. Short names are those of the figures. The cavities are blood pools; the 16 \HD
  structures are labeled regions of the meshes, and the LV and RV pools of \HD are filled from the mesh (derived). Derived parents are built from the parts as in
  \cref{supp:processing}. Role: for the imaging-derived structures, their physiological or clinical role; for the \HD
  structures, their role in the simulation meshes as described by the \HD pipeline~\cite{solislemus2026} and the earlier
  pipeline it is based on~\cite{strocchi2020}.}
\label{tab:supp:structures}
\end{table*}

%% file: tab/supp_ablation_sampling.tex
\begin{table}[!htb]
\centering
\scriptsize
\setlength{\tabcolsep}{1.8pt}
\begin{tabular}{@{}lccccc@{}}
\toprule
& Holdout & \multicolumn{2}{c}{Never annotated} & \multicolumn{2}{c}{Generation} \\
\cmidrule(lr){2-2}\cmidrule(lr){3-4}\cmidrule(lr){5-6}
Variant & IoU $\uparrow$ & Imaging $\uparrow$ & \HD $\uparrow$ & MMD$^2\downarrow$ & 1-NN$\downarrow$ \\
\midrule
\ours            & 64.2\pmsd{0.5} & \textbf{94.5}\pmsd{1.0} & 72.7\pmsd{0.4} & 0.173\pmsd{0.027} & 83.5\pmsd{0.4} \\
\midrule
joint share 0.25 & 64.4\pmsd{0.6} & 93.0\pmsd{2.8} & 71.9\pmsd{1.0} & 0.199\pmsd{0.010} & 86.4\pmsd{0.3} \\
w/o derived      & 63.3\pmsd{0.9} & 93.3\pmsd{1.4} & 71.9\pmsd{0.7} & \textbf{0.147}\pmsd{0.019} & \textbf{81.1}\pmsd{0.5} \\
\WHS $\times$2   & \textbf{64.7}\pmsd{0.6} & 94.4\pmsd{0.4} & 72.5\pmsd{1.3} & 0.185\pmsd{0.012} & 85.2\pmsd{0.5} \\
no repetition    & 64.1\pmsd{0.8} & 94.3\pmsd{1.0} & \textbf{73.1}\pmsd{0.9} & 0.204\pmsd{0.027} & 84.0\pmsd{0.6} \\
\bottomrule
\end{tabular}
\caption{\textbf{Joint Share, Derived Parents and Dataset Sampling} (validation, \%; three seeds; every variant isolates
  inactive slots). Columns as in Table~6 of the main paper{, without its last column}. Joint share 0.25: $\pi_{\text{joint}}=0.25$ instead of $0.5$; w/o derived: without
  derived parents, hence without coarse-to-fine tasks, so that joint tasks make up 0.50 instead of 0.40 of the rows; \WHS $\times$2: sampled twice; no repetition: \HD cases not
  repeated. Bold: best in each column.}
\label{tab:supp:sampling}
\end{table}

%% file: tab/supp_bare_full.tex
\begin{table}[!htbp]
\centering
\scriptsize
\setlength{\tabcolsep}{1.5pt}
\newcommand{\msd}[2]{\begin{tabular}[t]{@{}c@{}}#1\\[-2.5pt]{\tiny$\pm$#2}\end{tabular}}
\begin{tabular}{@{}l cc cccc c@{}}
\toprule
& \multicolumn{2}{c}{Fidelity} & & \multicolumn{3}{c}{Rule pass rate $\uparrow$} & Diversity \\
\cmidrule(lr){2-3}\cmidrule(lr){5-7}\cmidrule(lr){8-8}
Method & MMD$^2\downarrow$ & 1-NN$\downarrow$ & Overlap$\downarrow$ & Structure & Heart & \HD & $1-$IoU \\
\midrule
\mClassMean~\cite{iglesias2015} & 0.298 & 99.7 & 1.18 & 92.3 & 0.0 & 100.0 & 0.0 \\
\mEM~\cite{tipping1999,ilin2010} & \textbf{0.068} & \textbf{68.9} & 2.01 & 84.1 & 19.0 & 81.1 & 66.7 \\
\mCSDI~\cite{csdi2021} & \msd{0.266}{0.016} & \msd{91.5}{0.6} & \textbf{1.35} & \msd{\textbf{94.0}}{1.6} & \msd{38.7}{15.0} & \msd{\textbf{98.7}}{0.8} & \msd{52.0}{1.7} \\
\midrule
\mSingle        & \msd{0.632}{0.042} & \msd{99.3}{0.2} & 1.73 & \msd{71.8}{11.0} & \msd{0.0}{0.0} & \msd{31.2}{12.9} & \msd{12.6}{0.9} \\
\mJointOnly     & \msd{0.454}{0.355} & \msd{90.9}{5.6} & 1.63 & \msd{82.9}{5.2} & \msd{8.8}{8.0} & \msd{96.1}{3.0} & \msd{66.3}{10.0} \\
\mRegress & \msd{0.364}{0.023} & \msd{99.7}{0.0} & \msd{1.18}{0.08} & \msd{92.3}{0.0} & \msd{0.0}{0.0} & \msd{100.0}{0.0} & 0.0 \\
\ours           & \msd{0.180}{0.030} & \msd{83.6}{0.3} & 1.95 & \msd{92.5}{1.6} & \msd{\textbf{39.5}}{11.7} & \msd{98.3}{0.3} & \msd{60.8}{1.4} \\
\midrule
Reference       & -- & -- & 0.18--0.39 & --$^\ast$ & --$^\ast$ & -- & 70.9 \\
\bottomrule
\end{tabular}
\caption{{\textbf{Unconditional Generation: Full Comparison} (four datasets, all slots sampled jointly, \HD walls not
  scored; 200 samples per method and seed). Table~5 of the main paper with the variants of \ours
  (\cref{tab:supp:baselines}): above the line, published ideas; below, \ours and its variants.} Fidelity against the
  test cases; 1-NN at chance 59.5. Overlap: share (\%) of imaging-derived voxels claimed twice or more, on eight
  samples of seed 42 (\mRegress: three seeds) and nine validation references. Rule pass rate (\%) per imaging-derived
  structure, per whole heart and for the \HD structures. \mJointOnly, \mSingle: no isolation; deterministic methods:
  one heart, copied 200 times. Reference: the real labeled cases, scored with the same metrics (overlap on the nine
  validation references, diversity on the test cases). $^\ast$Undefined. Bold: best among samplers.}
\label{tab:supp:bare_full}
\end{table}

%% file: tab/supp_a4_full.tex
\begin{table}[!htbp]
\centering
\scriptsize
\setlength{\tabcolsep}{2.4pt}
{%
\begin{tabular}{@{}lccccc@{}}
\toprule
& \multicolumn{2}{c}{IoU $\uparrow$} & & & Diversity \\
\cmidrule(lr){2-3}\cmidrule(lr){6-6}
Method & Overall & Indirect & ASSD $\downarrow$ & 1-CC & $1-$IoU \\
\midrule
\mClassMean~\cite{iglesias2015} & 43.0 & 30.2 & 4.38 & 100.0 & 0.0 \\
\mEM~\cite{tipping1999,ilin2010} & 53.9 & 28.5 & 2.93 & 97.4 & 0.0 \\
\midrule
\mStageOne & 46.2\pmsd{0.5} & 4.5\pmsd{1.3} & 5.19$^\ddagger$ & 76.8 & 0.0 \\
\mSingle & 45.2\pmsd{0.6} & 12.9\pmsd{2.6} & 4.40 & 97.5 & 7.9\pmsd{0.5} \\
\mRegressSingle & 55.4\pmsd{0.2} & 38.3\pmsd{1.3} & 2.54 & 91.8 & 0.0 \\
\mRegress & \textbf{56.1}\pmsd{0.4} & \textbf{43.3}\pmsd{0.6} & \textbf{2.49} & 93.7 & 0.0 \\
\mBackground & 14.8\pmsd{1.2} & 0.0\pmsd{0.0} & --$^\S$ & 33.4 & 11.7\pmsd{1.7} \\
\ours & 54.3\pmsd{0.4} & 40.6\pmsd{0.6} & 2.64 & 93.1 & 18.1\pmsd{0.3} \\
\midrule
\multicolumn{6}{@{}l}{\emph{Fully observed oracle: \ours trained on all ten labels}} \\
\mFull & 55.3\pmsd{0.9} & 42.7\pmsd{1.3} & 2.57 & 94.5 & 19.8\pmsd{0.5} \\
\bottomrule
\end{tabular}}
\caption{{\textbf{Simulated Fragments: Full Comparison} (\IC, 100 test cases). Table~2 of the main paper with the
  variants of \ours (\cref{tab:supp:baselines}): above the line, published ideas; below, \ours and its variants; the
  oracle last. Overall merges SD, C3 and C6, and Indirect averages the three indirect targets per case
  (\cref{tab:supp:fragments}); IoU in \%, ASSD in mm; 1-CC: share of single-component outputs (\%), without the
  pulmonary veins, coronary arteries and aorta (\IC labels: 94.7). Learned rows: mean $\pm$ std over three seeds.
  $^\ddagger$On the 30 cases in which no seed leaves the appendage empty. $^\S$Every case has an empty prediction, and
  an empty output counts as not single-component. Bold: best non-oracle result in the columns
  with an arrow.}}
\label{tab:supp:controlled_full}
\end{table}

%% file: tab/supp_a4_generation.tex
\begin{table}[!htbp]
\centering
\scriptsize
\setlength{\tabcolsep}{0.6pt}
\newcommand{\msd}[2]{\begin{tabular}[t]{@{}c@{}}#1\\[-2.5pt]{\tiny$\pm$#2}\end{tabular}}
\begin{tabular}{@{}l cc c cc c@{}}
\toprule
& \multicolumn{2}{c}{Fidelity} & & \multicolumn{2}{c}{Rule pass rate $\uparrow$} & Diversity \\
\cmidrule(lr){2-3}\cmidrule(lr){5-6}\cmidrule(lr){7-7}
Method & MMD$^2\downarrow$ & 1-NN$\downarrow$ & Overlap$\downarrow$ & Structure & Heart & $1-$IoU \\
\midrule
\mEM{~\cite{tipping1999,ilin2010}} & 0.052 & \textbf{64.8} & 2.06 & 93.8 & \textbf{60.5} & 60.6 \\
\midrule
\mSingle        & \msd{1.190}{0.215} & \msd{99.7}{0.3} & \msd{11.58}{5.88} & \msd{35.4}{13.0} & \msd{0.0}{0.0} & \msd{11.5}{0.8} \\
\mRegressSingle & \msd{0.245}{0.045} & \msd{99.7}{0.1} & \msd{0.57}{0.14} & \msd{92.6}{6.4} & 33.3$^\S$ & 0.0 \\
\ours           & \msd{\textbf{0.030}}{0.006} & \msd{67.9}{1.6} & \msd{\textbf{0.94}}{0.03} & \msd{\textbf{95.2}}{0.1} & \msd{57.5}{0.5} & \msd{60.2}{0.6} \\
\mFull\ {(oracle)}          & \msd{0.006}{0.001} & \msd{60.1}{0.9} & \msd{0.87}{0.05} & \msd{95.2}{0.3} & \msd{57.5}{2.6} & \msd{65.0}{0.5} \\
\midrule
Reference       & -- & -- & 0.58 & 95.8 & 62.0 & 66.8 \\
\bottomrule
\end{tabular}
\caption{\textbf{{Simulated Fragments: Generation}} (ten labels; 200 samples per method and seed). Fidelity against the
  100 test cases; 1-NN at chance 55.4. Overlap: share (\%) of imaging-derived voxels claimed twice or more. Rule pass
  rate (\%) per structure and per whole heart. \mFull: oracle; \mSingle: no isolation; \mRegressSingle: one heart,
  copied 200 times; \mStageOne cannot generate. {Reference: the 100 real test cases, scored with the same metrics.} $^\S$Passes in one of three seeds. Mean $\pm$ std over three seeds
  where given. Bold: best among the methods that sample, excluding the oracle.}
\label{tab:supp:A4gen}
\end{table}

%% file: tab/supp_a3_natmiss.tex
\begin{table*}[!htbp]
\centering
\scriptsize
\setlength{\tabcolsep}{6pt}
\newcommand{\hd}[1]{\begin{tabular}[b]{@{}c@{}}#1\end{tabular}}
\begin{tabular}{@{}lccc@{\hspace{5pt}}ccc@{}}
\toprule
Structure & \hd{Class\\mean{~\cite{iglesias2015}}} & \hd{\mEM\\{\cite{tipping1999,ilin2010}}} & \hd{CSDI\\masking{~\cite{csdi2021}}} & \hd{{GH}\\{(single-target)}} & \hd{{GH}\\{(regression)}} & \ours \\
\midrule
\multicolumn{7}{@{}l}{\emph{\IC}} \\
SVC & 78.0 & 78.0 & 99.2 & 99.3 & 97.3 & 98.6 \\
IVC & 100.0 & 100.0 & 100.0 & 100.0 & 100.0 & 100.0 \\
AscAo & 79.0 & 69.0 & 88.9 & 94.5 & 96.3 & 93.4 \\
DescAo & 100.0 & 100.0 & 100.0 & 100.0 & 100.0 & 100.0 \\
\midrule
\multicolumn{7}{@{}l}{\emph{\WHS}} \\
SVC & 92.9 & 92.9 & 95.7 & 96.2 & 97.6 & 97.1 \\
IVC & 100.0 & 100.0 & 100.0 & 100.0 & 100.0 & 100.0 \\
PV & 100.0 & 100.0 & 100.0 & 100.0 & 100.0 & 100.0 \\
LAA & 92.9 & 92.9 & 95.7 & 100.0 & 100.0 & 100.0 \\
Coronary & 64.3 & 78.6 & 97.1 & 89.5 & 100.0 & 97.1 \\
\midrule
\multicolumn{7}{@{}l}{\emph{\TS}} \\
RA & 71.4 & 71.4 & 83.7 & 79.8 & 75.8 & 81.6 \\
RV & 100.0 & 100.0 & 96.7 & 83.4 & 83.7 & 97.9 \\
PA & 100.0 & 31.0 & 68.8 & 69.0 & 72.6 & 76.4 \\
LA & 70.2 & 63.1 & 83.6 & 75.0 & 73.8 & 82.4 \\
LV & 100.0 & 100.0 & 97.3 & 97.4 & 88.9 & 90.4 \\
Myo & 100.0 & 100.0 & 100.0 & 100.0 & 100.0 & 100.0 \\
AscAo & 100.0 & 76.2 & 97.0 & 75.1 & 73.4 & 89.0 \\
DescAo & 100.0 & 100.0 & 100.0 & 97.9 & 99.2 & 100.0 \\
Coronary & 100.0 & 76.2 & 99.7 & 76.3 & 79.4 & 98.0 \\
\midrule
\multicolumn{7}{@{}l}{\emph{\HD}} \\
SVC & 100.0 & 100.0 & 100.0 & 0.0 & 100.0 & 97.3 \\
IVC & 100.0 & 100.0 & 100.0 & 82.7 & 100.0 & 100.0 \\
RA & 100.0 & 100.0 & 100.0 & 0.0 & 100.0 & 97.3 \\
PA & 80.0 & 40.0 & 9.3 & 60.0 & 46.7 & 16.0 \\
PV & 100.0 & 100.0 & 100.0 & 45.3 & 100.0 & 100.0 \\
LA & 100.0 & 100.0 & 100.0 & 50.7 & 100.0 & 100.0 \\
LAA & 100.0 & 100.0 & 100.0 & 100.0 & 100.0 & 100.0 \\
AscAo & 100.0 & 40.0 & 76.0 & 29.3 & 60.0 & 56.0 \\
DescAo & 100.0 & 100.0 & 100.0 & 74.7 & 100.0 & 100.0 \\
Coronary & 100.0 & 60.0 & 100.0 & 32.0 & 93.3 & 97.3 \\
\bottomrule
\end{tabular}
\caption{\textbf{Never-Annotated Structures} (test; rule pass rate in \%). Each row is a structure that the dataset never annotated; {the per-dataset columns of \cref{tab:supp:inthewild_full_test_20261116} average these rows. \Cref{supp:A3} also reports the unweighted mean across the four datasets for the methods of Table~3 of the main paper.} Learned rows: three seeds, five samples per request (\mRegress: one); \mEM: $T{=}0$; \mClassMean: voxel templates. \IC 100, \WHS 14, \TS 84 and \HD 5 cases.}
\label{tab:supp:A3nat}
\end{table*}

%% file: tab/supp_a3_reference.tex
\begin{table*}[!htbp]
\centering
\scriptsize
\setlength{\tabcolsep}{6pt}
\newcommand{\hd}[1]{\begin{tabular}[b]{@{}c@{}}#1\end{tabular}}
\begin{tabular}{@{}lccc@{\hspace{5pt}}ccc@{}}
\toprule
Structure & \hd{Class\\mean{~\cite{iglesias2015}}} & \hd{\mEM\\{\cite{tipping1999,ilin2010}}} & \hd{CSDI\\masking{~\cite{csdi2021}}} & \hd{{GH}\\{(single-target)}} & \hd{{GH}\\{(regression)}} & \ours \\
\midrule
\multicolumn{7}{@{}l}{\emph{\IC holdout, chambers (100 cases)}} \\
RA & 59.4 & 64.1 & 66.9 & 57.2 & 69.4 & 69.7 \\
RV & 65.0 & 64.5 & 69.1 & 52.5 & 67.5 & 71.4 \\
PA & 29.2 & 38.6 & 38.2 & 26.6 & 48.4 & 44.7 \\
LA & 55.6 & 62.1 & 69.0 & 66.0 & 72.3 & 71.0 \\
LV & 70.0 & 70.2 & 73.7 & 68.7 & 73.6 & 75.9 \\
Myo & 45.6 & 45.5 & 48.0 & 39.6 & 49.8 & 52.2 \\
Mean & 54.1 & 57.5 & 60.8 & 51.7 & 63.5 & 64.2 \\
\midrule
\multicolumn{7}{@{}l}{\emph{\IC holdout, PV and LAA (100 cases)}} \\
PV & 17.7 & 12.2 & 24.0 & 24.8 & 28.7 & 26.1 \\
LAA & 18.8 & 18.7 & 24.1 & 24.1 & 30.3 & 24.1 \\
Mean & 18.3 & 15.4 & 24.0 & 24.4 & 29.5 & 25.1 \\
\midrule
\multicolumn{7}{@{}l}{\emph{\TS silver chambers (82 cases)}} \\
RA & 54.6 & 57.4 & 58.2 & 60.4 & 63.0 & 60.8 \\
RV & 57.2 & 59.6 & 57.1 & 63.5 & 57.5 & 58.6 \\
PA & 28.4 & 35.8 & 43.9 & 48.6 & 54.5 & 50.7 \\
LA & 55.5 & 62.3 & 66.6 & 68.8 & 70.5 & 69.1 \\
LV & 58.2 & 59.9 & 64.1 & 66.3 & 66.0 & 66.0 \\
Myo & 37.0 & 38.7 & 42.5 & 47.0 & 45.4 & 45.5 \\
Mean & 48.5 & 52.3 & 55.4 & 59.1 & 59.5 & 58.5 \\
\bottomrule
\end{tabular}
\caption{\textbf{Completion with a Reference per Structure} (test; IoU in \%). {Rows labeled Mean are the entries of \cref{tab:supp:inthewild_full_test_20261116}; some of the methods also appear in Table~3 of the main paper.} Learned rows: three seeds; \mEM: $T{=}30$ for the chambers and the silver labels, $T{=}0$ for the pulmonary veins and appendage, {as in \cref{tab:supp:inthewild_full_test_20261116}.} \TS silver: per structure over the cases whose silver label passed quality control (57--72 cases). The tokenizer reconstructs the three references at 96.2, 80.0 and 96.0 IoU.}
\label{tab:supp:A3ref}
\end{table*}

%% file: tab/supp_ts_slab.tex
\begin{table*}[!t]
\centering
\scriptsize
\setlength{\tabcolsep}{3pt}
\begin{tabular}{@{}lccccccccc@{}}
\toprule
& \multicolumn{3}{c}{Per structure} & \multicolumn{3}{c}{Whole heart} & \multicolumn{3}{c}{\HD caps} \\
\cmidrule(lr){2-4}\cmidrule(lr){5-7}\cmidrule(lr){8-10}
Method & 84 & 63 & 21 & 84 & 63 & 21 & 84 & 63 & 21 \\
\midrule
\mClassMean{~\cite{iglesias2015}}  & 93.5 & 95.6 & 87.3 & 56.0 & 73.0 & 4.8 & 43.0 & 45.6 & 35.4 \\
\mTransplant{~\cite{iglesias2015}} & -- & -- & -- & -- & -- & -- & 49.1 & 62.4 & 9.5 \\
\mEM{~\cite{tipping1999,ilin2010}}         & 79.8 & 81.7 & 74.1 & 15.5 & 20.6 & 0.0 & 63.6--71.6 & 78.9--84.8 & 17.7--37.4 \\
\mCSDI{~\cite{csdi2021}}       & 91.9 & 96.7 & 77.2 & 59.3 & 78.5 & 1.6 & -- & -- & -- \\
\midrule
\mSingle     & 83.8 & 95.6 & 48.2 & 58.4 & 77.9 & 0.0 & -- & -- & -- \\
\mRegress    & 83.0 & 96.6 & 42.2 & 62.7 & 83.6 & 0.0 & 69.3 & 87.9 & 13.4 \\
\ours        & 90.6 & 95.1 & 77.2 & 55.2 & 73.1 & 1.6 & 79.1 & 87.9 & 52.8 \\
\bottomrule
\end{tabular}
\caption{\textbf{\TS Scans Covering a Slab of the Heart} (test; rule pass rate in \%). All 84 \TS test cases, the 63
  whose labels span at least 90\,mm along every axis and the 21 slab scans. Per structure and whole heart: the
  {never-annotated structures from \cref{tab:supp:inthewild_full_test_20261116}; \HD caps: the seven orifice caps from \cref{tab:supp:hd50_full_test_20261116}.}
  Learned rows: three seeds; \mEM: $T{=}0$ per structure, $T{=}3$ per heart, range over $T$ for the caps.}
\label{tab:supp:tsslab}
\end{table*}

%% file: tab/supp_wholeheart_dataset.tex
\begin{table}[!htb]
\centering
\scriptsize
\setlength{\tabcolsep}{1.8pt}
\begin{tabular}{@{}lccccc@{}}
\toprule
Method & \IC & \WHS & \TS & \HD & All \\
\midrule
\mClassMean{~\cite{iglesias2015}} & 65.0 & 57.1 & 56.0 & \textbf{80.0} & 61.1 \\
\mEM{~\cite{tipping1999,ilin2010}}        & 79.0 & 71.4 & 15.5 & 0.0 & 50.2 \\
\mCSDI{~\cite{csdi2021}}       & 88.1\pmsd{4.7} & 90.5\pmsd{4.6} & 59.3\pmsd{3.9} & 9.3\pmsd{10.1} & 74.4\pmsd{3.8} \\
\midrule
\mSingle    & \textbf{94.3}\pmsd{1.9} & 85.7\pmsd{6.2} & 58.4\pmsd{1.8} & 0.0\pmsd{0.0} & 76.5\pmsd{1.0} \\
\mRegress   & 94.0\pmsd{1.7} & \textbf{97.6}\pmsd{4.1} & \textbf{62.7}\pmsd{2.5} & 26.7\pmsd{23.1} & \textbf{79.6}\pmsd{1.4} \\
\ours       & 92.2\pmsd{1.6} & 95.2\pmsd{1.6} & 55.2\pmsd{7.7} & 12.0\pmsd{4.0} & 75.1\pmsd{3.9} \\
\bottomrule
\end{tabular}
\caption{\textbf{Whole Hearts per Dataset} (test; rule pass rate in \%): the share of completed cases in which every
  requested imaging-derived structure passes (\IC 100, \WHS 14, \TS 84 and \HD 5 cases; 4, 5, 9 and 10 structures per
  heart). {All: the whole-heart column of \cref{tab:supp:inthewild_full_test_20261116}; some of the methods also appear in Table~3 of the main paper.} Learned rows: three seeds, five samples per case (\mRegress: one);
  \mEM: $T{=}3$. Bold: best per column.}
\label{tab:supp:wholeheart}
\end{table}

%% file: tab/supp_hd50_occlusion.tex
\begin{table*}[!tp]
\centering\scriptsize
\setlength{\tabcolsep}{3pt}
\begin{tabular}{@{}l cc cc cc cc cc@{}}
\toprule
& \multicolumn{2}{c}{Walls (3)} & \multicolumn{2}{c}{Valve planes (4)} & \multicolumn{2}{c}{Caps (7)} & \multicolumn{2}{c}{Stumps (2)} & \multicolumn{2}{c}{All 16} \\
\cmidrule(lr){2-3}\cmidrule(lr){4-5}\cmidrule(lr){6-7}\cmidrule(lr){8-9}\cmidrule(lr){10-11}
Method & own & others & own & others & own & others & own & others & own & others \\
\midrule
\multicolumn{11}{@{}l}{\emph{IoU (\%) $\uparrow$}} \\
\mClassMean{~\cite{iglesias2015}} & 16.1 & 16.1 & 15.8 & 15.8 & 7.4 & 7.4 & 5.5 & 5.5 & 10.9 & 10.9 \\
\mTransplant{~\cite{iglesias2015}} & 19.0 & 11.2 & 40.0 & 6.9 & 8.3 & 2.8 & 12.2 & 3.1 & 18.7 & 5.5 \\
\mEM{~\cite{tipping1999,ilin2010}} ($T{=}3$) & 15.8 & 14.0 & 19.4 & 12.4 & 7.3 & 6.9 & 8.6 & 5.0 & 12.1 & 9.4 \\
\midrule
\mRegress & 21.0 & 17.3 & 27.6 & 11.7 & 10.0 & 8.2 & 8.3 & 5.4 & 16.2 & 10.4 \\
\ours & 19.0 & 15.0 & 25.7 & 13.6 & 7.4 & 7.6 & 7.4 & 5.3 & 14.2 & 10.2 \\
\addlinespace[1pt]
Tokenizer reconstruction$^\ast$ & 78.3 & 12.3 & 93.2 & 5.8 & 89.7 & 4.5 & 79.0 & 2.9 & 87.1 & 6.1 \\
\midrule
\multicolumn{11}{@{}l}{\emph{ASSD (mm) $\downarrow$}} \\
\mClassMean{~\cite{iglesias2015}} & 3.55 & 3.55 & 5.00 & 5.00 & 6.60 & 6.60 & 4.41 & 4.41 & 5.35 & 5.35 \\
\mTransplant{~\cite{iglesias2015}} & 3.49 & 5.03 & 1.73 & 7.26 & 7.55 & 10.99 & 2.81 & 6.96 & 4.74 & 8.44 \\
\mEM{~\cite{tipping1999,ilin2010}} ($T{=}3$) & 3.25 & 3.91 & 3.93 & 5.68 & 6.36 & 7.07 & 3.97 & 5.19 & 4.87 & 5.89 \\
\midrule
\mRegress & 2.41 & 3.52 & 2.92 & 5.79 & 4.86 & 6.35 & 3.61 & 5.85 & 3.76 & 5.61 \\
\ours & 2.91 & 3.70 & 3.68 & 5.48 & 6.73 & 7.07 & 4.14 & 5.88 & 4.93 & 5.89 \\
\addlinespace[1pt]
Tokenizer reconstruction$^\ast$ & 0.34 & 4.59 & 0.16 & 7.93 & 0.16 & 8.48 & 0.25 & 7.92 & 0.21 & 7.54 \\
\bottomrule
\end{tabular}
\caption{\textbf{Mesh-Only Structures Completed on \HD Test Cases} (five cases; three seeds for \ours and \mRegress,
  seed std at most 1.2 IoU points and 0.8\,mm; five samples per case for \ours). The 16 structures are withheld and
  completed from the right ventricle, left ventricle and myocardium. Own: against the labels of the same case; others:
  the same output placed in the frame of each of the other four test cases, against their labels. \mClassMean is the
  same in every frame, so its own and others values are equal by construction. \mEM uses one setting. \mGeom is not
  run: two of its three walls need the atria, which are not given. $^\ast$Decodes the withheld structures' own
  latents: a reference, not a method. Values are computed per pair of masks and averaged over samples, cases, the
  structures of a group and seeds; no prediction is empty.}
\label{tab:supp:occl}
\end{table*}

%% file: tab/supp_exclusive.tex
\begin{table}[!htb]
\centering
\scriptsize
\setlength{\tabcolsep}{2.4pt}
\begin{tabular}{@{}lcccccc@{}}
\toprule
& \multicolumn{2}{c}{Imaging-derived} & \multicolumn{4}{c}{\HD structures} \\
\cmidrule(lr){2-3}\cmidrule(lr){4-7}
Labels & structure & heart & non-wall & RV wall & LA wall & RA wall \\
\midrule
Raw, overlapping          & 94.5 & 77.1 & 89.5 & 0.2 & 0.0 & 0.0 \\
Exclusive, chambers first & 94.5 & 77.0 & 58.5 & 27.2 & 0.5 & 0.0 \\
Exclusive, planes first   & 89.8 & 60.5 & 89.2 & 26.9 & 0.5 & 0.0 \\
\bottomrule
\end{tabular}
\caption{\textbf{Exclusive Labels} (198 validation cases of \IC, \WHS and \TS; rule pass rate in \%; three seeds,
  five samples per case). In this post-hoc diagnostic, overlapping labels are made exclusive using either priority scheme;
  auxiliary parents are unchanged. Imaging: imaging-derived structures, per structure and per whole heart;
  non-wall: the other 13 \HD structures. See the text for priority orders, denominators and averaging.}
\label{tab:supp:exclusive}
\end{table}

%% file: fig/supp_userstudy_interface.tex
\begin{figure*}[t]
  \centering
  \includegraphics[width=\textwidth]{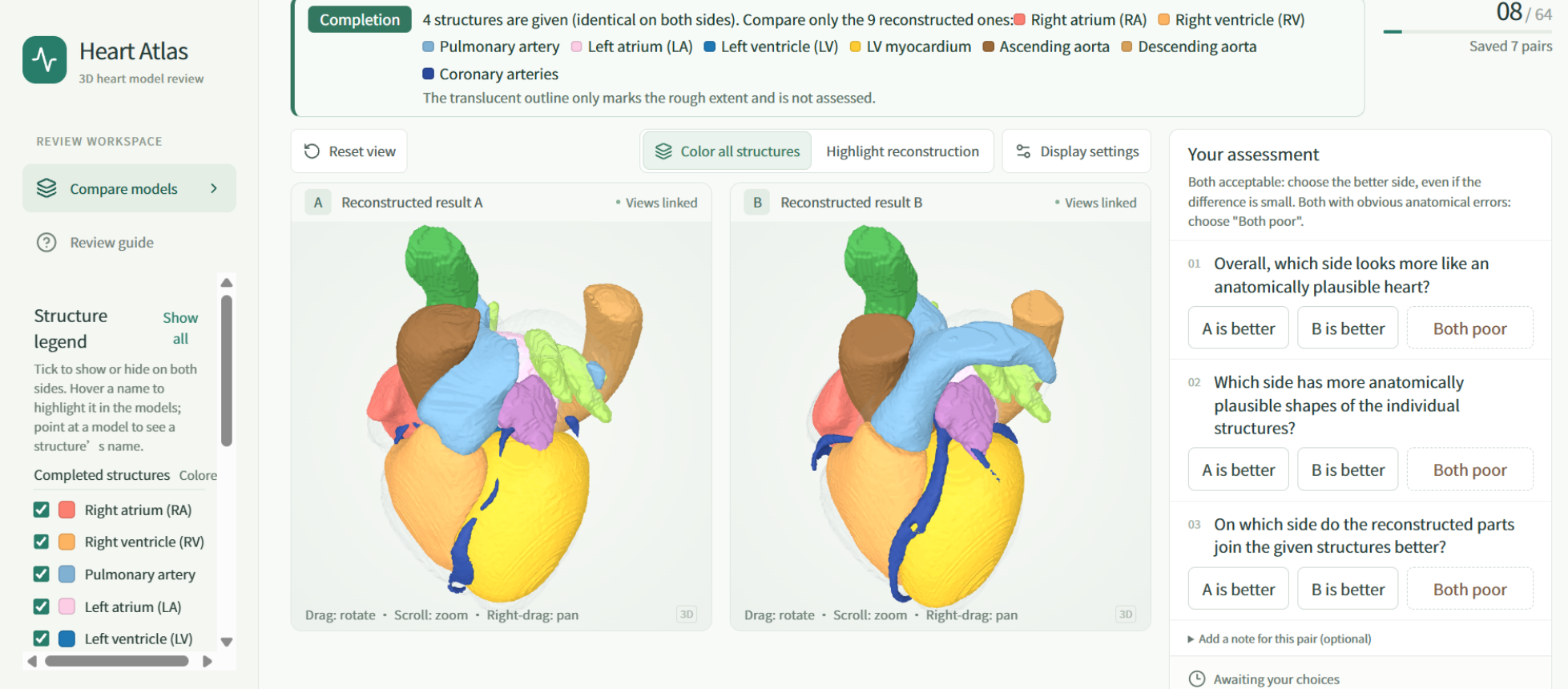}
  \caption{\textbf{User Study Interface}, shown for a completion pair.
  The two results are anonymized as A and B and shown side by side with a synchronized camera and shared display
  controls. The observed structures are identical on both sides, so the surgeon compares only the completed
  structures. The three questions are Overall (which heart is more anatomically plausible), Structures (which result
  has the better shapes of the individual structures) and Junction (in which result the completed structures join the
  observed structures better). For each question, the surgeon answers A, B or ``both poor.''
  Generation pairs use only Overall and Structures. In the interface, ``reconstructed'' means completed.}
  \label{fig:supp:userstudy_interface}
\end{figure*}

%% file: tab/supp_userstudy.tex
\begin{table}[t]
\centering
\scriptsize
\setlength{\tabcolsep}{0.9pt}
\begin{tabular}{@{}llcccccc@{}}
\toprule
 & & \multicolumn{3}{c}{Answers} & & & \\
\cmidrule(lr){3-5}
Comparison & Question & Ours & {Other} & Both poor & Pref. & 95\% CI & $p$ \\
\midrule
Completion    & Overall    & 14 &  0 &  6 & 100 & [78, 100] & $<$0.001 \\
vs.\ \mEM{~\cite{tipping1999,ilin2010}} & Structures &  7 &  1 & 12 &  88 & [53, 98]  & 0.07 \\
(C2)          & Junction   & 13 &  1 &  6 &  93 & [69, 99]  & 0.002 \\
\midrule
Generation    & Overall    & 13 &  3 &  4 &  81 & [57, 93]  & 0.021 \\
vs.\ \mEM{~\cite{tipping1999,ilin2010}} (G) & Structures &  9 &  1 & 10 &  90 & [60, 98]  & 0.021 \\
\midrule
Completion    & Overall    & 13 &  4 &  3 &  76 & [53, 90]  & 0.049 \\
vs.\ \mRegress & Structures &  8 &  5 &  7 &  62 & [36, 82]  & 0.58 \\
(C1)          & Junction   &  7 &  9 &  4 &  44 & [23, 67]  & 0.80 \\
\bottomrule
\end{tabular}
\caption{\textbf{User Study} (one cardiac surgeon; 20 pairs per comparison, repeats excluded).
  Answers: number of pairs in which the surgeon preferred \ours (Ours), preferred {the other method (Other)} or answered
  ``both poor.'' An answer is decisive if it prefers one of the two results. Pref.: share (\%) of the decisive answers
  that prefer \ours, with a Wilson 95\% interval; $p$: two-sided exact sign test on the decisive answers. Overall:
  which heart is more anatomically plausible; Structures: which result has the better shapes of the individual
  structures; Junction: in which result the completed structures join the observed structures better (completion
  only).}
\label{tab:supp:userstudy}
\end{table}

%% file: fig/suppE_paired.tex
\begin{figure*}[p]
  \centering
  \includegraphics[width=\textwidth,height=.82\textheight,keepaspectratio]{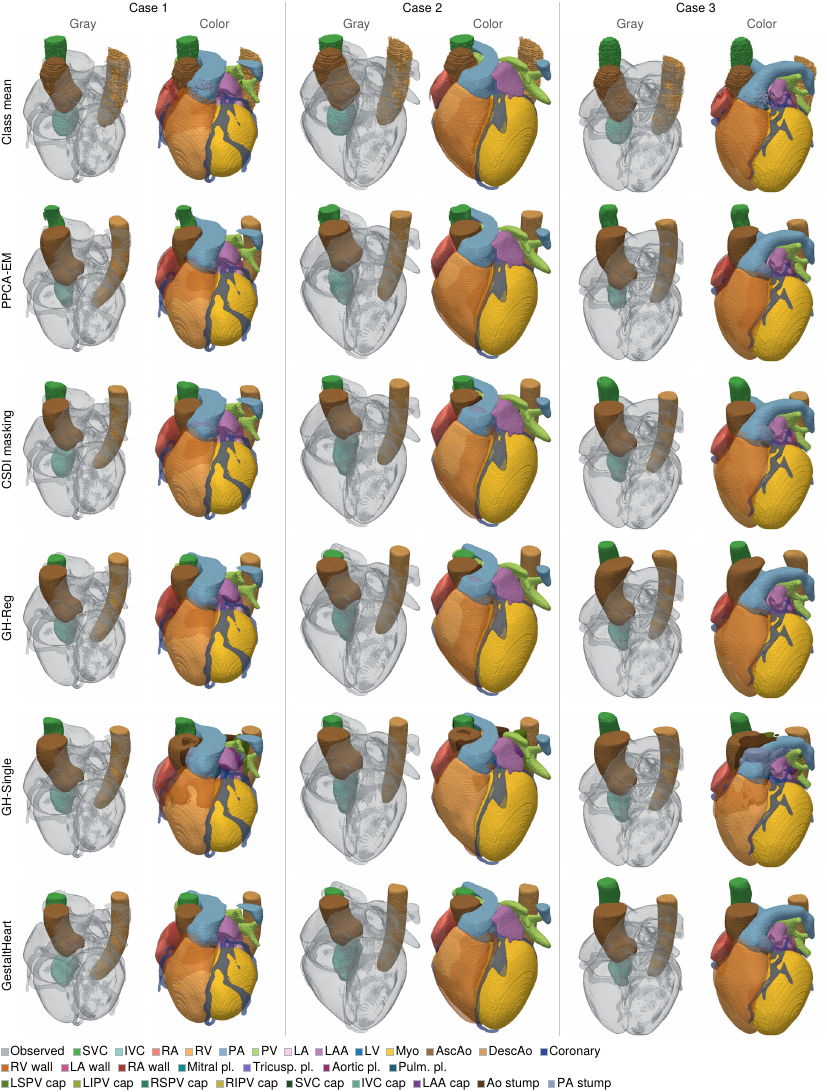}
  \caption{\textbf{Completion on \IC.} Case~1 is the dataset's validation median by tokenizer reconstruction IoU;
    Cases~2 and~3 are fixed random draws. One row per method; each case has two views of the same completion.
    \emph{Gray}: the observed structures in gray with the added imaging-derived structures in color.
    \emph{Color}: every observed and added structure in its legend color. Observed structures are drawn as the
    tokenizer reconstructs them. Each case has one camera for all methods and both views and is shown at its own
    scale. Coronary arteries and \HD walls are translucent. \mEM uses $T=3$. \mCSDI: our backbone trained with the
    random masks of CSDI.}
  \label{fig:supp:completion}
\end{figure*}
\begin{figure*}[p]
  \centering
  \includegraphics[width=\textwidth,height=.82\textheight,keepaspectratio]{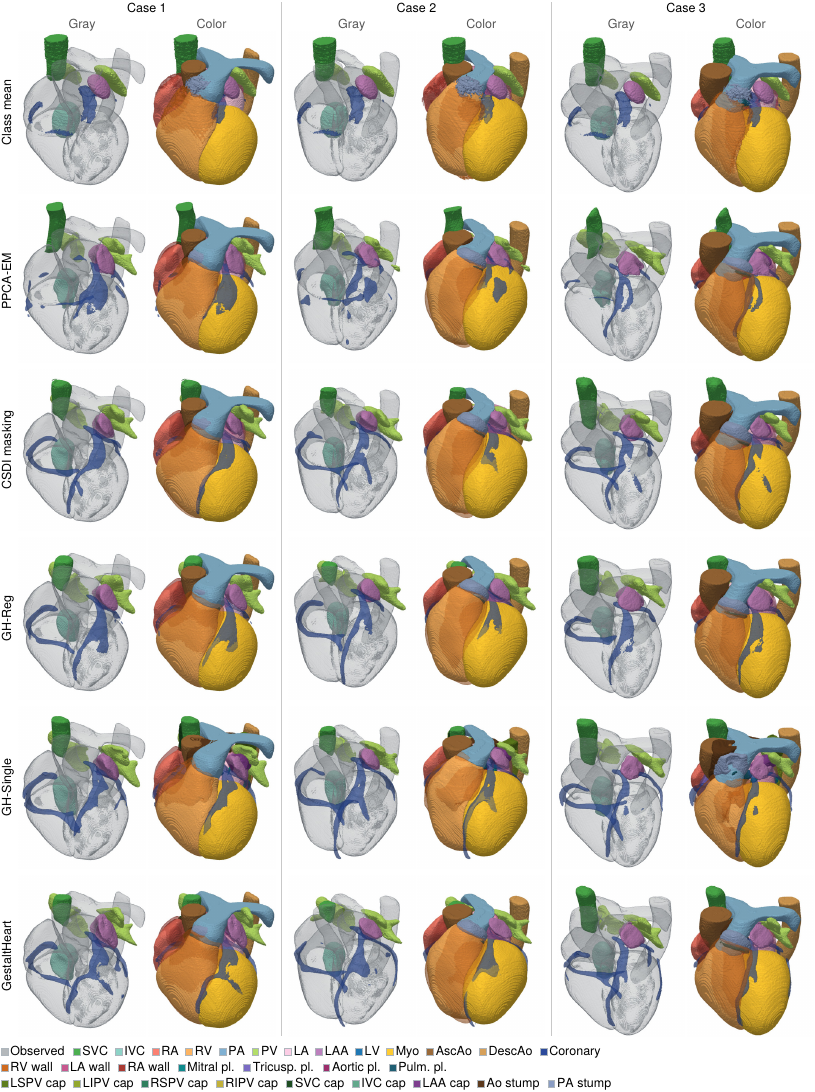}
  \caption{\textbf{Completion on \WHS.} As \cref{fig:supp:completion}.}
  \label{fig:supp:completion:whs3d}
\end{figure*}
\begin{figure*}[p]
  \centering
  \includegraphics[width=\textwidth,height=.82\textheight,keepaspectratio]{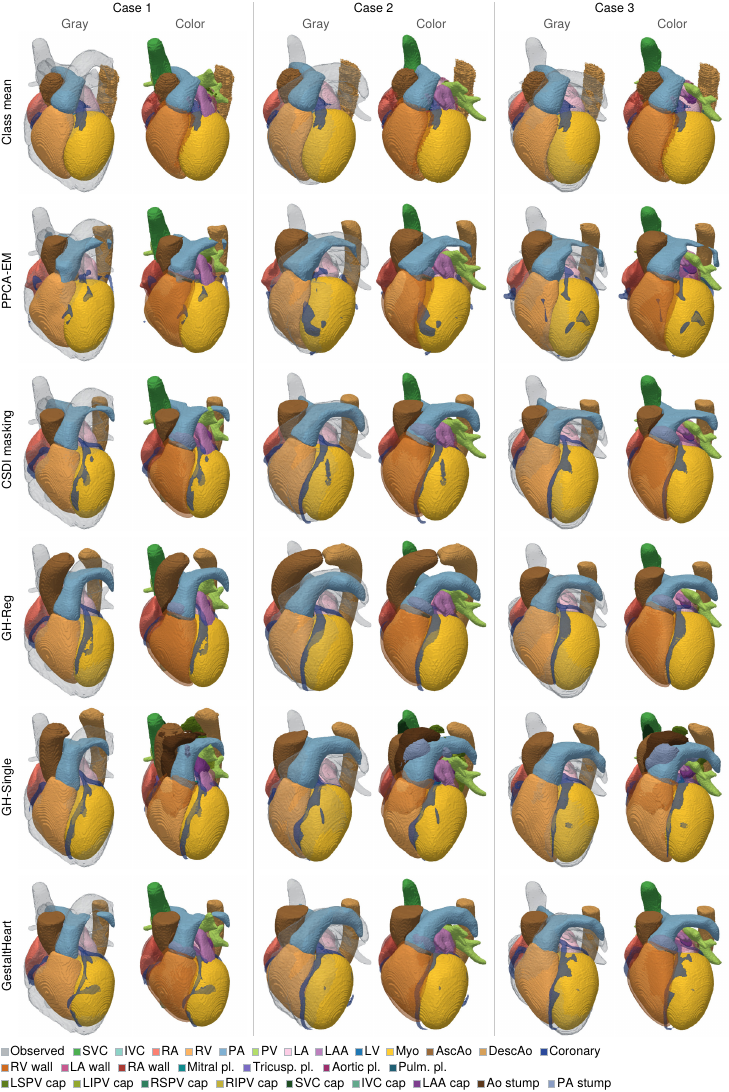}
  \caption{\textbf{Completion on \TS.} As \cref{fig:supp:completion}. The coarse heart label of \TS is drawn in gray
    in the \emph{Gray} view.}
  \label{fig:supp:completion:totalseg}
\end{figure*}
\begin{figure*}[p]
  \centering
  \includegraphics[width=\textwidth,height=.82\textheight,keepaspectratio]{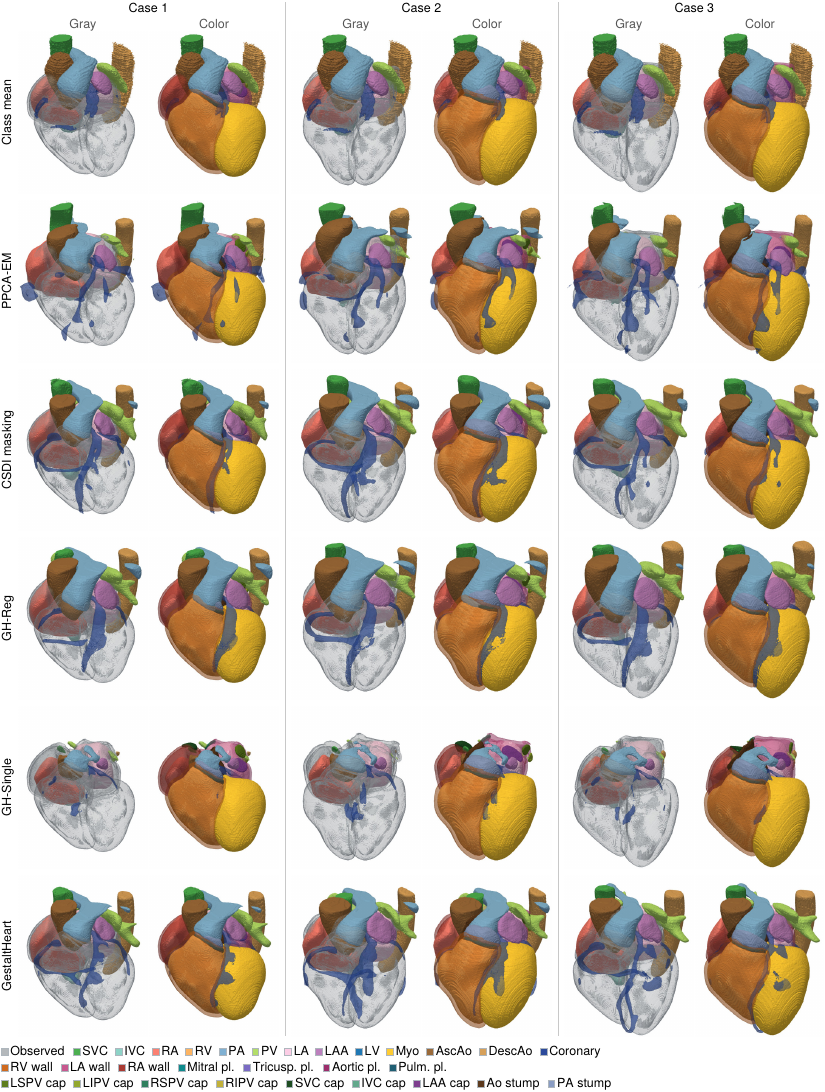}
  \caption{\textbf{Completion on \HD.} As \cref{fig:supp:completion}; here the observed structures include the 16
    \HD structures.}
  \label{fig:supp:completion:zenodo_hd}
\end{figure*}
\begin{figure*}[p]
  \centering
  \includegraphics[width=\textwidth,height=.82\textheight,keepaspectratio]{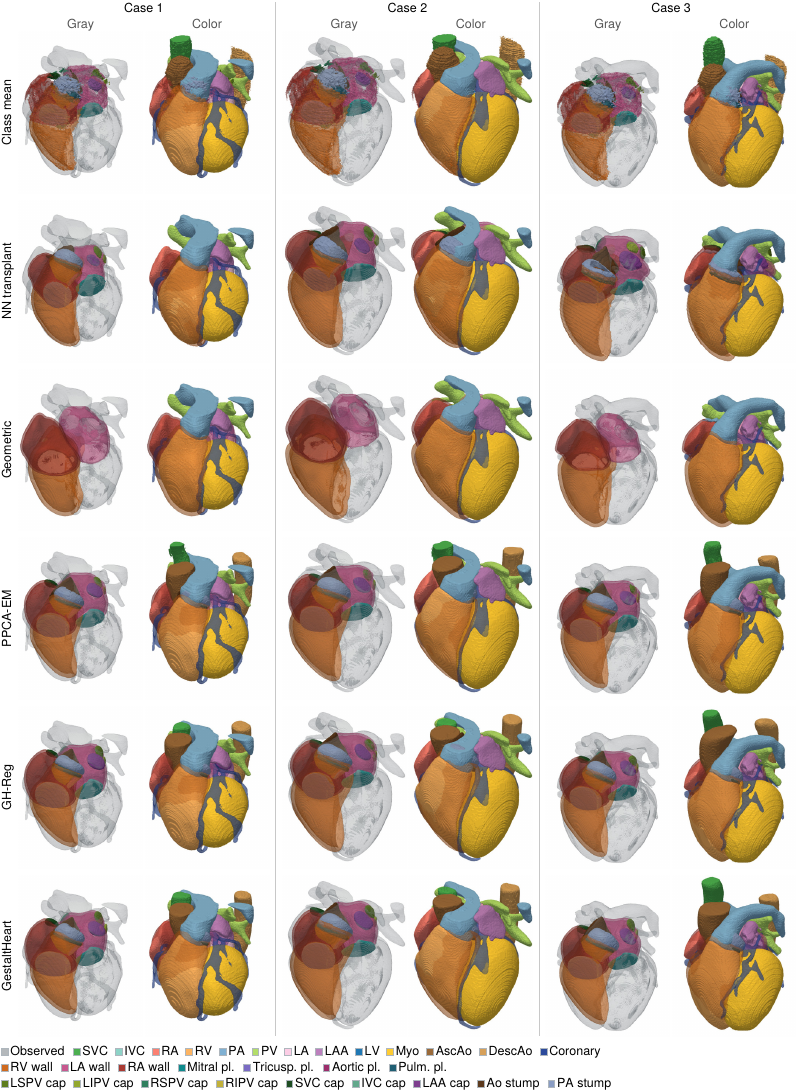}
  \caption{\textbf{{Label Transfer from \HD to \IC.}} The cases of \cref{fig:supp:completion}. One row per
    method; each case has two views of the same masks. \emph{Gray}: observed structures in gray and generated \HD
    structures in color. \emph{Color}: all available structures in their legend colors, including the
    imaging-derived completions (\mTransplant and \mGeom have none). \mGeom is shown with its walls only. Each case has
    one camera for all methods and both views and is shown at its own scale. Walls and coronary arteries are
    translucent. \mEM uses $T=3$.}
  \label{fig:supp:hd50}
\end{figure*}
\begin{figure*}[p]
  \centering
  \includegraphics[width=\textwidth,height=.82\textheight,keepaspectratio]{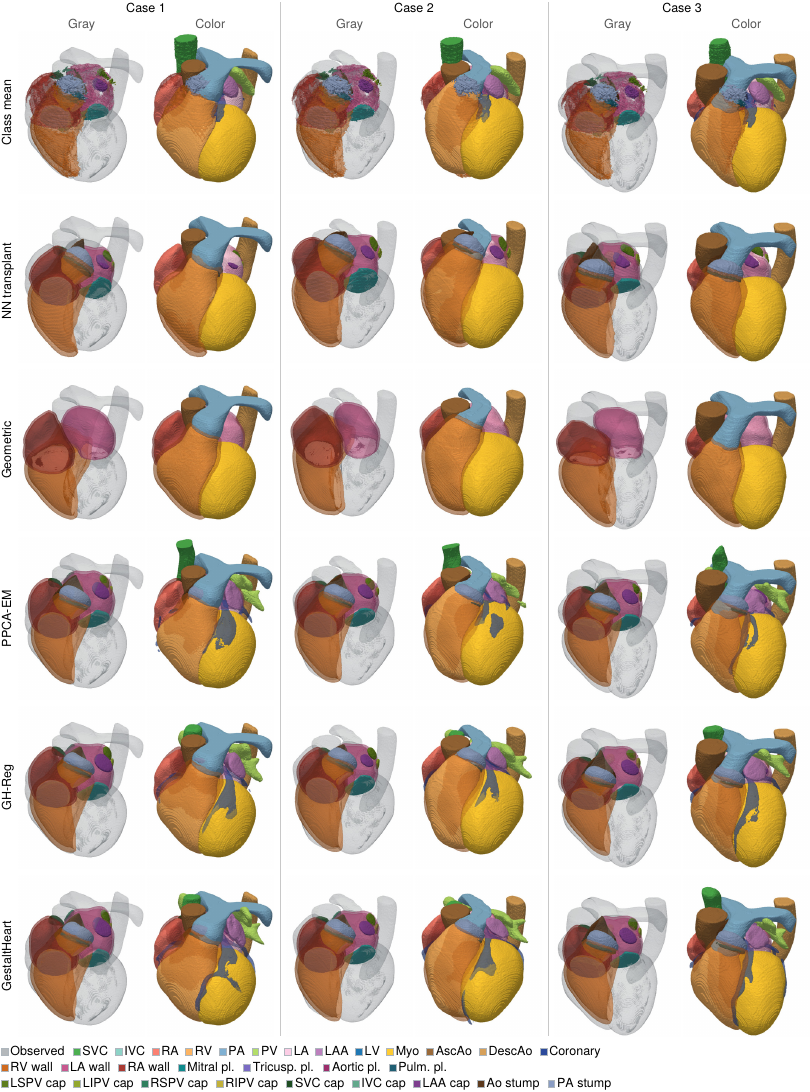}
  \caption{\textbf{{Label Transfer from \HD to \WHS.}} The cases of \cref{fig:supp:completion:whs3d}; as
    \cref{fig:supp:hd50}.}
  \label{fig:supp:hd50:whs3d}
\end{figure*}
\begin{figure*}[p]
  \centering
  \includegraphics[width=\textwidth,height=.82\textheight,keepaspectratio]{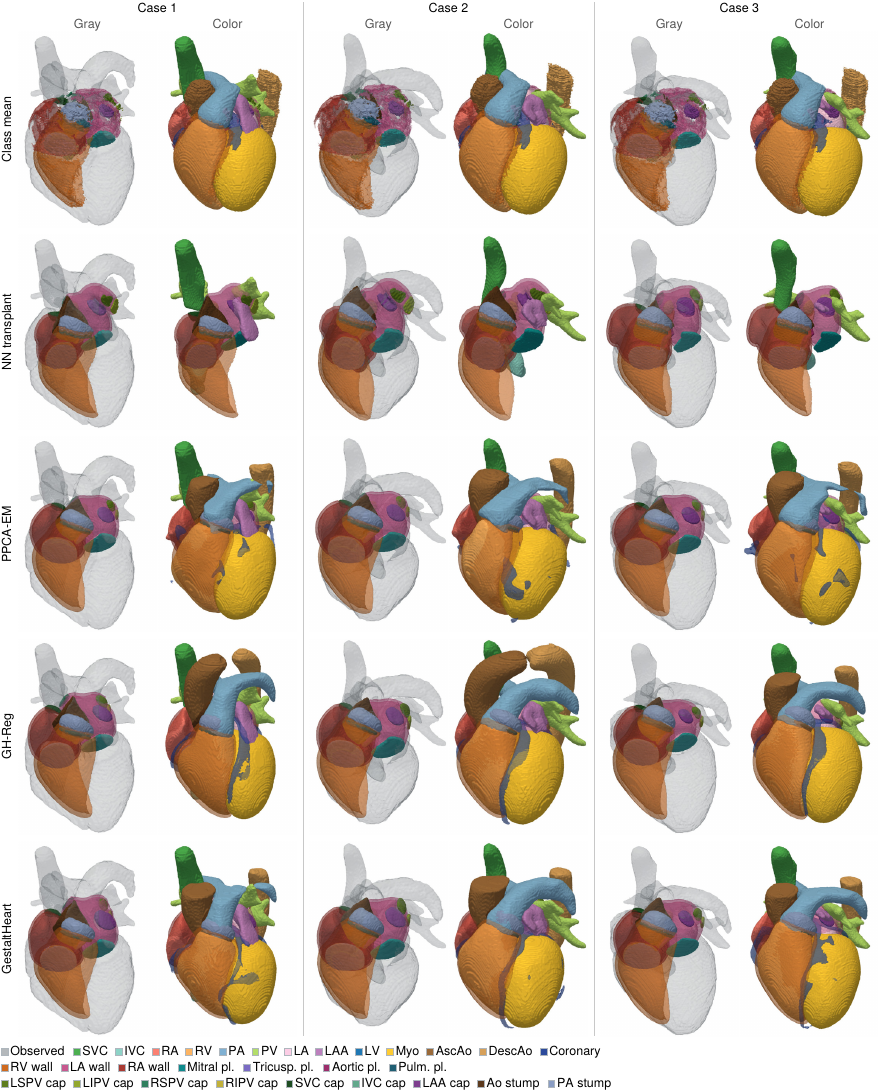}
  \caption{\textbf{{Label Transfer from \HD to \TS.}} The cases of \cref{fig:supp:completion:totalseg}; as
    \cref{fig:supp:hd50}. The coarse heart label of \TS is drawn in gray in the \emph{Gray} view. \mGeom needs observed
    chambers and has no row here.}
  \label{fig:supp:hd50:totalseg}
\end{figure*}

{The completion and transfer galleries use validation cases, separately from the test results in Tables~3 and~4 of the main paper. In \crefrange{fig:supp:completion}{fig:supp:completion:zenodo_hd} and \crefrange{fig:supp:hd50}{fig:supp:hd50:totalseg}, Case~1 is each source's median by tokenizer reconstruction IoU, followed by two fixed random draws. The TotalSeg draw that was a slab scan (labels spanning less than 90\,mm along one axis) was replaced with a fixed random draw from the full scans. Learned models use seed~42 and the first evaluation sample, except that the \mCSDI rows were sampled again for these figures and can differ from the scored samples. PPCA-EM uses the conditional mean at the fixed visualization setting $T=3$; Table~4 of the main paper uses per-column validation selection.}

\input{fig/fig5_hd50}

\begin{figure*}[p]
  \centering
  \includegraphics[width=\textwidth]{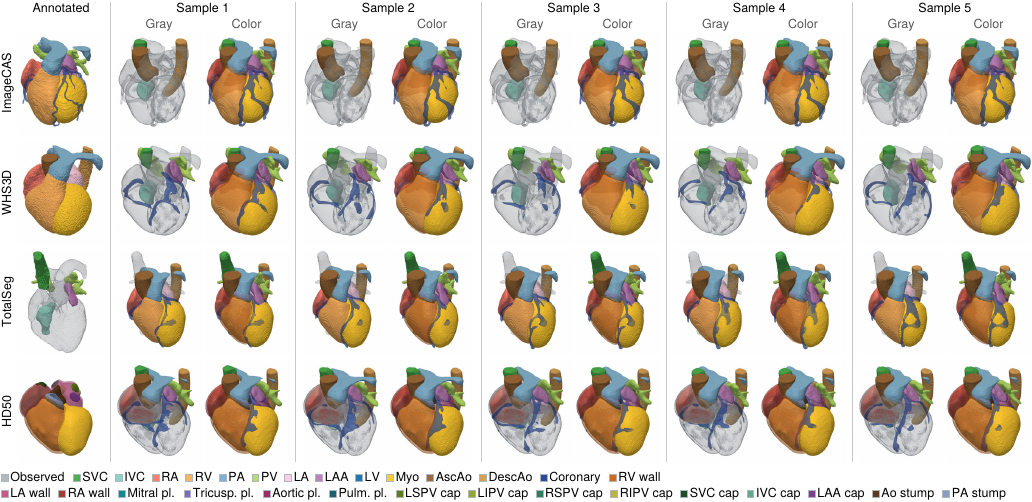}
  \caption{\textbf{Five Completions per Case.} The validation cases of Figure~4 of the main paper and Case~1 of \cref{fig:supp:completion:zenodo_hd}, each completed
    five times by \ours (seed-42 model) from the same observed structures with different noise: all five samples
    stored for these cases, in the order of their index. {For each imaging case, Sample~1 matches the \ours column of Figure~4 of the main paper; for \HD it matches the \ours row of \cref{fig:supp:completion:zenodo_hd}.} For the imaging cases, Samples~1--3
    are those of Figure~5 of the main paper. \emph{Annotated}: the labels of the case's dataset; for \TS, its coarse heart label is
    drawn in gray. \emph{Gray}: the observed structures in gray with the added imaging-derived structures in color.
    \emph{Color}: every structure, the added \HD structures included, in its legend color. Observed structures are
    drawn as the tokenizer reconstructs them. {The camera stays fixed across each case's five samples; imaging-case views match Figure~5 of the main paper.} Coronary arteries and \HD walls
    are translucent as in Figure~1 of the main paper.}
  \label{fig:supp:samples}
\end{figure*}

\begin{figure*}[p]
  \centering
  \includegraphics[width=\textwidth]{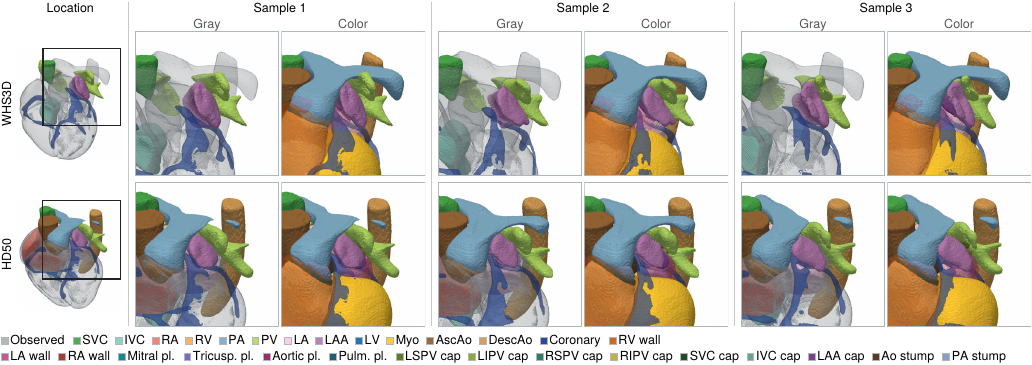}
  \caption{\textbf{Close-ups of Repeated Completions: Left Atrial Appendage and Left Pulmonary Veins.} Samples~1--3
    of \cref{fig:supp:samples} (\ours; same cases, observed structures and noise samples), for the
    cases in which all three complete both structures (\WHS, \HD). The regions were chosen by the authors after
    viewing these samples; their extent then follows the rule below. \emph{Location}: the \emph{Gray} view of Sample~1
    from \cref{fig:supp:samples}; the square is the close-up. Each close-up is a crop of that view (same camera position
    and direction), the same crop for the three samples. The crop is fixed on the union of the three samples: the
    bounding box of the left atrial appendage and of the pulmonary-vein voxels on the patient's left of the veins'
    left--right midpoint, enlarged by 8\,mm on every side, and the smallest square around its projection in the view.
    \emph{Gray}: observed structures in gray, completed ones in color. \emph{Color}: every structure in its legend
    color. Coronary arteries and \HD walls are translucent as in Figure~1 of the main paper.}
  \label{fig:supp:closeup_laa}
\end{figure*}

\begin{figure*}[p]
  \centering
  \includegraphics[width=\textwidth]{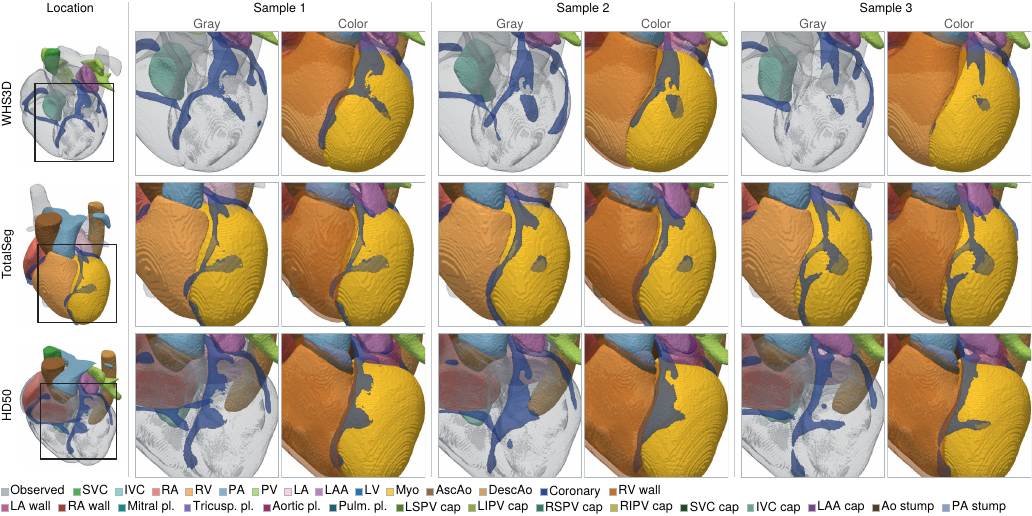}
  \caption{\textbf{Close-ups of Repeated Completions: Coronary Arteries.} As \cref{fig:supp:closeup_laa}, for the cases
    in which all three samples complete the coronary arteries (\WHS, \TS, \HD). The regions were chosen by the authors
    after viewing these samples; their extent then follows the rule below. The crop is fixed on the union
    of the three samples: the part of the coronary tree facing the camera of \cref{fig:supp:samples}, that is, the coronary voxels
    left, anterior and superior of the center of the tree's bounding box. The square is the projection of this part's
    bounding box, enlarged by 8\,mm on every side, in that view; because that view looks down on the heart
    from above, the square lies over the lower part of the image.}
  \label{fig:supp:closeup_coronary}
\end{figure*}

\begin{figure*}[p]
  \centering
  \includegraphics[width=\textwidth]{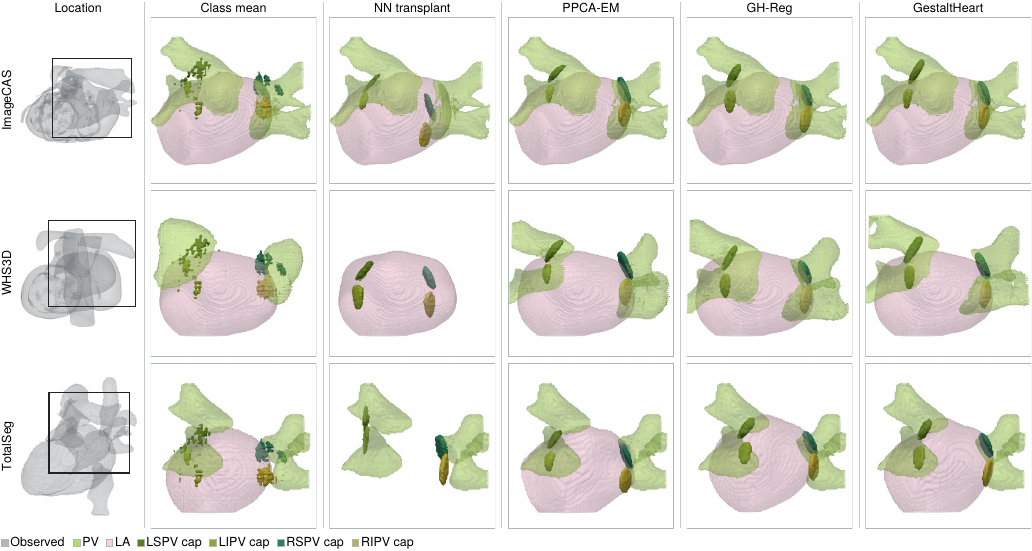}
  \caption{\textbf{Close-ups of Transferred Mesh-Only Structures: Pulmonary-Vein Orifice Caps.} The imaging cases and
    masks of \cref{fig:supp:transfer} (the first sample of each method). The two structures were chosen by the authors: the
    pulmonary-vein caps here and the mitral valve plane in \cref{fig:supp:closeup_mitral}. Columns: \ours and the
    {other methods} of \cref{fig:supp:transfer} that complete the caps; \mGeom, shown with its walls only in \cref{fig:supp:transfer}, is omitted. The four
    caps are opaque in their legend colors; the LA and the PV are translucent and cut to the box of the close-up.
    Observed neighbors (the tokenizer reconstruction) are the same in every column; completed ones are each method's
    own. \mTransplant has no completed neighbors (its imaging-derived slots hold class-mean templates), so its column
    shows only the observed ones. Box: the bounding box of the caps of all five columns, enlarged by 12\,mm on every side; one box and
    one camera per case for all columns. View from behind (posterior), fixed in the patient frame. \emph{Location}: the
    observed structures in gray (for \TS also its coarse heart label) from the same view; the square is the close-up.
    \mEM uses $T=3$.}
  \label{fig:supp:closeup_caps}
\end{figure*}

\begin{figure*}[p]
  \centering
  \includegraphics[width=\textwidth]{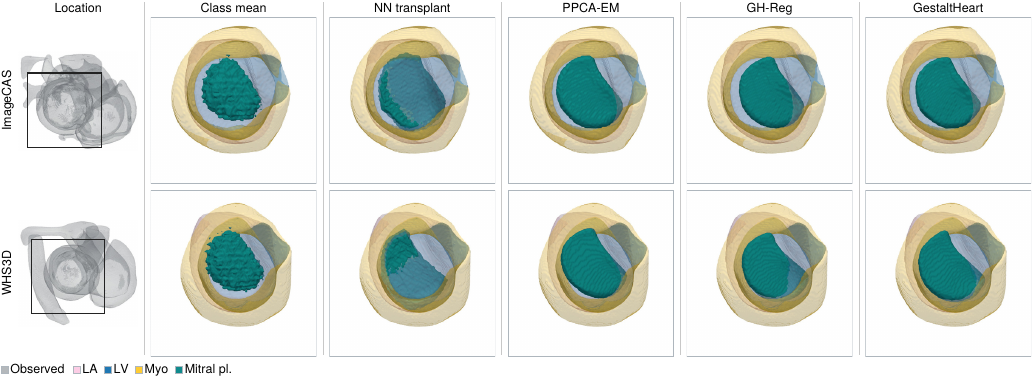}
  \caption{\textbf{Close-ups of Transferred Mesh-Only Structures: Mitral Valve Plane.} As \cref{fig:supp:closeup_caps},
    for the mitral valve plane with the LA, LV and Myo as translucent neighbors. Rows: \IC and \WHS. \TS is not shown:
    it annotates neither the LA nor the LV, so the view direction, which is taken from them, would depend on the
    completions. The view looks from the left atrium along the line from the centroid of the observed LA to that of
    the observed LV.}
  \label{fig:supp:closeup_mitral}
\end{figure*}

\begin{figure*}[p]
  \centering
  \includegraphics[width=\textwidth]{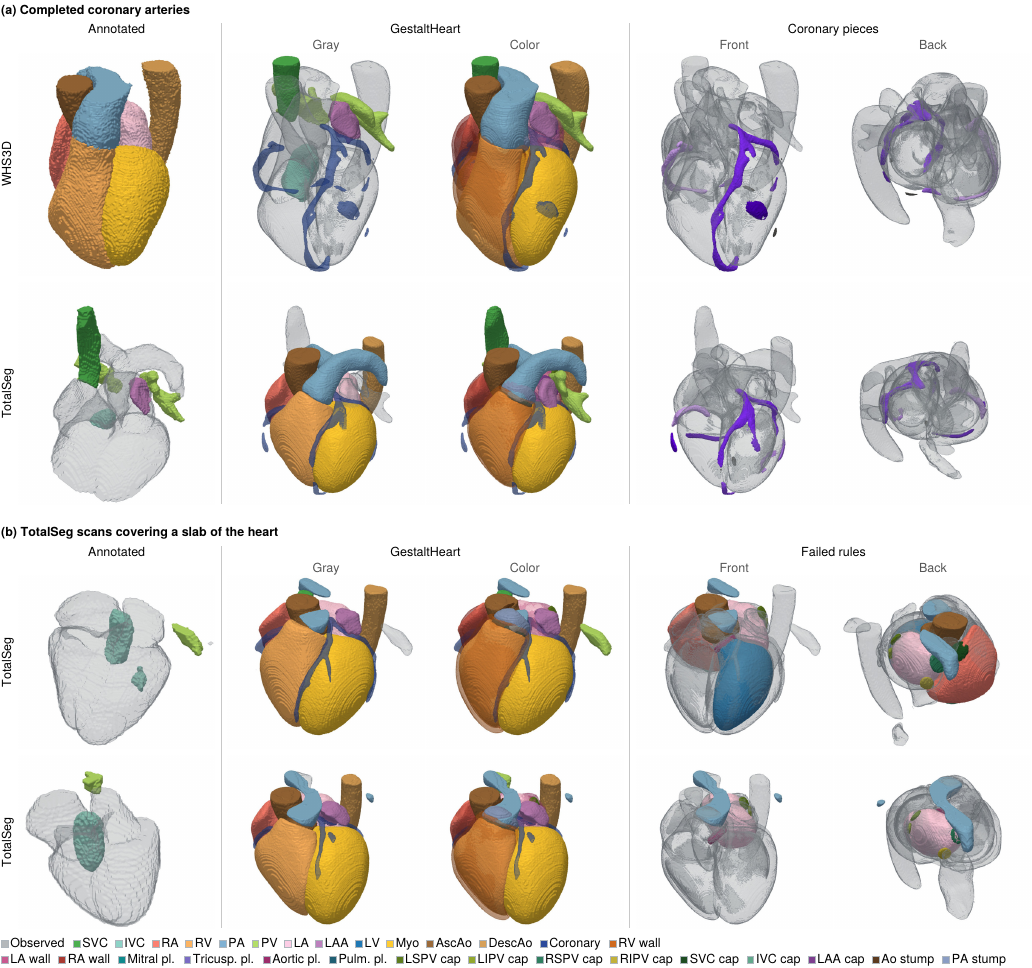}
  \caption{\textbf{Failure Cases} (test cases; \ours, seed~42, the scored first sample). Failure types chosen by the
    authors after viewing renderings of completions by \ours; within a type, cases ranked from the evaluation records
    by a fixed rule. Eligible: test cases whose scored completion had been exported as candidates for the user study
    (\cref{supp:userstudy}), voxel for voxel. (a)~Per dataset, the highest-ranked eligible case by the number of
    26-connected components holding at least 1\% of the completed coronary voxels: rank~1 of 14 (\WHS, 5 components)
    and rank~3 of 63 (\TS without slab scans, 7 components); each component in its own shade of violet (piece colors
    are not structure colors), smaller fragments dark gray. (b)~\TS slab scans (\cref{tab:supp:tsslab}) by failed
    rule requests (22 per case: 9 imaging-derived and 13 non-wall \HD structures): top, the worst, rank~1 of 21 (12 failed); bottom, the 6th of the 10
    eligible (rank~11 of 21; 7 failed); failed structures opaque in their legend colors. In these two highlight
    columns, gray is every other structure, observed or completed. {\emph{Annotated} shows available labels. The \ours pair follows Figure~4 of the main paper: observed structures gray and added imaging-derived structures colored on the left; all structures in their legend colors on the right.} One
    focal point and distance for all panels; back views turned by 180\textdegree{} about the vertical axis.}
  \label{fig:supp:failure}
\end{figure*}

%% file: fig/fig5_hd50.tex
\begin{figure*}[t]
  \centering
  \includegraphics[width=\textwidth]{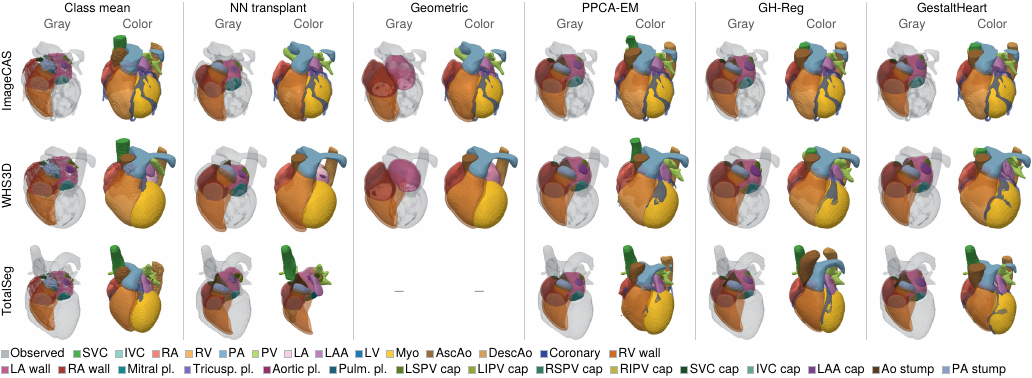}
  \caption{\textbf{{Label Transfer from Simulation Meshes.}} {The validation cases of Figure~4 of the main paper.}
    Each method has two views of the same masks and camera. \emph{Gray}: observed structures in gray and generated
    \HD structures in color. \emph{Color}: all available structures in their fixed legend colors,
    including the imaging-derived completions (\mTransplant and \mGeom have none). For \TS, its coarse heart label is
    drawn in gray in the \emph{Gray} view; the other auxiliary parents are omitted. Walls and coronary arteries are
    {translucent as in Figure~1 of the main paper. \mEM uses the fixed visualization setting $T=3$; Table~4 of the main paper instead uses per-column validation selection.} \mGeom is shown with its walls only and needs
    observed chambers, so its \TS cell is empty. Close-ups in \cref{fig:supp:closeup_caps,fig:supp:closeup_mitral}.}
  \label{fig:supp:transfer}
\end{figure*}